\documentclass[10pt,twocolumn,letterpaper]{article}

\usepackage[pagenumbers]{cvpr}

\definecolor{cvprblue}{rgb}{0.21,0.49,0.74}
\usepackage[breaklinks,colorlinks,allcolors=cvprblue]{hyperref}

\definecolor{editcolor}{rgb}{0.78,0.0,0.52}

\title{Learning to Compile Video Corpora for Agentic Analysis}
\author{Seongsu Ha \qquad Baiqi Li \qquad Gedas Bertasius\\
University of North Carolina at Chapel Hill\\
{\tt\small \{sha17, baiqili, gedas\}@cs.unc.edu}\\
{\small Project Page: \url{https://mvp-group.github.io/vcc/}}
}
\usepackage{booktabs}
\usepackage{tabularx}
\usepackage{array}
\usepackage{multirow}
\usepackage[table]{xcolor}
\usepackage[skins,breakable]{tcolorbox}
\usepackage{placeins}
\usepackage{ragged2e}
\usepackage{fvextra}
\RecustomVerbatimEnvironment{verbatim}{Verbatim}{breaklines=true,breakanywhere=true,fontsize=\small}
\makeatletter
\@ifundefined{T@T1}{\input{t1enc.def}}{}
\makeatother
\IfFileExists{T1plxSerif-TLF.fd}{%
  \newcommand{\vccseriffamily}{plxSerif-TLF}%
  \newcommand{\vccmonofamily}{plxMono-TLF}%
}{%
  \IfFileExists{T1IBMPlexSerif-TLF.fd}{%
    \newcommand{\vccseriffamily}{IBMPlexSerif-TLF}%
    \newcommand{\vccmonofamily}{IBMPlexMono-TLF}%
  }{\PackageError{vccdisplay}{IBM Plex fonts are unavailable}{Install the TeX Live plex package.}}%
}
\definecolor{vccheader}{gray}{0.7}
\definecolor{vccbody}{gray}{0.975}
\newcommand{\vccdisplayfont}{%
  \edef\ttdefault{\vccmonofamily}%
  \fontencoding{T1}\fontfamily{\vccseriffamily}\fontsize{9}{12.6}\selectfont
}
\newcommand{\vccdisplaytitlefont}{%
  \fontencoding{T1}\fontfamily{\vccseriffamily}\fontsize{10}{12}\selectfont\bfseries
}
\newcommand{\vccdisplaysetup}{%
  \setlength{\parindent}{0pt}%
  \setlength{\parskip}{6pt}%
  \hyphenpenalty=10000\relax
  \setlist[itemize]{leftmargin=1.5em,labelsep=0.45em,topsep=0pt,partopsep=0pt,itemsep=0pt,parsep=0pt}%
  \setlist[enumerate]{leftmargin=1.8em,labelsep=0.5em,topsep=4pt,itemsep=0pt,parsep=0pt}%
  \RaggedRight
}
\tcbset{vccdisplay/.style={
  enhanced,width=\linewidth,
  colback=vccbody,colframe=vccheader,
  colbacktitle=vccheader,coltitle=white,colupper=black,
  title={\vccexhibittitle},
  title after break={\vccexhibittitle\ (continued)},
  fonttitle=\vccdisplaytitlefont,
  boxrule=0.4pt,arc=1mm,boxsep=0pt,
  left=10pt,right=10pt,top=6pt,bottom=6pt,
  toptitle=3pt,bottomtitle=3pt,
  before skip=6pt,after skip=8pt,
  fontupper=\vccdisplayfont,before upper={\vccdisplaysetup}
}}
\newcommand{\vccpromptfont}{\vccdisplayfont}

\newcommand{\vccpromptheading}[1]{%
  \par\addvspace{3pt}%
  \noindent\textbf{#1}\par\nopagebreak[4]%
}

\tcbset{vccpromptdisplay/.style={vccdisplay,fontupper=\vccpromptfont}}

\makeatletter
\newcommand{\vccwidepages}{%
  \onecolumn
  \global\@colht\textheight
  \global\@colroom\textheight
  \global\vsize\textheight
  
}
\newcommand{\vccdisplaystart}{\if@noskipsec\leavevmode\fi\par}
\newcommand{\vccsupplementlayout}{%
  \flushbottom
  \captionsetup[figure]{position=bottom,skip=10pt,justification=raggedright,singlelinecheck=false}%
  \captionsetup[table]{position=top,justification=raggedright,singlelinecheck=false}%
  \setlength{\@fptop}{0pt}\setlength{\@dblfptop}{0pt}%
  \setlength{\@fpsep}{12pt plus 1pt}\setlength{\@dblfpsep}{12pt plus 1pt}%
  \setlength{\textfloatsep}{12pt plus 2pt minus 2pt}%
  \setlength{\dbltextfloatsep}{12pt plus 2pt minus 2pt}%
  \setlength{\floatsep}{10pt plus 2pt minus 2pt}%
  \setlength{\dblfloatsep}{10pt plus 2pt minus 2pt}%
  \renewcommand{\topfraction}{0.9}\renewcommand{\dbltopfraction}{0.9}%
  \renewcommand{\textfraction}{0.08}%
  \setcounter{topnumber}{3}\setcounter{dbltopnumber}{3}%
}
\makeatother

\makeatletter
\newcommand{\vccsupplementcontents}{%
  \onecolumn
  \begin{center}
    {\Large\bfseries\thetitle\par}
    \vspace{0.5em}{\Large Supplementary Material\par}
    \vspace{1em}
  \end{center}
  \begingroup
    \setcounter{tocdepth}{2}%
    \hypersetup{linktoc=all,linkcolor=black}%
    \section*{Contents}
    \linespread{1.15}\selectfont
    \renewcommand{\numberline}[1]{##1\kern1em\relax}%
    \@starttoc{stoc}%
  \endgroup
  \let\vcc@originaladdcontentsline\addcontentsline
  \renewcommand{\addcontentsline}[3]{%
    \def\vcc@extension{##1}\def\vcc@toc{toc}%
    \ifx\vcc@extension\vcc@toc
      \vcc@originaladdcontentsline{stoc}{##2}{##3}%
    \else
      \vcc@originaladdcontentsline{##1}{##2}{##3}%
    \fi
  }%
  \clearpage\twocolumn
}
\makeatother

\newcommand{\vccfigurealias}[1]{}
\makeatletter
\newcommand{\vccpreparefigure}[2]{%
  \def\vcc@exhibittitle{#1}%
  \def\vcc@exhibitlabel{#2}%
}
\newcommand{\vccprintfigurecaption}{%
  \nopagebreak[4]%
  \captionsetup{position=bottom,skip=10pt,justification=raggedright,singlelinecheck=false}%
  \expandafter\let\expandafter\vcc@captiontext\csname vcc@caption@\vcc@exhibitlabel\endcsname
  \expandafter\vcc@captionwithtext\expandafter{\vcc@captiontext}%
  \label{\vcc@exhibitlabel}%
  \ifcsname vcc@aliases@\vcc@exhibitlabel\endcsname
    \csname vcc@aliases@\vcc@exhibitlabel\endcsname
  \fi
}
\newcommand{\vcc@captionwithtext}[1]{\captionof{figure}{#1}}
\newcommand{\vccexhibittitle}{\vcc@exhibittitle}
\makeatother

\newenvironment{vccpromptbox}[2]{%
  \begin{figure*}[!tp]\vccpreparefigure{#1}{#2}%
  \begin{tcolorbox}[vccpromptdisplay,before skip=0pt,after skip=0pt]%
}{\end{tcolorbox}\vccprintfigurecaption\end{figure*}}

\newenvironment{vccpromptboxsingle}[2]{%
  \vccdisplaystart\noindent\begin{minipage}{\linewidth}\vccpreparefigure{#1}{#2}%
  \begin{tcolorbox}[vccpromptdisplay,after skip=0pt]%
}{\end{tcolorbox}\vccprintfigurecaption\end{minipage}\par}

\newenvironment{vccexampleboxsingle}[2]{%
  \vccdisplaystart\noindent\begin{minipage}{\linewidth}\vccpreparefigure{#1}{#2}%
  \begin{tcolorbox}[vccdisplay,after skip=0pt,fontupper=\vccdisplayfont]%
}{\end{tcolorbox}\vccprintfigurecaption\end{minipage}\par}

\newcommand{\vccstructure}[1]{%
  \par\nobreak\noindent{\small\color{black!65}\textit{Evidence structure:} #1}\par
}
\newenvironment{vcccompactexample}[2]{%
  \vccdisplaystart\vccpreparefigure{#1}{#2}%
  \begin{tcolorbox}[vccdisplay,breakable,lines before break=5,
    before skip=0pt,after skip=0pt,
    before upper={\vccdisplaysetup\setlist[enumerate]{leftmargin=1.8em,labelsep=0.5em,topsep=4pt,itemsep=7pt,parsep=0pt}}]%
}{\end{tcolorbox}\vccprintfigurecaption\par}

\newenvironment{vccpromptflow}[2]{%
  \vccdisplaystart\vccpreparefigure{#1}{#2}%
  \begin{tcolorbox}[vccpromptdisplay,breakable,lines before break=5,
    before skip=7pt,after skip=0pt]
}{\end{tcolorbox}\vccprintfigurecaption\par\vspace{8pt}}

\newenvironment{vccinterfaceflow}[3][]{%
  \par\noindent\begin{minipage}{\linewidth}\vccpreparefigure{#2}{#3}%
  \captionof{table}{\textbf{#2.} #1}\label{#3}%
  \begin{tcolorbox}[vccdisplay,before skip=0pt,after skip=8pt,fontupper=\vccdisplayfont]
}{\end{tcolorbox}\end{minipage}\par\vspace{6pt}}

\begin{document}
\makeatletter
\setlength{\textfloatsep}{12pt plus 2pt minus 2pt}
\setlength{\dbltextfloatsep}{12pt plus 2pt minus 2pt}
\renewcommand\paragraph{\@startsection{paragraph}{4}{\z@}{1.6ex \@plus.3ex \@minus.2ex}{-1em}{\normalfont\normalsize\bfseries}}
\makeatother
\maketitle
\begin{abstract}
Analyzing large video corpora requires more than retrieving relevant clips. Questions often demand comparisons across recordings and the integration of visual evidence with reports and statistics. Current video agents operate either on unprocessed corpus files or on hand-designed indices, neither of which is organized around the analyses the corpus must support. As a result, agents repeat the same searches and computations across questions, which is costly and error-prone. We propose Video Corpus Compiler (VCC), a framework that learns how to organize multimodal video corpora and develop reusable procedures for investigating them. Starting from the raw corpus, VCC uses a coding agent and training questions to iteratively revise the corpus representation, the tools that operate on it, and the strategies for analyzing it, retaining changes that improve accuracy or reduce query cost. These three components form a compiled corpus that is reused for new questions, turning recurring searches and computations into directly queryable information and executable operations. To evaluate VCC, we introduce VCI, a benchmark for Video Corpus Intelligence comprising 2,100 analytical questions that require combining evidence from many games across 5,670 hours of sports video, game reports, and statistics.
Across basketball and soccer, VCC improves accuracy by 31.5 points over the raw corpus and 30 points over the strongest hand-designed representation for each sport, with 29.3\% and 51.9\% fewer tokens per question, respectively.
The corpus organization, tools, and strategies learned on one sport transfer to a different sport, improving accuracy by 36 points without any training questions from the target sport. A corpus compiled for one agent also improves the accuracy of a different agent by 6 points.
Code and data are available at \url{https://github.com/seongsuha/VCC}.
\end{abstract}

\section{Introduction}
\label{sec:intro}

Analyzing a large multimodal video corpus requires more than understanding or retrieving individual clips. It requires gathering and analyzing evidence across many videos and their associated records, such as reports and statistics. For example, a sports analyst studying how a team defends an action over a season must find every instance of the action across games, link each instance to its game context and outcome, and compare the results. We refer to the ability to perform such analyses as \emph{video corpus intelligence}.

How a corpus is organized determines how much work these analyses require.
Current video agents operate either on hand-designed representations or on raw corpus files.
Hand-designed representations, such as caption indices~\cite{deepvideodiscovery}, knowledge graphs~\cite{videorag_long}, and hierarchical summaries~\cite{raptor, haven}, are effective for retrieving individual items.
However, they are not organized around the analyses the corpus must support, such as counting or comparing all instances of an event.
Other agents instead operate directly on raw corpus files, writing and executing code to search for evidence, combine records, and compute results, as demonstrated for text corpora~\cite{dci,grepseek}.
This offers greater flexibility, but the raw corpus is organized by video, so evidence for corpus-wide analysis spans many files.
An agent must therefore gather this evidence at query time and repeat searches and computations across questions, which is costly and error-prone.
This raises the question of how a multimodal video corpus should be organized and accessed so that agents can analyze it accurately and efficiently.

\begin{figure*}[t]
  \centering
\includegraphics[width=0.9\textwidth]{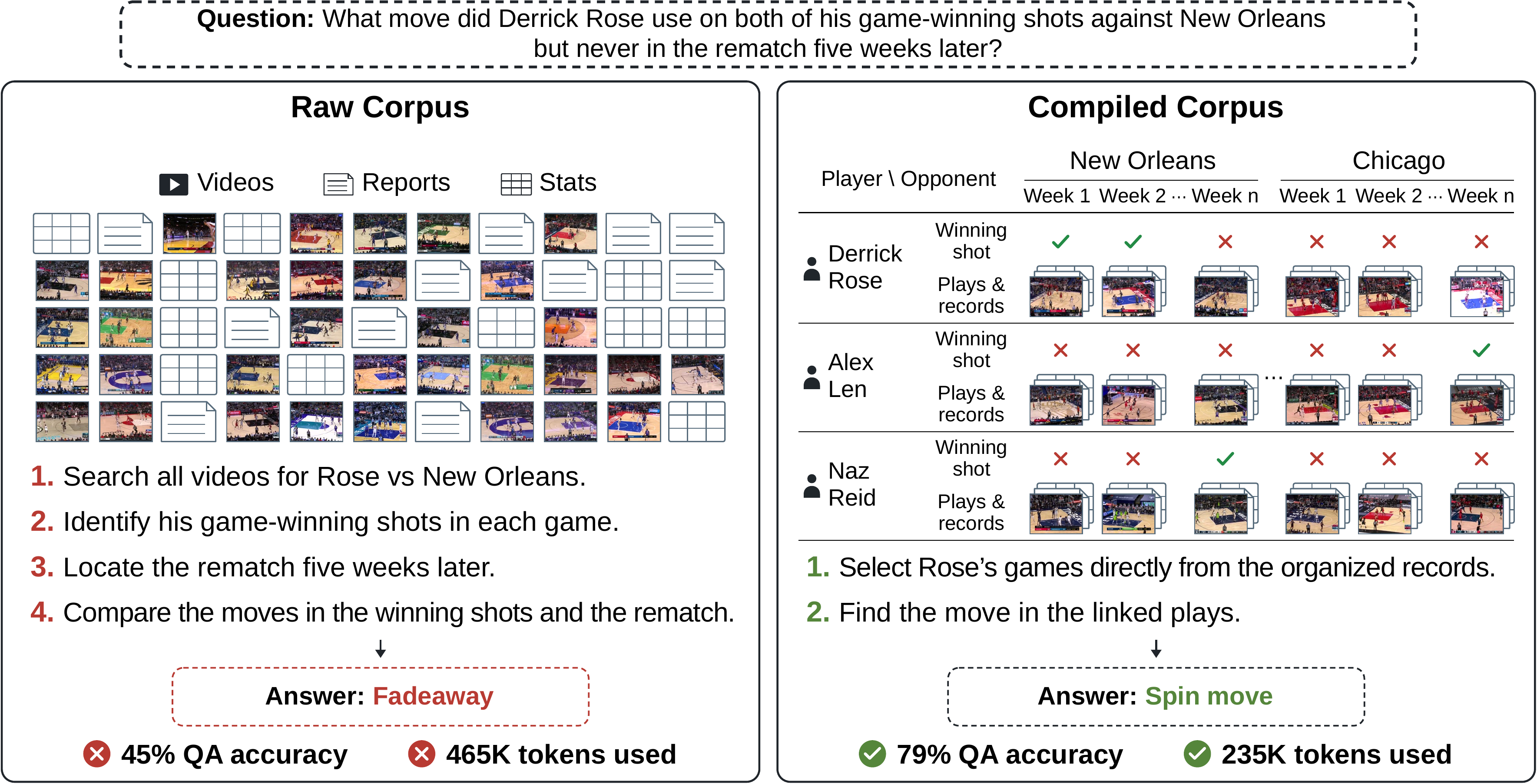}
% \caption{\textbf{Compiling video corpora for more accurate and efficient analysis.}
%   On the raw corpus (left), an analysis agent repeats searches and computations.
%   VCC uses evaluation feedback on training questions to build reusable
%   representations, tools, and strategies.
%   With the compiled corpus (right), the same agent answers more accurately
%   with less query-time computation.}
\caption{\textbf{Compiling video corpora for more accurate and efficient analysis.}
  With the raw corpus (left), an analysis agent has to search all videos, reports, and statistics and link the evidence itself, which is costly and error-prone.
  Our Video Corpus Compiler (VCC) uses training questions to learn a compiled corpus (right) in which the evidence is already organized.
  The compiled corpus raises the agent's accuracy from 45\% to 79\% and reduces its tokens per question from 465K to 235K.}
  \label{fig:motivation}
\end{figure*}

We introduce \textbf{Video Corpus Compiler (VCC)}, a framework that learns how to organize and analyze a multimodal video corpus. VCC involves two agents, an analysis agent that answers questions about the corpus and a coding agent that improves the corpus and the procedures for analyzing it. Starting from the raw corpus and a set of training questions, the coding agent examines the analysis agent's answers and execution traces on these questions and iteratively proposes changes to the corpus \emph{representation}, the \emph{tools} that operate on it, and the \emph{strategies} that guide the analysis agent. For example, a change may add a directly queryable table of events, a tool that aggregates over this table, or a strategy for verifying an answer. Each change is retained if it improves accuracy or reduces query cost on the training questions. We refer to the final representation, tools, and strategies together as the \emph{compiled corpus}. The compiled corpus is then reused to answer new questions, which turns recurring searches and computations into directly queryable information and executable operations. Unlike prior methods that rely on hand-designed video representations~\cite{videorag_long,videotree} or that automatically improve an agent's code~\cite{metaharness,metavideoagent}, VCC learns how the corpus itself should be organized.

To evaluate video corpus intelligence, we introduce \textbf{VCI}, a benchmark of 2{,}100 analytical questions that require combining evidence from many games across 5{,}670 hours of sports video and the associated game reports and statistics. Unlike video deep research benchmarks, in which agents gather evidence from the open web~\cite{videodr,videobrowsecomp}, VCI questions draw evidence from many videos in a fixed corpus.

% Across basketball and soccer, an analysis agent based on Qwen3.6 is 31.5 points more accurate with the compiled corpus than with the raw corpus, with 29.3\% fewer tokens per question. It is 30 points more accurate than with the strongest hand-designed representation for each sport, using 51.9\% fewer tokens per question. On basketball, the compiled corpus reduces GPT-5.6's tokens per question by 57\% while improving accuracy by 5.5 points.
With the compiled corpus, an analysis agent based on Qwen3.6 is more accurate than with the raw corpus on both basketball (78.5\% vs.\ 45.0\%) and soccer (64.0\% vs.\ 34.5\%), and it uses fewer tokens per question (234.8K vs.\ 464.8K and 472.6K vs.\ 535.5K). It is also more accurate than with the strongest hand-designed representation for each sport (48.5\% and 34.0\%). On basketball, the compiled corpus also improves GPT-5.6 in accuracy (91.0\% vs.\ 85.5\%) and in tokens per question (51.0K vs.\ 118.5K).
Our analysis attributes these gains to directly queryable corpus structures, tools that operate on them, and strategies for gathering and verifying evidence. The gains generalize beyond the setting used for compilation. The corpus organization, tools, and strategies learned on a basketball corpus transfer to an unseen soccer corpus, where they improve accuracy by 36 points over the raw corpus without any training questions from soccer. A corpus compiled for the Qwen3.6 agent also improves the GPT-5.6 agent by 6 points, which is comparable to compiling for the GPT-5.6 agent directly. Our main contributions are summarized as follows:

\begin{itemize}
    \item We formulate \textbf{video corpus intelligence}, the ability to answer analytical questions that require evidence from many videos and their associated records, and introduce the \textbf{VCI} benchmark, which comprises 2{,}100 analytical questions over 7{,}430 games and 5{,}670 hours of video.

    \item We propose \textbf{Video Corpus Compiler (VCC)}, a framework that compiles a raw video corpus into a learned representation, tools, and strategies that agents reuse to answer new questions.

    \item We show that VCC improves the accuracy and reduces the query cost of an analysis agent, and that these benefits transfer to a growing corpus, an unseen sport, and other agents. We also analyze the compiled corpora to identify the changes responsible for these gains.
\end{itemize}

\section{Related Work}
\label{sec:related_work}

\noindent\textbf{Agentic video understanding.} Video agents actively search for visual evidence and reason over multiple steps using tools~\cite{videoagent,videotreesearch,deepvideodiscovery}. Most of this work targets individual long videos, in which relevant moments are located through question-guided exploration. Cross-video methods extend the search to evidence distributed across multiple videos through retrieval, structured reasoning, and agent coordination~\cite{magnet,videoforest,videorag_long}. For text corpora, direct corpus interaction lets agents search raw corpus files with shell commands and programs instead of a retrieval index~\cite{dci,grepseek}, and follow-up work adds retrieval and index-time processing to scale it to larger corpora~\cite{drdci,rise}. These methods mainly concern how an agent searches at query time. Our work studies a complementary question, namely how the corpus should be organized ahead of query time.

\vspace{3pt}
\noindent\textbf{Video deep research.}
Recent video deep research benchmarks ask agents to search the open web for video and text evidence~\cite{videodr,videobrowsecomp} or write reports centered on a source video~\cite{omnidr}. These approaches combine video analysis with external retrieval~\cite{videodeepresearch,videorover}. VCI studies a complementary setting with a fixed corpus of videos and associated records. It builds on the corpus of SVI-Bench~\cite{svibench} and covers a broader range of analytical capabilities and evidence structures than its cross-corpus task. Video-DCI~\cite{videodci} focuses on locating and grounding visual evidence in related videos, whereas VCI targets analyses that aggregate and compare evidence across the corpus.

\vspace{3pt}
\noindent\textbf{Structured video representations.} Structured representations organize video content to support retrieval and reasoning. Hierarchical representations provide coarse-to-fine access to video content~\cite{videotree,haven,videoforest}, and graph-based representations capture relationships among entities and events~\cite{videorag_long,graphtoframerag}. Retrieval-augmented methods index a video corpus for retrieval~\cite{videorag_corpus}, and memory-based methods store observations for later reasoning~\cite{videoarm,embodiedvideoagent}. Several of these representations are built once and then reused across questions~\cite{haven,graphtoframerag,embodiedvideoagent}. In all of these methods, the form of the representation is chosen by the designer. VCC instead learns the corpus representation from training questions, jointly with the tools and strategies that operate on it.

% \noindent\textbf{Direct corpus interaction.}
% This approach lets agents search raw text corpus files with shell commands and programs instead of a retrieval index~\cite{dci,grepseek}. It requires no offline indexing. Follow-up work adds retrieval and index-time processing to scale this approach to larger corpora~\cite{drdci,rise}. VCC applies direct corpus interaction to multimodal video corpora and adds an offline compilation stage that uses training questions to improve accuracy and reduce query cost.

\vspace{3pt}
\noindent\textbf{Automated agent improvement.}
Recent work automatically improves agent architectures, workflows, and code~\cite{adas,aflow,darwingodelmachine}. Meta-Harness~\cite{metaharness} optimizes harness code with a coding agent that inspects prior implementations, evaluation scores, and execution traces through a filesystem. In video understanding, related methods derive reusable tool-use procedures from execution trajectories~\cite{meta}, evolve agents~\cite{metavideoagent}, and improve harnesses for cost~\cite{videorsi} or reliability and generalization~\cite{videoharnesssrsi}. 
VCC adopts the filesystem-based search of Meta-Harness and extends it from harness code to the video corpus representation, which is built in advance and shared across questions.

\section{Video Corpus Intelligence}
\label{sec:vci}

\subsection{Problem Formulation}
\label{sec:formulation}

A multimodal video corpus $\mathcal{C}=(\mathcal{V},\mathcal{D})$ consists of videos $\mathcal{V}$ and their associated records $\mathcal{D}$ in other modalities, such as text documents and structured data. Given a question $q$, an agent interacts with the corpus over multiple steps and returns an answer. We study \emph{analytical questions}, whose answers depend on evidence from many videos and records.

Answering an analytical question requires three capabilities. First, the agent must find all relevant evidence in the corpus. Second, the agent must identify the same entities or events across videos and records, and link the evidence. Third, the agent must compute the answer from the linked evidence, for example by counting instances, comparing groups, or measuring changes over time. A question may also chain analyses, so one result determines the evidence needed next. We refer to the ability to find, link, and analyze evidence across a corpus as \emph{video corpus intelligence}.

We consider a fixed corpus over which many questions are asked. These questions require different evidence, but they share many entities, events, and operations.

\begin{figure*}[t]
  \centering
  \includegraphics[width=\textwidth]{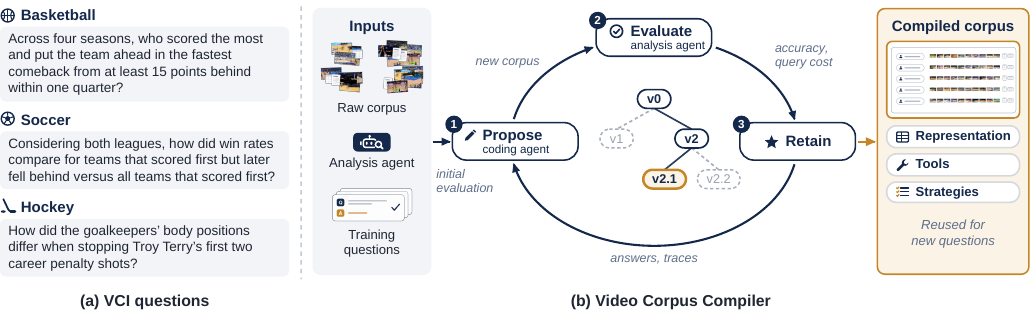}
\caption{\textbf{Overview of VCI questions and Video Corpus Compiler.}
(a) VCI Benchmark questions require linking evidence across videos and complementary records through multiple analyses.
(b) Starting from the raw corpus, VCC iteratively refines the representation, tools, and strategies. A coding agent proposes a change based on the analysis agent's answers and execution traces on training questions (1). VCC evaluates the revised corpus using the same analysis agent (2) and retains or discards corpus versions based on accuracy and query cost (3). The compiled corpus is reused for new questions.}
  \label{fig:pipeline_n_example}
\end{figure*}

\subsection{The VCI Benchmark}
\label{sec:benchmark}

\paragraph{Corpus.}
VCI uses the basketball, soccer, and hockey corpus of SVI-Bench~\cite{svibench}, where teams, players, and event types recur across thousands of games. 
The corpus contains 7{,}430 games with 5{,}670 hours of video across 1{,}760{,}230 clips, 6{,}859 game reports, and 26{,}448 statistical documents.
% The corpus contains 7{,}430 games with 5{,}670 hours of video, 6{,}859 game reports, and 26{,}448 statistical documents.
Each video is aligned with a play-by-play log of timestamped events. These records are human-derived: the play-by-play logs come from league data providers, the reports are written by journalists, and the statistics are official.

\paragraph{Video evidence.}
Agents access video content through timestamped event descriptions. We evaluate two settings. The \emph{ground-truth descriptions} setting uses human-derived play-by-play logs. We use it for the main experiments to separate corpus analysis from perception errors. In the \emph{generated descriptions} setting, video descriptions are generated using LLaVA-Video fine-tuned on sports videos~\cite{llavavideo, svibench}. This setting tests corpus analysis with imperfect video evidence. Both settings use the same questions and reference answers. Across the three sports, 79.7\% of questions use supporting evidence from video events. We calculate this ratio from each question's supporting evidence recorded during benchmark construction.

\paragraph{Analytical questions.}
We characterize each question along three dimensions.
The first, \emph{evidence structure}, describes the required evidence through its source, scope, granularity, and dispersion.
Source specifies whether the evidence comes from event descriptions, reports, or statistics.
Scope indicates whether the investigation spans one game, multiple games, a season, or the full corpus.
Granularity specifies the unit of evidence, such as an individual event, a sequence of actions, a period, a game, or a season.
Dispersion describes whether the evidence is concentrated in one place or must be gathered from separate records or video segments.
The \emph{analysis type} describes the kind of analytical task that can be performed using the evidence. The VCI benchmark covers 22 analysis types, such as reconstructing event sequences, identifying relationships, and tracking changes over time.
The \emph{composition} describes how analyses depend on one another.
One finding may determine what must be examined next, or several findings may need to be combined to obtain an answer.
Supp. Sec.~\ref{sec:supp_benchmark_construction} provides the full taxonomy.
Figure~\ref{fig:pipeline_n_example}(a) shows how these dimensions appear in questions.

\paragraph{Question generation.}
Following the three dimensions defined above, we provide Claude Opus 5.5~\cite{claudeopus55} with the corpus and instruct it to identify analytical tasks spanning different analysis types and evidence structures. It then connects the findings into analysis graphs with diverse dependencies among analyses. Each node contains an analysis, its result, and supporting evidence, while directed edges indicate when one analysis requires the result of another. For example, one analysis may identify games that a team won after trailing at halftime, and another may count the team’s three-point attempts in those games. We then ask Opus 5.5 to formulate a natural question from the graph, with the final analysis result as its answer. The question must require the connected analyses without revealing key intermediate results. Supp. Sec.~\ref{sec:supp_benchmark_construction} provides the question-generation prompts and pipeline details.

\paragraph{Validation.}
We validate automatically generated questions in four stages. First, language models attempt each question without the corpus, and we remove those they answer correctly. Second, a separate agent answers from the supporting evidence without seeing the reference answer or analysis graph. We retain the question only if its answer matches the reference. Third, another agent re-executes the graph's analyses in dependency order with its own code to verify that the evidence supports every intermediate result and that the question admits no alternative answer. Finally, human reviewers resolve ambiguities, remove redundant questions, and balance coverage across evidence structure, analysis type, and composition. Across the three sports, approximately 5,400 candidate questions entered validation. Question-only testing, answer validation, and graph verification retained 3,509, 3,366, and 3,076 questions, respectively. Final review and curation selected 2,100 questions for the benchmark. Supp. Sec.~\ref{sec:supp_benchmark_validation} provides further details.

\paragraph{Splits and evaluation.}
VCI contains 2{,}100 questions, 700 per sport: 300 training, 100 validation, and 300 test questions. Of the test questions, 200 evaluate the \emph{seen corpus} setting, where training and testing use the same videos and records but different questions. The remaining 100 evaluate the \emph{growing corpus} setting, in which videos and records are added to the corpus after training, and every question requires evidence from them. The \emph{unseen sport} setting uses the same 100 target-sport test questions with a corpus compiled on another sport, without training questions from the target sport. The sports differ in event types, entities, and records, so it measures transfer across domains. We report accuracy and query cost, defined in Section~\ref{sec:experiment_setup}.

\section{Video Corpus Compiler}
\label{sec:vcc}

% Video Corpus Compiler (VCC) takes a raw corpus and training questions and produces a \emph{compiled corpus} consisting of a representation, tools, and strategies. At \emph{compile time}, VCC iteratively revises these components using the coding agent's answers and execution traces. At \emph{query time}, the agent uses the compiled corpus to answer new questions. Figure~\ref{fig:pipeline_n_example} illustrates the overview of the framework.

Video Corpus Compiler (VCC) takes a raw corpus and training questions and produces a \emph{compiled corpus} consisting of a representation, tools, and strategies. VCC involves two agents, an analysis agent that answers questions about the corpus and a coding agent that proposes changes to all three components. At \emph{compile time}, VCC iteratively revises these components using the analysis agent's answers and execution traces on the training questions. At \emph{query time}, the analysis agent uses the compiled corpus to answer new questions without further compilation. Figure~\ref{fig:pipeline_n_example} illustrates the overview of the framework. Section~\ref{sec:programmatic} describes the analysis agent, and Sections~\ref{sec:compiled_corpus} to~\ref{sec:deployment} describe how the compiled corpus is built and used.

\subsection{\texorpdfstring{The Analysis Agent}{The Analysis Agent}}
\label{sec:programmatic}

The analysis agent is a language model that answers a question by interacting with the corpus over multiple turns. In each turn, it applies tools to the corpus and uses the results to choose its next step or to answer. Its accuracy and query cost depend on the form in which the corpus is stored, the tools it can apply, and the instructions it follows. Our experiments use two analysis agents that differ in how they access the raw corpus, one through shell commands and one through search tools (described in more detail in Section~\ref{sec:experiment_setup}).

% \edit{An} analysis agent operating on the raw corpus does not accumulate knowledge about the corpus or improve its accuracy and efficiency across questions. It therefore repeats the same searches and computations across questions, which is costly and error-prone. To address these limitations, VCC uses a set of training questions to learn how the corpus should be organized and analyzed. The result is a compiled corpus, consisting of a representation, tools, and strategies the analysis agent reuses for new questions.

\subsection{The Compiled Corpus}
\label{sec:compiled_corpus}

A compiled corpus consists of three components,
\begin{equation}
\tilde{\mathcal{C}} = (R, T, S).
\label{eq:compiled_corpus}
\end{equation}
The \emph{representation} $R$ is the organized form in which the content of the corpus is stored. It can include tables of events, links between records that describe the same entity or event, indices, and precomputed results. The \emph{tools} $T$ are the operations that the analysis agent can apply to the representation, such as a function that returns all events of a given type or a function that aggregates over a table. The \emph{strategies} $S$ are written instructions that guide how the analysis agent plans an analysis, selects tools, and verifies an answer. The components depend on one another. For example, a tool that aggregates over a table of events is useful only if the representation contains this table. 
VCC thus revises all three components while the analysis agent's language model remains fixed.

\subsection{Compiling the Corpus}
\label{sec:compile}

VCC searches for a representation, tools, and strategies that maximize training accuracy and minimize mean turns and tokens per question as three separate objectives. Since accuracy and query cost can conflict, VCC retains a set of compiled corpus versions with different trade-offs. 
The set initially contains only $\tilde{\mathcal{C}}_0$, which uses the raw corpus as its representation, the analysis agent's initial tools as tools, and its initial instructions as strategies.
The analysis agent first answers the training questions with $\tilde{\mathcal{C}}_0$. This gives the accuracy and query cost of $\tilde{\mathcal{C}}_0$ and its execution traces. Starting from these results, VCC repeats the following three steps for a fixed number of iterations.

\paragraph{Step 1: Propose a change.}
At iteration $t$, the coding agent identifies errors and repeated searches or computations from the analysis agent's answers and execution traces on training questions. It selects a retained version and proposes a change to its representation, tools, or strategies to improve accuracy or reduce query cost. For example, a table of recurring evidence improves accuracy and reduces query cost by eliminating costly, error-prone searches. Following Meta-Harness~\cite{metaharness}, VCC stores earlier versions' code, accuracy, query cost, and execution traces in files the coding agent can inspect. Applying the proposed change to the selected version produces $\tilde{\mathcal{C}}_t$.

\paragraph{Step 2: Evaluate.}
The analysis agent answers the training questions with the new corpus version $\tilde{\mathcal{C}}_t$. This gives the accuracy and query cost of $\tilde{\mathcal{C}}_t$ and its execution traces.

\paragraph{Step 3: Retain or discard.}
The corpus version $\tilde{\mathcal{C}}_t$ is retained unless another retained version is no worse on any metric and better on at least one. Otherwise, it is discarded. Retained versions that $\tilde{\mathcal{C}}_t$ outperforms under the same rule are removed. Because each change starts from a retained version, improvements in accuracy and query cost accumulate over successive iterations.

After the final proposed version is evaluated and retained or discarded, we evaluate all retained versions on a separate validation set and select the most accurate as the final compiled corpus (Supp. Sec.~\ref{sec:supp_compilation_procedure}).

% \subsection{Using the Compiled Corpus}
% \label{sec:deployment}

% At query time, the analysis agent answers new questions with the compiled corpus. The compiled corpus can also be transferred to a corpus unavailable at compile time, such as the same corpus after new videos are added. Because VCC learns how to organize a corpus, the same organization is applied to the new corpus to construct its representation, and the tools and strategies are reused without any questions about the new corpus. If the new corpus is stored in a different format, the representation and tools are first adapted to this format. 
% Supp. Sec.~\ref{sec:supp_implementation} describes how the compiled corpus is adapted and what adjustments are allowed.

\subsection{Using the Compiled Corpus}
\label{sec:deployment}

At query time, the analysis agent answers new questions with the compiled corpus. The compiled corpus can also be transferred to a corpus unavailable at compile time, such as the same corpus after new videos are added. Because VCC learns how to organize a corpus, the same organization is applied to the new corpus to construct its representation, and the tools and strategies are reused without additional training questions. If the new corpus is stored in a different format, the representation and tools are first adapted to this format.
Supp. Sec.~\ref{sec:supp_implementation} describes how the compiled corpus is adapted and what adjustments are allowed.

\begin{table}[t]
  \centering
  % \caption{\textbf{Main results in the seen corpus setting.} \edit{We evaluate two analysis agents, a retrieval agent that accesses the corpus through search tools and a shell agent that accesses it through shell commands and programs.} All agents use Qwen3.6. A row that starts with + changes only the corpus of the agent above it. We report accuracy (\%) and the average turns and tokens (in thousands) per question. \edit{VCC improves the accuracy and reduces the tokens per question of both agents.} With the compiled corpus, the shell agent achieves the highest accuracy and the lowest token usage in both sports.}
    \caption{\textbf{Main results in the seen corpus setting.} We evaluate two analysis agents, a retrieval agent that accesses the corpus through search tools and a shell agent that accesses it through shell commands and programs. All agents use Qwen3.6. For each agent, the first row uses the raw corpus, and the rows below it replace the raw corpus with a graph, a hierarchy, or the compiled corpus (VCC). We report accuracy (\%) and the average turns and tokens (in thousands) per question. VCC improves the accuracy and reduces the tokens per question of both agents. With the compiled corpus, the shell agent achieves the highest accuracy and the lowest token usage in both sports.}
  \label{tab:main_oracle}
  \begingroup
  \footnotesize
  \setlength{\tabcolsep}{1.5pt}
  \renewcommand{\arraystretch}{1.15}
  \begin{tabularx}{\columnwidth}{@{}l*{6}{>{\raggedleft\arraybackslash}X}@{}}
    \toprule
      & \multicolumn{3}{c}{Basketball}
      & \multicolumn{3}{c}{Soccer} \\
    \cmidrule(lr){2-4}\cmidrule(l){5-7}
    Method
      & \mbox{Acc.} & \mbox{Turns} & \mbox{Tok.}
      & \mbox{Acc.} & \mbox{Turns} & \mbox{Tok.} \\
    \midrule
    Retrieval agent
      & 39.5 & 13.8 & 700.1
      & 30.0 & 14.8 & 935.1 \\
    + Graph
      & 43.0 & 14.7 & 854.1
      & 34.0 & 15.0 & 929.5 \\
    + Hierarchy
      & 48.5 & 12.6 & 540.5
      & 33.5 & \textbf{14.7} & 914.8 \\
    \rowcolor[gray]{0.92}
    \textbf{+ VCC}
      & 74.0 & \textbf{8.3} & 240.2
      & 62.0 & 17.1 & 593.6 \\
    \midrule
    Shell agent
      & 45.0 & 27.7 & 464.8
      & 34.5 & 27.7 & 535.5 \\
    \rowcolor[gray]{0.92}
    \textbf{+ VCC}
      & \textbf{78.5} & 11.7 & \textbf{234.8}
      & \textbf{64.0} & 16.9 & \textbf{472.6} \\
    \bottomrule
  \end{tabularx}
  \endgroup
\end{table}

\section{Experimental Setup}
\label{sec:experiment_setup}

\paragraph{Data.}
We report results on basketball and soccer in the main paper, and on hockey in the supplementary material.
Unless stated otherwise, we use ground-truth descriptions and evaluate in the seen corpus setting.
This setting has 200 test questions per sport, and the remaining 100 are used to evaluate transfer to new corpora in the growing corpus and unseen sport settings.
Section~\ref{sec:benchmark} describes the question splits for each sport and defines the evaluation settings.

% \paragraph{Data.}
% We report results on basketball and soccer in the main paper, and on hockey in the supplementary material.
% Unless stated otherwise, we use ground-truth descriptions and evaluate in the seen corpus setting. This setting has 200 test questions per sport, and the growing corpus and unseen sport settings have 100 each. Section 3.2 describes the question splits for each sport and defines the three evaluation settings.
% % Section~\ref{sec:benchmark} defines all settings.

% \paragraph{\texorpdfstring{\edit{Analysis agents}}{Analysis agents} and baselines.}
% \edit{We evaluate two analysis agents. The \emph{shell agent} accesses the corpus through shell commands and programs, as described in Section~\ref{sec:programmatic}. The \emph{retrieval agent}, in the style of prior video agents~\cite{videoagent,deepvideodiscovery}, accesses the raw corpus through semantic, lexical, and metadata search.}

% \sh{We evaluate the \emph{shell agent}, which accesses
% the corpus through shell commands and programs as described
% in Section~\ref{sec:programmatic}. In addition, we consider a
% \emph{retrieval agent} that, like prior video agents~\cite{videoagent,deepvideodiscovery},
% accesses the raw corpus through semantic, lexical, and
% metadata search.} 

\paragraph{\texorpdfstring{Analysis agents}{Analysis agents} and baselines.}
We evaluate two instances of the analysis agent, which differ in how they access the corpus. The \emph{shell agent} is our primary analysis agent. It works directly with the corpus files through shell commands and programs, as in direct corpus interaction for text corpora~\cite{dci,grepseek}. This lets it search every corpus file, join records from different files, and compute the answer with a program, which covers the three capabilities in Section~\ref{sec:formulation}. The \emph{retrieval agent} follows prior video agents~\cite{videoagent,deepvideodiscovery} and accesses the raw corpus through semantic, lexical, and metadata search.
Both use the open-weight Qwen3.6-35B-A3B~\cite{qwen36} model with a limit of 40 turns per question. We also evaluate Qwen3.8-27B~\cite{qwen38}, a newer open-weight model, and GPT-5.6 sol~\cite{gpt56}, a stronger proprietary model. Our main comparison is between the same shell agent operating on the raw corpus and on the compiled corpus. We further evaluate the retrieval agent with two hand-designed representations inspired by prior work. The graph links the events of each game, in temporal order, to the players involved~\cite{videorag_long}. The hierarchy groups the event descriptions by season, game, period, and fixed-length segment~\cite{haven}. %
We also apply VCC to the retrieval agent using the same compilation procedure as for the shell agent.
Supp. Sec.~\ref{sec:supp_implementation} provides all the implementation details.

% \edit{Both} use the open-weight Qwen3.6-35B-A3B~\cite{qwen36} model with a limit of 40 turns per question. We also evaluate Qwen3.8-27B~\cite{qwen38}, a newer open-weight model, and GPT-5.6 sol~\cite{gpt56}, a stronger proprietary model. Our main comparison is between the same shell agent operating on the raw corpus and on the compiled corpus. We further evaluate \edit{the retrieval} agent with two hand-designed representations inspired by prior work. The graph links the events of each game, in temporal order, to the players involved~\cite{videorag_long}. The hierarchy groups the event descriptions by season, game, period, and fixed-length segment~\cite{haven}. %
% We also apply VCC to the retrieval agent using the same compilation procedure as for the shell agent.
% Supp. Sec.~\ref{sec:supp_implementation} provides all the implementation details.

\paragraph{Compilation.}
The coding agent uses Claude Opus 5.5~\cite{claudeopus55} to propose changes to the corpus. For each sport, VCC runs for ten iterations on the 300 training questions, and the final compiled corpus is selected with the 100 validation questions. For GPT-5.6, we run three iterations to limit cost. Supp. Sec.~\ref{sec:supp_compilation_procedure} describes the compilation procedure, including how changes are proposed, checked, and selected, and Supp. Sec.~\ref{sec:supp_compilation_histories} lists the changes made in each run.

% \paragraph{Metrics.}
% We report answer accuracy and query cost, which we measure by the average number of agent turns and tokens per question. A turn is one response of the agent, which can contain tool calls or a final answer.
% A Qwen3.6 judge compares each answer with the reference answer. The reference answers are short and objective, such as counts, names, and rankings, so grading only requires checking whether the two answers match. 
\paragraph{Metrics.}
We report answer accuracy and query cost, which we measure by the average number of agent turns and tokens per question. A turn is one response of the analysis agent, which can contain tool calls or a final answer. Tokens per question sum the analysis agent's input and output tokens over all turns and exclude tokens used by other models, such as the judge. A Qwen3.6 judge compares each answer with the reference answer. The reference answers are short and objective, such as counts, names, and rankings, so grading only requires checking whether the two answers match.

\begin{table}[t]
  \centering
  % \caption{\textbf{Compilation across agent models.} Compilation improves accuracy and reduces query cost for Qwen3.6 and GPT-5.6. The corpus compiled for Qwen3.6 can also be used by Qwen3.8-27B and GPT-5.6 without further compilation. All results are on basketball. We report accuracy (\%) and the average turns and tokens (in thousands) per question.}
\caption{\textbf{Compilation across agent models.} All rows use the shell agent, which is our primary analysis agent. We run it with three different agent models: Qwen3.6, Qwen3.8-27B, and GPT-5.6. Compilation improves accuracy and reduces query cost for Qwen3.6 and GPT-5.6. The corpus compiled for Qwen3.6 can also be used by Qwen3.8-27B and GPT-5.6 without further compilation. All results are on basketball. We report accuracy (\%) and the average turns and tokens (in thousands) per question.}
  \label{tab:solver}
  \begingroup
  \footnotesize
  \setlength{\tabcolsep}{4pt}
  \renewcommand{\arraystretch}{1.15}
  \begin{tabular}{lrrr}
    \toprule
    Method & Acc. & Turns & Tok. \\
    \midrule
    \multicolumn{4}{l}{\textit{Qwen3.6}} \\
    Shell agent & 45.0 & 27.7 & 464.8 \\
    \rowcolor[gray]{0.92}
    \textbf{+ VCC}
      & \textbf{78.5} & \textbf{11.7} & \textbf{234.8} \\
    \midrule
    \multicolumn{4}{l}{\textit{Qwen3.8-27B}} \\
    Shell agent & 68.0 & 21.4 & 370.7 \\
    \rowcolor[gray]{0.92}
    \textbf{+ VCC} (compiled for Qwen3.6)
      & \textbf{86.5} & \textbf{7.3} & \textbf{152.5} \\
    \midrule
    \multicolumn{4}{l}{\textit{GPT-5.6 sol}} \\
    Shell agent & 85.5 & 12.7 & 118.5 \\
    \rowcolor[gray]{0.92}
    \textbf{+ VCC}
      & 91.0 & \textbf{6.1} & \textbf{51.0} \\
    \rowcolor[gray]{0.92}
    \textbf{+ VCC} (compiled for Qwen3.6)
      & \textbf{91.5} & 8.7 & 112.4 \\
    \bottomrule
  \end{tabular}
  \endgroup
\end{table}

\section{Results}
\label{sec:experiments}

We first evaluate whether compiling the corpus improves accuracy and query cost (Section~\ref{sec:main_results}), whether other agent models also benefit from compilation (Section~\ref{sec:agents}), and whether the gains transfer to new corpora (Section~\ref{sec:generalization}). We then evaluate VCC with generated descriptions (Section~\ref{sec:perception}) and compare compilation with additional computation at query time (Section~\ref{sec:cost}).

\subsection{Main Results}
\label{sec:main_results}

Table~\ref{tab:main_oracle} shows that compiling the corpus increases the accuracy of the shell agent from 45.0\% to 78.5\% on basketball and from 34.5\% to 64.0\% on soccer. Compilation also reduces the shell agent's tokens per question from 464.8K to 234.8K on basketball and from 535.5K to 472.6K on soccer, and its turns from 27.7 to 11.7 and from 27.7 to 16.9. By comparison, the most accurate hand-designed representation reaches 48.5\% on basketball and 34.0\% on soccer with the retrieval agent, and it requires 540.5K and 929.5K tokens per question. Starting from the same retrieval agent, VCC achieves 74.0\% accuracy on basketball and 62.0\% on soccer, while using only 240.2K and 593.6K tokens per question, respectively. 
With the same agent, the compiled corpus is therefore more accurate than the best hand-designed representation and uses fewer tokens per question.

% Learning the organization of the corpus from training questions is therefore more effective than designing it by hand, in both accuracy and tokens per question. 

\begin{table}[t]
  \centering
  \caption{\textbf{Transfer to new corpora.} Arrows point from the corpus used for compilation to the test corpus. A plus marks a corpus that has grown with videos unavailable during compilation. For each test corpus, we use 100 test questions that require evidence from the newly added videos. We report accuracy (\%) and the average turns and tokens (in thousands) per question.}
  \label{tab:transfer}
  \begingroup
  \footnotesize
  \setlength{\tabcolsep}{2pt}
  \renewcommand{\arraystretch}{1.15}
  \begin{tabularx}{\columnwidth}{@{}X rrr @{\hspace{9pt}} *{3}{>{\columncolor[gray]{0.92}}r}@{}}
    \toprule
      & \multicolumn{3}{c}{Shell agent}
      & \multicolumn{3}{@{}>{\columncolor[gray]{0.92}[2pt][2pt]}c@{}}{%
        \rule[-\dimexpr\arraystretch\dp\strutbox+\aboverulesep\relax]{0pt}{0pt}%
        \textbf{+ VCC}} \\
    \noalign{\vskip-\aboverulesep}
    \cmidrule(lr){2-4}\cmidrule(l){5-7}
    \noalign{\vskip-\belowrulesep}
    Compiled on $\rightarrow$ tested on
      & Acc. & Turns & Tok.
      & \rule{0pt}{\dimexpr\arraystretch\ht\strutbox+\belowrulesep\relax}Acc.
      & Turns & Tok. \\
    \midrule
    \multicolumn{7}{@{}l}{\textit{Growing corpus}} \\
    Basketball $\rightarrow$ Basketball$^{+}$
      & 36.0 & 30.5 & 484.9
      & \textbf{72.0} & \textbf{15.0} & \textbf{318.9} \\
    Soccer $\rightarrow$ Soccer$^{+}$
      & 30.0 & 32.2 & 633.6
      & \textbf{67.0} & \textbf{16.5} & \textbf{415.4} \\
    \midrule
    \multicolumn{7}{@{}l}{\textit{Unseen sport}} \\
    Soccer $\rightarrow$ Basketball$^{+}$
      & 36.0 & 30.5 & 484.9
      & \textbf{69.0} & \textbf{14.9} & \textbf{309.1} \\
    Basketball $\rightarrow$ Soccer$^{+}$
      & 30.0 & 32.2 & 633.6
      & \textbf{66.0} & \textbf{17.6} & \textbf{433.3} \\
    \bottomrule
  \end{tabularx}
  \endgroup
\end{table}

% \begin{table}[t]
%   \centering
%   \caption{\textbf{Transfer to new corpora.} Arrows point from the corpus used for compilation to the test corpus. A plus marks a corpus that has grown with videos unavailable during compilation. Rows with the same test corpus share 100 test questions, which require evidence from the added videos. We report accuracy (\%) and the average turns and tokens (in thousands) per question.}
%   \label{tab:transfer}
%   \begingroup
%   \footnotesize
%   \setlength{\tabcolsep}{2pt}
%   \renewcommand{\arraystretch}{1.15}
%   \begin{tabularx}{\columnwidth}{@{}X rrr @{\hspace{9pt}} rrr@{}}
%     \toprule
%       & \multicolumn{3}{c}{Shell agent}
%       & \multicolumn{3}{c}{\textbf{+ VCC}} \\
%     \cmidrule(lr){2-4}\cmidrule(l){5-7}
%     Compiled on $\rightarrow$ tested on
%       & Acc. & Turns & Tok.
%       & Acc. & Turns & Tok. \\
%     \midrule
%     \multicolumn{7}{@{}l}{\textit{Growing corpus}} \\
%     Basketball $\rightarrow$ Basketball$^{+}$
%       & 36.0 & 30.5 & 484.9
%       & \textbf{72.0} & \textbf{15.0} & \textbf{318.9} \\
%     Soccer $\rightarrow$ Soccer$^{+}$
%       & 30.0 & 32.2 & 633.6
%       & \textbf{67.0} & \textbf{16.5} & \textbf{415.4} \\
%     \midrule
%     \multicolumn{7}{@{}l}{\textit{Unseen sport}} \\
%     Soccer $\rightarrow$ Basketball$^{+}$
%       & 36.0 & 30.5 & 484.9
%       & \textbf{69.0} & \textbf{14.9} & \textbf{309.1} \\
%     Basketball $\rightarrow$ Soccer$^{+}$
%       & 30.0 & 32.2 & 633.6
%       & \textbf{66.0} & \textbf{17.6} & \textbf{433.3} \\
%     \bottomrule
%   \end{tabularx}
%   \endgroup
% \end{table}

\subsection{Compilation Across Agent Models}
\label{sec:agents}

Table~\ref{tab:solver} shows that compilation also benefits other agent models. GPT-5.6 reaches 85.5\% on the raw basketball corpus. Compiling the corpus for GPT-5.6 raises its accuracy to 91.0\% and reduces its tokens per question from 118.5K to 51.0K and its turns from 12.7 to 6.1. With the compiled corpus, the open-weight Qwen3.6 improves from 45.0\% to 78.5\%, which approaches the 85.5\% of the stronger proprietary GPT-5.6 on the raw corpus.

We next test whether a corpus compiled for one agent model can be used by another. We give the corpus compiled for Qwen3.6 to Qwen3.8-27B and GPT-5.6 without further compilation. Qwen3.8-27B improves from 68.0\% to 86.5\%, which is on par with the 85.5\% of GPT-5.6 on the raw corpus. GPT-5.6 improves from 85.5\% to 91.5\%, which is comparable to the 91.0\% obtained with the corpus compiled for GPT-5.6 itself. The accuracy gains of compilation therefore carry over to agent models that were not used during compilation. The corpus compiled for Qwen3.6 also reduces GPT-5.6's turns from 12.7 to 8.7, but its tokens per question remain similar (118.5K and 112.4K), whereas the corpus compiled for GPT-5.6 reduces them to 51.0K. This difference arises because the corpus compiled for Qwen3.6 includes strategies developed for a weaker agent, such as a procedure for rechecking answers (Section~\ref{sec:analysis}). When GPT-5.6 uses this corpus, it also rechecks its answers, which corrects some of its errors but requires additional tokens even for correct answers.

% Table~\ref{tab:solver} shows that compilation also benefits other agent models. GPT-5.6 reaches 85.5\% on the raw basketball corpus. Compiling the corpus for GPT-5.6 raises its accuracy to 91.0\% and reduces its tokens per question from 118.5K to 51.0K and its turns from 12.7 to 6.1. With the compiled corpus, the open-weight Qwen3.6 improves from 45.0\% to 78.5\%, which approaches the 85.5\% of the stronger proprietary GPT-5.6 on the raw corpus.

% When GPT-5.6 uses the corpus compiled for Qwen3.6, its accuracy increases from 85.5\% to 91.5\%, which is even higher than the 91.0\% obtained with the corpus compiled for GPT-5.6 itself. With the same corpus, the open-weight Qwen3.8-27B improves from 68.0\% to 86.5\%, which is on par with the 85.5\% of GPT-5.6 on the raw corpus. The accuracy gains of compilation therefore carry over to agent models that were not used during compilation. The corpus compiled for Qwen3.6 also reduces GPT-5.6's turns from 12.7 to 8.7, but its tokens per question remain similar (118.5K and 112.4K), whereas the corpus compiled for GPT-5.6 reduces them to 51.0K. This difference arises because the corpus compiled for Qwen3.6 includes strategies developed for a weaker agent, such as a procedure for rechecking answers (Section~\ref{sec:analysis}). When GPT-5.6 uses this corpus, it also rechecks its answers, which corrects some of its errors but requires additional tokens even for correct answers.

\subsection{Transfer to New Corpora}
\label{sec:generalization}

Table~\ref{tab:transfer} reports the growing corpus and unseen sport settings. In both, the compiled corpus is transferred to a corpus that was not available at compile time, without additional training questions (Section~\ref{sec:deployment}).

\paragraph{Growing corpus.}
In this setting, new videos are added to the corpus after compilation, and every test question requires evidence from them. The representation is rebuilt over the grown corpus with the same organization, and the tools and strategies are reused. On the grown corpus, the shell agent reaches 36.0\% accuracy on basketball with the raw corpus and 72.0\% with the compiled corpus. On soccer, accuracy rises from 30.0\% to 67.0\%. Tokens per question fall from 484.9K to 318.9K on basketball and from 633.6K to 415.4K on soccer, and turns per question fall from 30.5 to 15.0 and from 32.2 to 16.5. These accuracy gains are as large as those in the seen corpus setting, which shows that what VCC learns applies to videos and records that were not available at compile time.

% Table~\ref{tab:transfer} reports the growing corpus and unseen sport settings, in which the compiled corpus is transferred without any questions about the new corpus (Section~\ref{sec:deployment}).

% \paragraph{Growing corpus.}
% A video corpus keeps growing after it is compiled. After new videos are added, the compiled corpus improves accuracy from 36.0\% to 72.0\% on basketball and from 30.0\% to 67.0\% on soccer, and it reduces tokens per question from 484.9K to 318.9K and from 633.6K to 415.4K. Turns per question also decrease from 30.5 to 15.0 and from 32.2 to 16.5. These accuracy gains are as large as those in the seen corpus setting, which shows that what VCC learns applies to videos and records that were not available at compile time.

\begin{figure*}[t]
  \centering
  \includegraphics[width=0.988\textwidth]{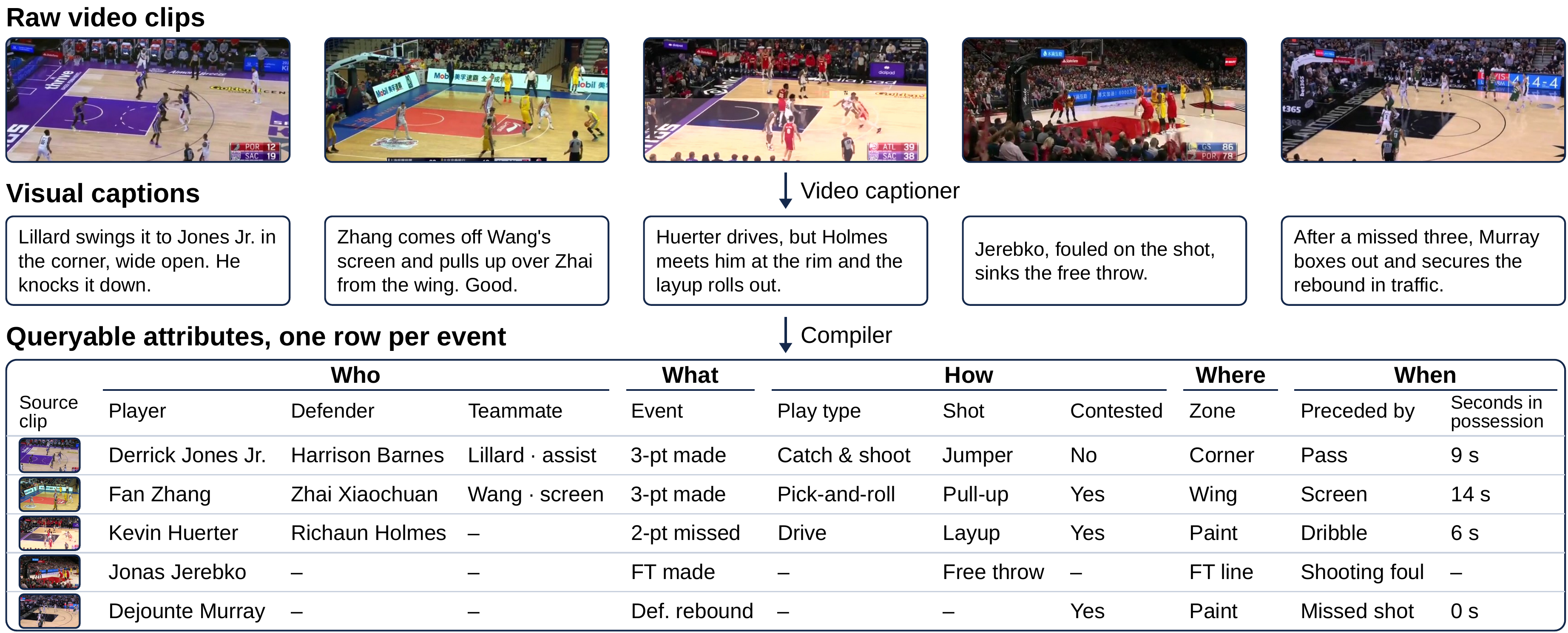}
\caption{\textbf{What VCC learns on the basketball corpus.} VCC converts the event descriptions of the video clips (top) into a table with one row per event (bottom). Each row also keeps a link to its source clip. The columns record what happened in the event, such as the players, the type of play, and the type of shot, and its context, such as the court location and the preceding event. VCC proposes this table and its columns from the training questions, without manual specification.}
  \label{fig:evolution}
\end{figure*}

% In the unseen sport setting, the corpus compiled on soccer raises basketball accuracy from 36.0\% to 69.0\%, and the corpus compiled on basketball raises soccer accuracy from 30.0\% to 66.0\%. These results are close to the 72.0\% and 67.0\% obtained when the corpus is compiled on the same sport, at a similar query cost. This transfer indicates that VCC discovers general ways of organizing and analyzing a video corpus, which remain effective beyond the sport on which they were learned. 
\paragraph{Unseen sport.}
The corpus compiled on soccer raises basketball accuracy from 36.0\% to 69.0\%, and the corpus compiled on basketball raises soccer accuracy from 30.0\% to 66.0\%. These results are close to the 72.0\% and 67.0\% obtained when the corpus is compiled on the same sport. The query cost is also similar, with 14.9 and 17.6 turns and 309.1K and 433.3K tokens per question. This transfer indicates that VCC discovers general ways of organizing and analyzing a video corpus, which remain effective beyond the sport on which they were learned.
The compiled corpus can thus be reused across related domains without constructing new training sets.

\begin{table}[t]
  \centering
\caption{\textbf{Results with generated descriptions.} Compilation improves accuracy in both sports using descriptions from LLaVA-Video-7B fine-tuned on sports videos~\cite{svibench}. Trends are similar to those with ground-truth descriptions, but description errors lower absolute accuracy. We report accuracy (\%) and average turns and tokens (in thousands) per question.}
  \label{tab:perception}
  \begingroup
  \footnotesize
  \setlength{\tabcolsep}{1.5pt}
  \renewcommand{\arraystretch}{1.15}
  \begin{tabularx}{\columnwidth}{@{}l*{6}{>{\raggedleft\arraybackslash}X}@{}}
    \toprule
      & \multicolumn{3}{c}{Basketball}
      & \multicolumn{3}{c}{Soccer} \\
    \cmidrule(lr){2-4}\cmidrule(l){5-7}
    Method
      & \mbox{Acc.} & \mbox{Turns} & \mbox{Tok.}
      & \mbox{Acc.} & \mbox{Turns} & \mbox{Tok.} \\
    \midrule
    \multicolumn{7}{@{}l}{\textit{Ground-truth descriptions}} \\
    Shell agent
      & 45.0 & 27.7 & 464.8
      & 34.5 & 27.7 & 535.5 \\
    \rowcolor[gray]{0.92}
    \textbf{+ VCC}
      & \textbf{78.5} & \textbf{11.7} & \textbf{234.8}
      & \textbf{64.0} & \textbf{16.9} & \textbf{472.6} \\
    \midrule
    \multicolumn{7}{@{}l}{\textit{Generated descriptions}} \\
    Shell agent
      & 18.0 & 28.6 & \textbf{455.2}
      & 22.0 & 33.1 & 703.6 \\
    \rowcolor[gray]{0.92}
    \textbf{+ VCC}
      & \textbf{27.0} & \textbf{18.4} & 475.6
      & \textbf{39.5} & \textbf{23.0} & \textbf{517.0} \\
    \bottomrule
  \end{tabularx}
  \endgroup
\end{table}

\subsection{Generated Descriptions}
\label{sec:perception}

The experiments above use ground-truth descriptions to separate corpus analysis from perception errors. Table~\ref{tab:perception} repeats the main comparison with descriptions generated from raw video by LLaVA-Video-7B fine-tuned on sports videos~\cite{svibench}. Accuracy remains lower than with ground-truth descriptions, but compilation increases it from 18.0\% to 27.0\% on basketball and from 22.0\% to 39.5\% on soccer, and reduces turns from 28.6 to 18.4 and from 33.1 to 23.0. We observe that agents tend to repeat searches and cross-check visual evidence to verify uncertain details. These checks accumulate tool outputs that must be processed again in subsequent turns. On basketball, these outputs remain in context, increasing tokens per turn and offsetting the savings from fewer turns (455.2K to 475.6K per question). On soccer, VCC learns to compress older tool outputs to reduce repeated context processing, and tokens per question decrease from 703.6K to 517.0K. These results show that compilation improves corpus analysis even when the descriptions contain errors. We expect the remaining gap to the ground-truth setting to narrow as video captioning models improve.

\subsection{Compilation Cost}
\label{sec:cost}

Compilation requires upfront computation, including corpus building and indexing. We test whether additional query-time computation yields similar gains by raising the raw-corpus shell agent's turn limit from 40 to 100. On the 300 basketball training questions, this increases accuracy from 44.0\% to 53.0\%, whereas the compiled corpus reaches 78.0\% under the 40-turn limit.
Using the baseline's measured average time per turn, the 100-turn allowance corresponds to a time budget of 59.5 hours. The recorded time for compilation, validation queries, and answering these questions with the compiled corpus totals 47.5 hours.
Even after including compilation and validation queries, VCC fits within the estimated 100-turn time budget while achieving 25 percentage points higher accuracy.
Giving the analysis agent more time to work on the raw corpus therefore does not match the gains from reorganizing the corpus and developing reusable tools and strategies. Furthermore, compilation incurs a one-time cost per corpus, whereas a larger turn limit increases the cost of every question. Supp.~Sec.~\ref{sec:supp_experiments_cost} details the time spent on compilation and querying, and analyzes when query-time savings recover this upfront cost.

\section{What Does VCC Learn?}
\label{sec:analysis}

% We examine VCC's changes to the representation, tools, and strategies while compiling the basketball corpus. VCC derives these changes automatically from the agent's answers and execution traces on training questions, without human input. In the representation, VCC removes duplicate event descriptions caused by overlapping video segments and organizes the events into tables with one row per event (Figure~\ref{fig:evolution}). The table columns record attributes such as the players involved, the type of play, and the court location. VCC later adds precomputed fields, such as the score difference before and after each event, to avoid recomputation across questions. In the tools, VCC adds SQL access to these tables, allowing the agent to filter and count events across games with a single statement. The event tables and SQL access are added in the first two iterations, which increase training accuracy from 44.0\% to 67.0\% and reduce tokens per question from 410.3K to 248.4K. In the strategies, VCC adds a review procedure for checking answers against supporting evidence, and four strategies for recurring analyses, such as ranking players or games that satisfy given conditions or comparing event rates between two groups of games. Together, these changes replace searches and computations repeated on the raw corpus with tables, tools, and strategies that the agent reuses across questions. Supp. Sec.~E lists all changes with their effect on accuracy and query cost at each iteration.

We examine VCC's changes to the representation, tools, and strategies while compiling the basketball corpus. VCC derives these changes automatically from the analysis agent's answers and execution traces on training questions, without human input. In the representation, VCC removes duplicate event descriptions caused by overlapping video segments and organizes the events into tables with one row per event (Figure~\ref{fig:evolution}).
\begin{figure}[t]
  \centering
  \includegraphics[width=\columnwidth]{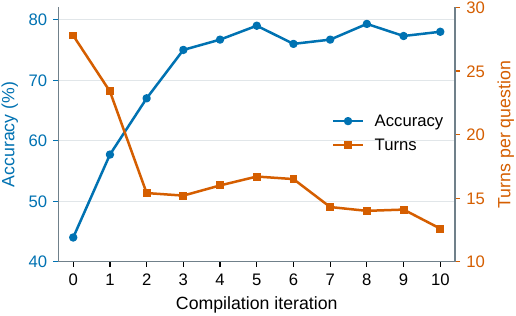}
\caption{\textbf{Compilation on the basketball corpus.} Training accuracy and turns per question after each compilation iteration. Accuracy rises and turns drop sharply in the first few iterations, when VCC organizes the events into tables with SQL access that replace repeated file searches. Later iterations refine the tables and tools and add strategies such as answer review.}
  \label{fig:trajectory}
\end{figure}
The table columns record attributes such as the players involved, the type of play, and the court location. VCC later adds precomputed fields, such as the score difference before and after each event, to avoid recomputation across questions. In the tools, VCC adds SQL access to these tables, allowing the analysis agent to filter and count events across games with a single statement. The event tables and SQL access are added in the first two iterations, which increase training accuracy from 44.0\% to 67.0\% and reduce tokens per question from 410.3K to 248.4K. Later tool changes allow up to four independent tool calls in one turn and show database values in the SQL schema, which further reduce turns. In the strategies, VCC adds a review procedure for checking answers against supporting evidence, and four strategies for recurring analyses, such as ranking players or games that satisfy given conditions or comparing event rates between two groups of games. Not every change is retained. A change to how points are assigned to scoring events lowers accuracy and is discarded. Together, these changes replace searches and computations repeated on the raw corpus with tables, tools, and strategies that the analysis agent reuses across questions. Figure~\ref{fig:trajectory} shows the training accuracy and turns after each iteration, and Supp. Sec.~\ref{sec:supp_histories_behavior} lists all changes with their effect on accuracy and query cost.

\section{Conclusion and Limitations}
\label{sec:conclusion}

We study \emph{video corpus intelligence}, the ability to find, link, and analyze evidence across a large multimodal video corpus. Video Corpus Compiler (VCC) uses evaluation feedback on training questions to iteratively improve corpus representations, tools, and strategies. These components form a compiled corpus that an analysis agent reuses for new questions. To evaluate VCC, we introduce VCI, a benchmark of 2{,}100 analytical questions over sports video corpora. Compared with the raw corpus, the compiled corpus raises the analysis agent's accuracy from 45.0\% to 78.5\% on basketball and from 34.5\% to 64.0\% on soccer, while reducing tokens per question by 49.5\% on basketball. The compiled corpus also benefits other agents and transfers to a growing corpus and an unseen sport without additional training questions. These results suggest that analytical experience can be retained in the corpus itself and reused across questions and agents. Future work could use self-play to generate and solve analytical questions without a fixed training set, and extend VCC to continually adapt the compiled corpus to incoming video streams and videos from new domains.

% We study \emph{video corpus intelligence}, the ability to find, link, and analyze evidence across a large multimodal video corpus. Video Corpus Compiler (VCC) uses evaluation feedback on training questions to iteratively improve corpus representations, tools, and strategies. These components form a compiled corpus that \edit{an analysis} agent reuses for new questions. To evaluate VCC, we introduce VCI, a benchmark of 2{,}100 analytical questions over sports video corpora. Compared with the raw corpus, the compiled corpus raises the \edit{analysis} agent's accuracy from 45.0\% to 78.5\% on basketball and from 34.5\% to 64.0\% on soccer, while reducing tokens per question by 49.5\% on basketball. The compiled corpus also benefits other agents and transfers to a growing corpus and an unseen sport without training questions from the target corpus. These results suggest that analytical experience can be retained in the corpus itself and reused across questions and agents. Future work could use self-play to generate and solve analytical questions without a fixed training set, and extend VCC to continually adapt the compiled corpus to incoming video streams and videos from new domains.

\paragraph{Limitations.}
Our evaluation is limited to sports video corpora. The compiled corpus transfers to a growing corpus and an unseen sport, but transfer beyond sports remains untested. Our main experiments also use ground-truth descriptions. With generated descriptions, compilation still improves accuracy, but accuracy remains much lower because VCC does not improve the underlying video model. Finally, compilation incurs an upfront cost, making it worthwhile only for corpora that receive many questions.

\paragraph{Acknowledgments.}
This work was supported by the Laboratory for Analytic Sciences via NC State University, ONR Award N00014-23-1-2356, the Sony Focused Research Award, NSF CAREER Award 2541848, and the Home Team Science and Technology Agency (HTX), Singapore, through a research collaboration with ST \mbox{Engineering}.

{
    \small
    \bibliographystyle{ieeenat_fullname}
    \bibliography{references}
}

\clearpage
\captionsetup{hypcap=false}
\setcounter{page}{1}
\vccsupplementcontents

\appendix
\vccsupplementlayout

\twocolumn

\suppressfloats[t]

\noindent This supplement provides the details and additional evidence behind the main paper.
Section~\ref{sec:supp_benchmark_construction} describes how VCI is built, including its corpora and splits, the taxonomy of analysis types and evidence structures, and the generation prompts and example questions.
Section~\ref{sec:supp_benchmark_validation} describes how every question is validated by question-only testing with four models from different families, evidence-provided answer validation, code-based verification of each analysis, and review by two of the authors.
Section~\ref{sec:supp_implementation} gives the implementation of the agents, the hand-designed representations, the compilation procedure, the transfer settings, and answer grading.
Section~\ref{sec:supp_experiments_cost} reports results on hockey, the effect of the optimization objectives, the robustness of the gains to judges from other model families and to human judges, compilation from the retrieval agent, additional baselines that give the raw-corpus agent Python or direct database access, accuracy by evidence structure, the contribution of each modality, and the costs of compilation and of each query.
Section~\ref{sec:supp_histories_behavior} presents the compilation histories, the selected compiled corpus, examples of how individual changes alter the analysis agent's investigation, its behavior with generated descriptions, and a failure case.

\begin{table}[t]
  \centering
  \caption{\textbf{VCI corpus statistics by sport.}
    VCI uses the full SVI-Bench corpus~\cite{svibench}. Statistical documents give player and team statistics per game and per season. Video hours are rounded to the nearest hour.}
  \label{tab:supp_corpus_coverage}
  \begingroup
  \small
  \setlength{\tabcolsep}{3pt}
  \renewcommand{\arraystretch}{1.15}
  \begin{tabular}{@{}lrrrr@{}}
    \toprule
    & Basketball & Soccer & Hockey & Total \\
    \midrule
    Leagues & 1 & 2 & 1 & 4 \\
    Seasons & 5 & 4 & 4 & 13 \\
    Games & 3,307 & 1,641 & 2,482 & 7,430 \\
    Video (h) & 2,588 & 677 & 2,405 & 5,670 \\
    Game reports & 3,307 & 1,070 & 2,482 & 6,859 \\
    Statistical documents & 9,547 & 7,771 & 9,130 & 26,448 \\
    \bottomrule
  \end{tabular}
  \endgroup

  \vspace{1.2em}
  \caption{\textbf{Question splits.}
    Each sport has 700 questions. Training questions guide compilation, validation questions select the final version, and growing-corpus test questions require evidence from the added season.}
  \label{tab:supp_question_splits}
  \begingroup
  \small
  \setlength{\tabcolsep}{3pt}
  \renewcommand{\arraystretch}{1.15}
  \begin{tabular}{@{}lrrrr@{}}
    \toprule
    Split & Basketball & Soccer & Hockey & Total \\
    \midrule
    Training & 300 & 300 & 300 & 900 \\
    Validation & 100 & 100 & 100 & 300 \\
    Seen-corpus test & 200 & 200 & 200 & 600 \\
    Growing-corpus test & 100 & 100 & 100 & 300 \\
    \midrule
    Total & 700 & 700 & 700 & 2,100 \\
    \bottomrule
  \end{tabular}
  \endgroup
\end{table}

\section{VCI Benchmark Construction}
\label{sec:supp_benchmark_construction}

\begin{figure*}[t]
  \includegraphics[width=\textwidth]{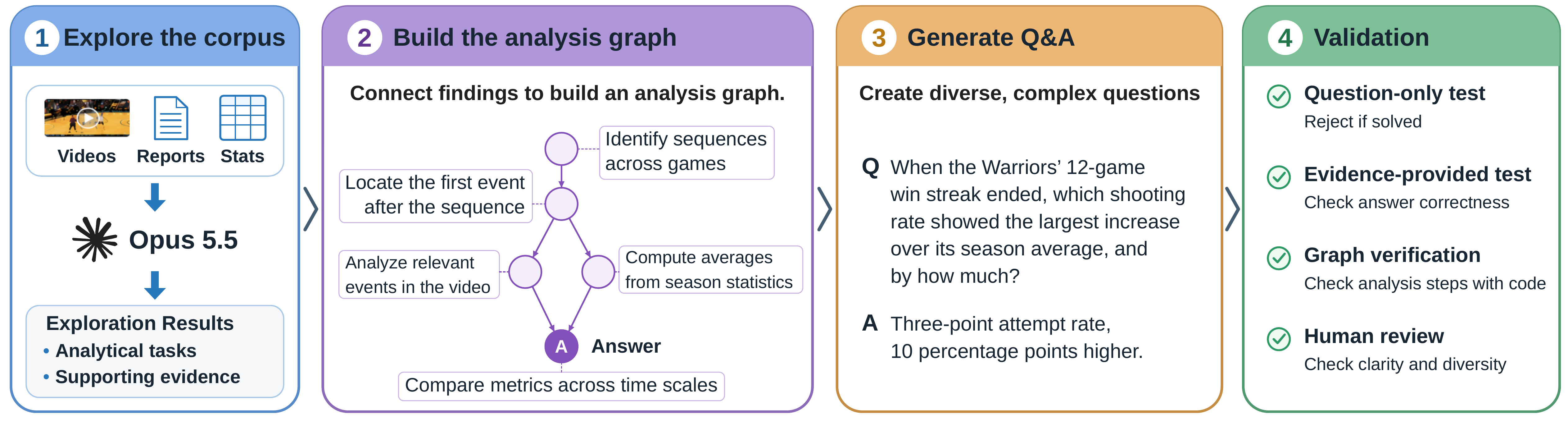}
  \caption{\textbf{VCI benchmark construction and validation.}
    In corpus exploration, Claude Opus 5.5 writes and runs code over the event logs, reports, and statistics of many games,
    carries out concrete analyses, and records each result with the records that support it.
    It then connects these findings into an analysis graph and formulates a question that requires the connected analyses.
    Validation (Supp. Sec.~\ref{sec:supp_benchmark_validation}) removes questions answerable without the corpus,
    checks the answer against an independently derived one, verifies each analysis step by executing code,
    and ends with human review of clarity and diversity.}
  \label{fig:supp_benchmark_pipeline}
\end{figure*}

Figure~\ref{fig:supp_benchmark_pipeline} summarizes benchmark construction and validation.
We use Claude Opus 5.5~\cite{claudeopus55} as the agent for every construction step.
The following subsections describe the corpora and question splits (Supp. Sec.~\ref{sec:supp_corpora_splits}), the taxonomy that defines the categories of analysis and evidence (Supp. Sec.~\ref{sec:supp_taxonomy}), the construction of analysis graphs and questions (Supp. Sec.~\ref{sec:supp_question_generation}), and the prompts and examples used in construction (Supp. Sec.~\ref{sec:supp_generation_prompts}).

\subsection{Corpora and Question Splits}
\label{sec:supp_corpora_splits}

We use the SVI-Bench~\cite{svibench} corpora described in Section~\ref{sec:benchmark}. Table~\ref{tab:supp_corpus_coverage} gives statistics by sport, including the additional seasons used for growing-corpus evaluation.
Compilation uses basketball seasons 2018--19 through 2021--22, soccer seasons 2021--22 through 2023--24, and hockey seasons 2019--20, 2021--22, and 2022--23.
Growing-corpus evaluation adds 2022--23 for basketball, 2024--25 for soccer, and 2023--24 for hockey.
The expanded corpora retain the earlier seasons to keep evidence gathering and analysis challenging over a large corpus, while allowing questions to combine new and previously available evidence.

\paragraph{Corpus records and video windows.}
We use the game records and video clips of SVI-Bench~\cite{svibench} as provided.
A game can have reports, statistics, and clip records, and player and team records contain entity information and season statistics.
A clip record stores its video interval, period, game-clock interval, and the events in the clip. Each event has a timestamp, the running score, and a description of the participants, the action, and sport-specific details such as shot location, passing direction, or puck location.
These event descriptions are the ground-truth descriptions of Section~\ref{sec:benchmark}. SVI-Bench derives them from the human-derived play-by-play logs of league data providers and aligns them with the video.
The clips are short windows around game events, with mean durations of 10.9 seconds for basketball, 12.9 for soccer, and 12.1 for hockey. Adjacent clips in SVI-Bench can overlap, so the same event can appear in more than one clip record.

\paragraph{Question selection.}
The split sizes and evaluation settings are defined in Section~\ref{sec:benchmark} and summarized in Table~\ref{tab:supp_question_splits}.
Training, validation, and seen-corpus test questions are selected from validated candidates constructed over the earlier-season corpora, using the stratified sampling and review described in Supp. Sec.~\ref{sec:supp_review_curation}.
Growing-corpus test questions are constructed separately over the expanded corpora, as described next.

\paragraph{Constructing questions for the added season.}
Candidates for growing-corpus evaluation are generated over the expanded corpora using the procedure in Supp. Sec.~\ref{sec:supp_question_generation}.
Additional generation instructions require indispensable evidence from the added season. Removing that evidence must make the answer indeterminable, rather than merely remove a cited example.
This evidence may support any intermediate analysis, and earlier-season evidence may also be used.
The agent must identify the analysis that requires the new-season evidence and explain this dependency in the answer derivation.
The instructions discourage cross-season comparisons added solely to satisfy this condition.
Corpus-wide counts, rankings, and comparisons use the records actually available in the expanded corpus.

\paragraph{Other evaluation settings.}
The unseen-sport setting reuses these target-sport test questions as defined in Section~\ref{sec:benchmark}. Supp. Sec.~\ref{sec:supp_adaptation_transfer} details system adaptation.
Question construction and validation use ground-truth evidence.
Generated-description evaluation follows the setting in Section~\ref{sec:benchmark}. It replaces the event descriptions while preserving the resulting questions and answers. Supp. Sec.~\ref{sec:supp_models_execution} specifies the video model and generation settings.

\subsection{Analytical Question Taxonomy}
\label{sec:supp_taxonomy}

\paragraph{Staged construction.}
Creating an analytical question requires exploring the corpus to find what can be analyzed and with which evidence. Doing this from scratch for every question is costly and leaves less effort for composing the question itself.
We therefore separate taxonomy exploration from question construction. The first stage defines categories along the dimensions in Section~\ref{sec:benchmark}, deriving the analysis types from the corpus. Question construction (Supp. Sec.~\ref{sec:supp_question_generation}) then uses these categories to guide its exploration and records the analyses and evidence each question requires, which lets curation track coverage.

\paragraph{Taxonomy exploration.}
The agent explores entities, report facts, statistics, event sequences, and game-state changes across games, generalizing concrete observations into recurring information needs. For example, a particular score transition becomes a lead change.
Repeated exploration and human review add missing categories and merge overlapping ones. Categories reflect what an analysis must establish, not player names, raw fields, wording, answer format, or evidence source alone.
Figure~\ref{prompt:supp_exploration} shows the prompt. The following paragraphs describe each dimension's categories.

\paragraph{Evidence structure.}
Evidence structure describes what evidence an analysis needs and how that evidence is spread across the corpus. It captures the demands of gathering evidence, separately from the analysis performed on it.
It has four aspects. Source is the type of record, scope is the range of the investigation, granularity is the unit of evidence inspected, and dispersion is how far apart the required pieces lie. Table~\ref{tab:supp_evidence_structure} lists the categories for each aspect.
Annotations are assigned to individual analyses rather than only to the final question, because the required evidence can change within one question. In Figure~\ref{example:supp_hockey}, a report identifies a comeback before individual goal descriptions establish a shared visual attribute.
An analysis that combines earlier results is annotated with the evidence behind all of them.
Scope and granularity are annotated separately. A season-wide investigation can require individual events, while a single-game investigation can require evidence from separated video segments.

\paragraph{Analysis types and subtypes.}
An analysis type describes what an analysis must establish from its evidence, such as a count, a ranking, or a change over time. Evidence structure describes what is gathered, and the analysis type describes what is done with it.
Types are shared across sports, while subtypes specify more concrete tasks and can differ by sport. The taxonomy contains 22 types, with 186 subtypes for basketball and 185 each for soccer and hockey. Table~\ref{tab:supp_analysis_types} lists all 22 types with example subtypes, and the full list of subtypes is released with the benchmark.
For example, aggregation subtypes include counting distinct entities, totaling quantities, calculating proportions, and aggregating within a condition or group. Reconstructing a score progression and reconstructing a player's participation over time are different subtypes of state reconstruction.
Moving from one game to many games changes the scope rather than creating a new subtype.

\paragraph{Composition.}
Composition describes how the analyses in a question depend on one another. Evidence structure and analysis type characterize each analysis, whereas composition characterizes how their results combine to reach the answer. We record it as an analysis graph, in which an edge indicates that one analysis requires the result of another.
Dependencies take two main forms. An intermediate result can restrict the evidence examined next or supply a quantity for a later calculation, and separate branches can establish quantities that are later compared.
A recorded dependency must be necessary to resolve the problem. Several unrelated facts about the same game do not form a composed task merely because they can be listed together.
The construction instructions therefore require the agent to explain which earlier findings each analysis needs, rather than treating the number of steps as the composition.

\paragraph{Coverage in the final questions.}
Tables~\ref{tab:supp_question_type_distribution} and~\ref{tab:supp_question_evidence_distribution} show how the 2{,}100 questions cover the taxonomy. The first counts the analysis types used for each sport and reports the size and depth of the analysis graphs, and the second gives the percentages for source, scope, granularity, and dispersion.
A question counts toward every category required by any of its analyses. For example, a question that looks up a report and then compares events counts toward the categories of both steps.

\subsection{Question Construction}
\label{sec:supp_question_generation}

This stage builds each question using the categories defined in Supp. Sec.~\ref{sec:supp_taxonomy}, following the analysis-graph procedure in Section~\ref{sec:benchmark}.
We use Claude Opus 5.5 as the agent to explore the corpus and carry out concrete analyses, connect the analyses a question needs into an analysis graph, and write the question and answer from that graph.
The graph and its recorded evidence are kept with each question for validation (Supp. Sec.~\ref{sec:supp_benchmark_validation}).

\paragraph{Corpus exploration.}
The agent receives the corpus and the taxonomy.
Unlike taxonomy exploration, which identifies the kinds of analysis the corpus supports, this exploration carries out concrete analyses and records their results and supporting evidence.
It moves between programmatic exploration across many records and inspection of individual records, and follows promising observations into related records before committing to a problem.\vadjust{\vfill\penalty-10000}
Figure~\ref{prompt:supp_analysis_construction} shows the prompt that covers this step, graph construction, and the initial question.

\paragraph{Analysis graph construction.}
The analyses from corpus exploration are then connected into an analysis graph. Each node is an analysis that produces a concrete result, annotated with its analysis type and evidence structure, and an edge indicates that one result is required to carry out another. The graph ends in a single analysis whose result is the answer.
An earlier result can determine a later analysis's target entity, candidate set, comparison group, time interval, condition, or input quantity, and several independent results can be combined. Only the analyses and dependencies needed to resolve the problem are kept.
Each dependency records how the earlier result determines the later analysis. For a broad or exhaustive search, it also records the evidence searched and the operation, so that validation can recheck the result over all qualifying cases (Supp. Sec.~\ref{sec:supp_benchmark_validation}).

\paragraph{Question and answer formulation.}
The question is then written from the completed graph (Section~\ref{sec:benchmark}). It states the sporting situation and the conditions that define the problem, asks only for the final target, and keeps intermediate results hidden.
The answer is one coherent result, such as a number, an entity, a small set, an ordered sequence, or a before-and-after change, while supporting findings and calculations remain in the answer derivation, which is stored separately for validation.
A separate revision step then rewrites the question to read naturally, without changing the supporting graph, evidence, or answer. Figure~\ref{prompt:supp_question_formulation} shows the prompt for this revision.

\subsection{Generation Prompts and Examples}
\label{sec:supp_generation_prompts}

Figures~\ref{prompt:supp_exploration}--\ref{prompt:supp_question_formulation} show the prompts for taxonomy exploration, analysis construction, and question revision, in the order they are used.
The additional-season generation condition supplements these instructions with the evidence-necessity requirements described in Supp. Sec.~\ref{sec:supp_corpora_splits}.
Figures~\ref{example:supp_basketball}--\ref{example:supp_hockey} give final benchmark questions, answers, analyses, and dependencies.
The prompts in this supplement omit file paths, tool-specific identifiers, and long output schemas, and keep the instructions to the model.

The examples cover different combinations of the dimensions in Supp. Sec.~\ref{sec:supp_taxonomy}, as described in their captions.
Table~\ref{tab:supp_more_examples} adds questions from all three sports and from single-game to corpus-wide scopes, including questions that depend on visual attributes recorded in the event descriptions and questions that test a claim from a game report or a common belief against the records.

\vccwidepages
\begin{table*}[!ht]
  \centering
  \caption{\textbf{Evidence structure.}
    Each analysis is annotated along four aspects.
    Source is the type of record that provides the evidence,
    scope is the range of the investigation,
    granularity is the unit of evidence inspected,
    and dispersion is how far apart the required pieces of evidence lie in the corpus.
    Each source stores its records line by line, and a cluster is a run of adjacent lines in one source,
    such as consecutive events in a game log or neighboring sentences in a report.
    Video evidence is accessed through the timestamped event descriptions of each clip.}
  \label{tab:supp_evidence_structure}
  \begingroup
  \small
  \setlength{\tabcolsep}{3pt}
  \renewcommand{\arraystretch}{2.3}
  \begin{tabular}{@{}p{0.10\textwidth}p{0.17\textwidth}p{0.705\textwidth}@{}}
    \toprule
    Aspect & Category & Description \\
    \midrule
    Source
      & Video
      & Fine-grained evidence about actions, participants, event order,
        and the circumstances of a play. \\
      & Reports
      & Narrative evidence about games, events, participants,
        and surrounding circumstances. \\
      & Statistics
      & Structured quantitative records about players and teams. \\
    \midrule
    Scope
      & Single-game
      & The investigation is bounded to one game. \\
      & Multi-game
      & The investigation requires evidence from multiple games,
        without treating an entire season as the unit of analysis. \\
      & Season
      & The investigation or conclusion concerns a season. \\
      & Corpus-wide
      & The investigation ranges across the available corpus rather
        than a previously identified game, subset, or single season. \\
    \midrule
    Granularity
      & Clip
      & A short video segment containing one or more nearby events. \\
      & Event
      & An individual play or recorded action. \\
      & Possession
      & A connected sequence of actions during a possession. \\
      & Period
      & A quarter, half, or period, including overtime,
        depending on the sport. \\
      & Game
      & A game considered as a unit of evidence or analysis. \\
      & Season
      & A season-level record, pattern, or aggregate. \\
    \midrule
    Dispersion
      & Localized
      & The required evidence lies within one compact region
        of the corpus. \\
      & Clustered
      & Multiple pieces of evidence remain within one coherent
        local cluster. \\
      & Distributed
      & Evidence must be gathered from distinct, separated clusters. \\
      & Widely dispersed
      & Evidence spans clusters broadly separated across a substantial
        part of the relevant season or corpus. \\
    \bottomrule
  \end{tabular}
  \endgroup
\end{table*}
\clearpage

\begin{table*}[!ht]
  \centering
  \caption{\textbf{Analysis types and example subtypes.}
    The 22 types describe the kinds of analysis supported by the corpus.
    Subtypes specify more concrete analytical tasks within each type.
    The taxonomy has 186 subtypes for basketball and 185 each for soccer and hockey, and the table lists examples.}
  \label{tab:supp_analysis_types}
  \begingroup
  \small
  \setlength{\tabcolsep}{3pt}
  \renewcommand{\arraystretch}{1.28}
  \begin{tabular}{@{}>{\raggedright\arraybackslash}p{0.29\textwidth}>{\raggedright\arraybackslash}p{0.36\textwidth}>{\raggedright\arraybackslash}p{0.325\textwidth}@{}}
    \toprule
    Analysis type & Description & Example subtypes \\
    \midrule
    Aggregation / Quantification
      & Combine observations into quantitative summaries.
      & The total number of shots; the share that scored. \\
    Anomaly / Exception Detection
      & Identify cases that depart from a relevant pattern
        or comparison group.
      & An unusually high score; a rare sequence of events. \\
    Association / Conditional Pattern Analysis
      & Examine co-occurrence and conditional relationships
        without assuming causation.
      & How often an action was followed by a goal. \\
    Causal / Explanatory Reasoning
      & Recover an explanation when the corpus provides
        an explicit basis for it.
      & A coach's stated reason for a loss; an injury's reported effect on a team. \\
    Classification / Typing
      & Determine which meaningful category describes an item or case.
      & Left- versus right-handed shots. \\
    Comparison / Ranking
      & Compare cases or order them under a stated criterion.
      & Players ranked by the number of points they scored. \\
    Derived Computation
      & Compute information not directly stated in the records.
      & Points scored per minute played. \\
    Discovery / Identification
      & Identify an initially unknown entity, game, event,
        segment, or record from descriptive evidence.
      & A player identified from a description. \\
    Distribution / Variability Characterization
      & Describe how observations are spread, concentrated,
        or variable.
      & How much a player's scoring varied across games. \\
    Enumeration / Set Recovery
      & Recover all items satisfying a condition.
      & All games in which a team came from behind to win. \\
    Evidence Sufficiency / Missingness
      & Determine whether the available evidence is complete
        and reliable enough to support a conclusion.
      & Whether the records cover all relevant games. \\
    Factual Understanding
      & Establish a concrete fact about an event, participant,
        game, season, or surrounding context.
      & Who made a pass; how many points a player scored. \\
    Grouping / Similarity / Archetype Discovery
      & Discover similar cases and recurring patterns
        without requiring predefined categories.
      & Players with similar scoring and passing patterns. \\
    Provenance / Evidence Attribution
      & Trace a fact to its supporting record, entity,
        event, or speaker.
      & Which report supports a claim; who made a quoted statement. \\
    Reconciliation
      & Resolve duplicate, partial, or differently described
        records into a coherent account.
      & Whether two records describe the same player or event. \\
    Relational Understanding
      & Identify relationships among entities, events,
        game states, and contextual facts.
      & Who passed to whom; which team a player belonged to. \\
    Sequence / Episode Understanding
      & Determine how events form a connected episode
        or recurring sequence.
      & How a team went from losing to taking the lead. \\
    Situational / Spatial Understanding
      & Determine the location and local circumstances of an event.
      & Where a shot was taken; whether a defender was nearby. \\
    State Reconstruction
      & Recover an evolving state from observations across
        time or records.
      & How the score and leading team changed during a game. \\
    Temporal Understanding
      & Determine when events occur and how their times are related.
      & The order of two events; the time between them. \\
    Trend / Change Detection
      & Identify changes, shifts, or reversals over time.
      & How a player's scoring changed from game to game. \\
    Verification
      & Determine whether the evidence supports a claim.
      & Whether a reported event occurred or a claimed total is correct. \\
    \bottomrule
  \end{tabular}
  \endgroup
\end{table*}
\clearpage

\begin{table*}[!ht]
\centering
\caption{\textbf{Analysis types in the final VCI questions.} Each column covers 700 questions. A question is counted once for each type used by at least one of its analyses, so the counts are not mutually exclusive. Graph depth is the number of analyses on the longest directed path, including its first and last analyses.}
\label{tab:supp_question_type_distribution}
\begingroup\small\setlength{\tabcolsep}{14pt}\renewcommand{\arraystretch}{1.04}
\begin{tabular}{@{}>{\raggedright\arraybackslash}p{0.46\textwidth}rrr@{}}
\toprule
Analysis type & Basketball & Soccer & Hockey \\
\midrule
Aggregation / Quantification & 397 & 363 & 314 \\
Anomaly / Exception Detection & 11 & 16 & 12 \\
Association / Conditional Pattern Analysis & 22 & 36 & 15 \\
Causal / Explanatory Reasoning & 7 & 37 & 29 \\
Classification / Typing & 121 & 168 & 132 \\
Comparison / Ranking & 326 & 316 & 271 \\
Derived Computation & 174 & 209 & 97 \\
Discovery / Identification & 258 & 96 & 211 \\
Distribution / Variability Characterization & 64 & 25 & 15 \\
Enumeration / Set Recovery & 423 & 457 & 482 \\
Evidence Sufficiency / Missingness & 4 & 7 & 35 \\
Factual Understanding & 218 & 211 & 209 \\
Grouping / Similarity / Archetype Discovery & 9 & 17 & 13 \\
Provenance / Evidence Attribution & 3 & 8 & 16 \\
Reconciliation & 17 & 11 & 16 \\
Relational Understanding & 161 & 167 & 285 \\
Sequence / Episode Understanding & 89 & 177 & 107 \\
Situational / Spatial Understanding & 33 & 52 & 39 \\
State Reconstruction & 168 & 200 & 165 \\
Temporal Understanding & 135 & 114 & 166 \\
Trend / Change Detection & 131 & 138 & 156 \\
Verification & 12 & 9 & 24 \\
\midrule
Mean analyses per question & 5.82 & 5.94 & 5.93 \\
Mean graph depth & 4.13 & 4.10 & 4.13 \\
\bottomrule
\end{tabular}\endgroup

\vspace{2.2em}
\caption{\textbf{Evidence structure in the final VCI questions.} Values are percentages of the 700 questions for each sport. A category is counted when at least one analysis uses evidence of that kind, and the same fact can appear in several sources. A question can combine categories within the same aspect. Video evidence is accessed through event descriptions.}
\label{tab:supp_question_evidence_distribution}
\begingroup\small\setlength{\tabcolsep}{14pt}\renewcommand{\arraystretch}{1.04}
\begin{tabular}{@{}llrrr@{}}
\toprule
Aspect & Category & Basketball & Soccer & Hockey \\
\midrule
Source & Video & 86.3 & 69.0 & 84.0 \\
 & Reports & 58.7 & 22.9 & 64.3 \\
 & Statistics & 37.0 & 48.4 & 37.1 \\
\midrule
Scope & Single-game & 71.0 & 47.9 & 64.0 \\
 & Multi-game & 43.6 & 33.7 & 45.6 \\
 & Season & 25.9 & 31.4 & 29.7 \\
 & Corpus-wide & 32.0 & 49.0 & 42.6 \\
\midrule
Granularity & Clip & 5.7 & 7.6 & 6.0 \\
 & Event & 58.4 & 59.6 & 75.1 \\
 & Possession & 14.9 & 26.6 & 8.6 \\
 & Period & 31.1 & 20.9 & 22.4 \\
 & Game & 77.1 & 67.0 & 81.4 \\
 & Season & 24.6 & 40.7 & 33.1 \\
\midrule
Dispersion & Localized & 56.3 & 37.1 & 56.1 \\
 & Clustered & 37.9 & 29.1 & 32.4 \\
 & Distributed & 59.9 & 49.3 & 56.4 \\
 & Widely dispersed & 44.0 & 69.3 & 65.4 \\
\bottomrule
\end{tabular}\endgroup
\end{table*}
\clearpage

\makeatletter
\@namedef{vcc@caption@prompt:supp_exploration}{\textbf{Taxonomy exploration prompt.} The agent identifies and refines analysis types and subtypes by examining evidence across games.}
\makeatother
\begin{vccpromptboxsingle}{Taxonomy exploration}{prompt:supp_exploration}
\vccpromptheading{Inputs}
\begin{itemize}
  \item Corpus root: \texttt{\{CORPUS\_ROOT\}}
  \item Output root: \texttt{\{OUTPUT\_ROOT\}}
\end{itemize}

\vccpromptheading{Task}
Examine multiple games across event descriptions, reports, and statistics to identify the information and analytical tasks that the corpus supports. Consider entities and their relationships, facts described in reports, quantities that can be recovered or computed, event patterns and sequences, and changes in game state, across both nearby events and evidence separated by longer intervals.

Generalize concrete examples into broad analysis types and subtypes that distinguish the specific aspects analyzed. Do not treat individual names, game-specific values, or raw field names as categories. Distinguish analytical tasks by what must be understood or determined, rather than by wording, answer format, or evidence source alone.

Continue exploring additional games to identify missing categories and consolidate overlapping ones.

\vccpromptheading{Output}
Save the taxonomy under the output root, with a definition for each analysis type and for each of its subtypes.
\end{vccpromptboxsingle}

\makeatletter
\@namedef{vcc@caption@prompt:supp_analysis_construction}{\textbf{Analysis construction prompt.} The agent explores the corpus, records each analysis with its result, supporting evidence, and dependencies in an analysis graph, and writes an initial question and answer from the graph.}
\@namedef{vcc@aliases@prompt:supp_analysis_construction}{\label{prompt:supp_analysis_construction_part2}\label{prompt:supp_analysis_construction_part3}}
\makeatother
\begin{vccpromptflow}{Analysis construction}{prompt:supp_analysis_construction}
You are generating grounded analytical questions over a \texttt{\{SPORT\}} corpus.

\vccpromptheading{1. Inputs}
\begin{itemize}
  \item Corpus root: \texttt{\{CORPUS\_ROOT\}}
  \item Analysis types and subtypes (Supp. Sec.~\ref{sec:supp_taxonomy}): \texttt{\{ANALYSIS\_TAXONOMY\}}
  \item Evidence structure definitions (Table~\ref{tab:supp_evidence_structure}): \texttt{\{EVIDENCE\_STRUCTURE\}}
  \item Output root: \texttt{\{OUTPUT\_ROOT\}}
\end{itemize}

\vccpromptheading{2. Overall generation objective}
Generate diverse, grounded analytical tasks through broad exploration of the corpus, prioritizing the quality of each task over the number produced. Each task should be a coherent research problem whose answer is worth discovering and whose information requirements form genuine dependencies.

\vccpromptheading{3. Analysis types, subtypes, and evidence structure}
Assign each analysis an analysis type and subtype from the supplied definitions, and annotate its evidence with source, scope, granularity, and dispersion according to the evidence it actually requires. These annotations describe each analysis's evidence needs and do not prescribe its position in the analysis graph.

\par\vccfigurealias{prompt:supp_analysis_construction_part2}

\vccpromptheading{4. Corpus exploration and problem discovery}
Explore the corpus before committing to a research problem, moving between programmatic exploration and contextual inspection rather than relying predominantly on one mode. Follow promising observations into related records and analyses. Observations need not already constitute a complete question. From them, formulate one coherent inquiry whose findings matter together in resolving it. Do not manufacture a problem merely to fit a category or a fixed question template.

\vccpromptheading{5. Analysis graph construction}
A node represents an analysis that produces a concrete result. An edge $X \rightarrow Y$ means that the result of $X$ is required to carry out $Y$. The graph must end in one final analysis whose result is the answer, and each result must be grounded in corpus evidence or earlier results.

Seek varied dependencies. An earlier result may determine a later analysis's target entity or event, candidate set, comparison group, time interval, condition, input quantity, or interpretation, and several independently obtained results may need to be combined. Retain only analyses and dependencies needed to resolve the problem. Do not add background facts, redundant checks, or unnecessary analyses merely to enlarge the graph.

\par\vccfigurealias{prompt:supp_analysis_construction_part3}

\vccpromptheading{6. Question and answer requirements}
Write a direct question that states the sporting situation and the conditions needed to define the problem, then asks only for the final analytical target. Keep key intermediate results and solution steps hidden, and do not reveal a small set of candidate answers that allows the question to be answered without resolving the evidence.

The answer must contain one coherent result. Valid forms include a number, entity, category, a small set or pair whose members jointly form one result, an ordered sequence, a before-and-after change, or a concise proposition. A single sentence is not sufficient if it bundles independently reportable answers. Keep supporting findings, calculations, and explanatory detail in the answer derivation rather than in the final answer.

\vccpromptheading{7. Evidence and output records}
Save structured JSON records under the output root. Each record contains the question, answer, answer derivation, and analysis graph. Each node records its analysis, analysis type and subtype, evidence structure, result, and supporting evidence references. Each edge records which earlier result is required and why. For a broad or exhaustive search, the node also records the evidence set searched and the operation applied. Keep enough detail to check each analysis result and the final answer against the corpus.

\vccpromptheading{8. Diversity across tasks}
Seek substantively different research problems by varying the phenomena, evidence requirements, investigation scopes, relationships among findings, and final information targets. Changing only names, dates, thresholds, or wording provides weaker diversity. Let answer forms emerge from the research problems rather than choosing a desired answer value first or forcing uniform coverage of answer categories.
\end{vccpromptflow}
\clearpage

\makeatletter
\@namedef{vcc@caption@prompt:supp_question_formulation}{\textbf{Question revision prompt.} The model revises question wording while preserving the analytical task, supporting analyses, and answer.}
\makeatother
\begin{vccpromptflow}{Question revision}{prompt:supp_question_formulation}
Revise the supplied analytical QA item so that its question reads like a natural question asked by a person. The analytical task is already fixed. Change only the question wording, and preserve the answer and all supporting analysis records. The revised question must define the same problem and require the same analyses.

\vccpromptheading{1. Natural and self-contained wording}
Use ordinary language about the underlying sport. Prefer direct wording that is easy to parse and focuses on the information sought rather than the mechanics of solving the task. Do not shorten a question merely for brevity.

\vccpromptheading{2. Describe the sporting situation}
Describe the events and participants rather than the dataset, storage format, or annotation system. Avoid references to fields, tags, rows, identifiers, or facts being ``logged'' or ``recorded,'' unless provenance, disagreement, or missing evidence is itself part of what the question asks.

\vccpromptheading{3. Keep the analysis process hidden}
Express the information need rather than a sequence of research operations. Convert instructions such as searching, reconstructing, or determining one thing before another into the conditions they represent. Keep key intermediate results hidden, retaining one only when it is needed as natural context to identify the intended situation.

\vccpromptheading{4. Preserve discriminative context}
Keep information that identifies the intended situation, defines the scope, or establishes a qualifying or comparison condition, and remove repetition or details that merely reveal the solution path. An exact date or final score may be redundant when the question already identifies a distinctive performance, matchup, or milestone, but a date, score, margin, or time that defines the task must stay. Do not invent new clues or make the question cryptic or ambiguous.

\vccpromptheading{5. Make the requested answer clear}
The required answer should follow naturally from the question. Preserve the intended referent, qualifying and comparison conditions, number of requested items, and relationships among answer components.

Make the smallest change needed, and leave the question unchanged if it already satisfies these requirements.
\end{vccpromptflow}
\clearpage

\makeatletter
\@namedef{vcc@caption@example:supp_basketball}{\textbf{Basketball question and supporting analyses.} Two independent corpus-wide results are combined before chained calculations and a ranking. Each analysis lists its evidence structure as source, scope, granularity, and dispersion (Table~\ref{tab:supp_evidence_structure}).}
\@namedef{vcc@aliases@example:supp_basketball}{\label{example:supp_basketball_part2}}
\makeatother
\begin{vcccompactexample}{Basketball example: linking team changes with scoring records}{example:supp_basketball}
\vccfigurealias{example:supp_basketball_part2}

\textbf{Question.} From 2018--19 through 2021--22, among players who changed teams during a season and scored for both teams in games between them, who had the largest increase in total points after the move?

\textbf{Answer.} Harrison Barnes.

\textbf{Evidence.} Player appearances and scoring statistics across four basketball seasons.

\begin{enumerate}
\item \textbf{Recover team histories.} Across all 2,657 games, identify the teams each player represented within each season and order them by the player's first dated appearance for each team. Harrison Barnes played for Dallas before Sacramento in 2018--19.
\vccstructure{Statistics, Corpus-wide, Season, Widely dispersed}

\item \textbf{Group scoring records.} Total each player's points by season, team, and opponent. Barnes's records contain 15 points for Dallas against Sacramento and 34 for Sacramento against Dallas.
\vccstructure{Statistics, Corpus-wide, Game, Widely dispersed}

\item \textbf{Identify qualifying cases.} Combine the team histories and scoring records. Retain player--season team pairings in which the player represented both teams and scored for each side in games between them that season. There are 27 qualifying cases.
\vccstructure{Statistics, Corpus-wide, Season, Widely dispersed}

\item \textbf{Total points before the move.} For each qualifying case, sum the player's points against the later team while representing the earlier team. Barnes scored 15 points for Dallas against Sacramento.
\vccstructure{Statistics, Corpus-wide, Season, Widely dispersed}

\item \textbf{Total points after the move.} Sum the player's points against the earlier team while representing the later team. Barnes scored 16 and 18 points for Sacramento against Dallas, totaling 34.
\vccstructure{Statistics, Corpus-wide, Season, Widely dispersed}

\item \textbf{Calculate the increases.} Subtract the earlier-team total from the later-team total for all 27 cases. Barnes's increase is $34-15=19$ points.
\vccstructure{Statistics, Corpus-wide, Season, Widely dispersed}

\item \textbf{Find the largest increase.} Rank the increases. Barnes's 19-point increase is uniquely largest. Greg Monroe is next with 17.
\vccstructure{Statistics, Corpus-wide, Season, Widely dispersed}

\end{enumerate}
\textbf{Composition.} Analyses 1 and 2 independently recover team histories and scoring totals. Analysis 3 combines them to identify qualifying cases. Analyses 4 and 5 calculate the before- and after-move totals, which analysis 6 uses to compute increases. Analysis 7 ranks those increases.
\end{vcccompactexample}
\clearpage

\makeatletter
\@namedef{vcc@caption@example:supp_soccer}{\textbf{Soccer question and supporting analyses.} One reconstructed score sequence supports the analyses that define and compare the win rates. Evidence structure is listed as in Figure~\ref{example:supp_basketball}.}
\@namedef{vcc@aliases@example:supp_soccer}{\label{example:supp_soccer_part2}}
\makeatother
\begin{vcccompactexample}{Soccer example: comparing conditional outcomes}{example:supp_soccer}
\vccfigurealias{example:supp_soccer_part2}

\textbf{Question.} Across three seasons of Premier League and LaLiga footage, how did the win rate for the team that scored first change in matches where the opponent later took the lead, compared with first scorers overall?

\textbf{Answer.} It fell to about an eighth, roughly 8\% compared with roughly 63\%.

\textbf{Evidence.} Goal sequences and final scores for 391 matches from 2021--22 through 2023--24.

\begin{enumerate}
\item \textbf{Reconstruct score sequences.} Order the goals in each match and track the running score, including goals credited to the opposing team. All 391 reconstructed sequences match their final scores.
\vccstructure{Video, Corpus-wide, Game, Widely dispersed}

\item \textbf{Establish the overall win rate.} Of the 370 matches with at least one goal, the first-scoring team wins 234 (63.2\%), draws 77, and loses 59. The remaining 21 matches are goalless.
\vccstructure{Video, Corpus-wide, Game, Widely dispersed}

\item \textbf{Find matches where both teams lead.} Use the reconstructed sequences to identify 79 matches in which the opponent later takes the lead, comprising 62 in the Premier League and 17 in LaLiga.
\vccstructure{Video, Corpus-wide, Game, Widely dispersed}

\item \textbf{Determine the outcomes in this group.} The first-scoring team wins 6 (7.6\%), draws 14, and loses 59. In 72 matches the lead changes hands only once. In seven, the first leader regains the lead. Six end in wins and Valladolid--Mallorca ends 3--3.
\vccstructure{Video, Corpus-wide, Game, Widely dispersed}

\item \textbf{Compare the win rates.} Compare $6/79$ with $234/370$. Their ratio is approximately 0.12, so the conditional win rate is about an eighth of the overall first-scorer win rate.
\vccstructure{Video, Corpus-wide, Game, Widely dispersed}

\end{enumerate}
\textbf{Composition.} Analysis 1 supplies the score sequences used by analyses 2, 3, and 4. Analysis 3 identifies the qualifying matches whose outcomes analysis 4 examines. Analysis 5 compares the win rates from analyses 2 and 4.
\end{vcccompactexample}
\clearpage

\makeatletter
\@namedef{vcc@caption@example:supp_hockey}{\textbf{Hockey question and supporting analyses.} A game report defines the comeback, which limits the goals and clips inspected for the goalkeeper's position. Evidence structure is listed as in Figure~\ref{example:supp_basketball}.}
\@namedef{vcc@aliases@example:supp_hockey}{\label{example:supp_hockey_part2}}
\makeatother
\begin{vcccompactexample}{Hockey example: linking a reported comeback with visual details}{example:supp_hockey}
\vccfigurealias{example:supp_hockey_part2}

\textbf{Question.} During Florida's comeback from 4--0 down at Boston on November 12, 2019, what body position was Tuukka Rask in on all four goals?

\textbf{Answer.} A split stance.

\textbf{Evidence.} The game report identifies the comeback, and event descriptions record the goalkeeper's position on each goal.

\begin{enumerate}
\item \textbf{Identify the comeback.} Read the report to identify Florida's four-goal third-period comeback from 4--0 to 4--4, the largest in club history.
\vccstructure{Reports, Single-game, Period, Clustered}

\item \textbf{Recover all four goals.} Identify the goals within that comeback. Aaron Ekblad, Frank Vatrano, Mike Hoffman, and Keith Yandle score in that order.
\vccstructure{Video, Single-game, Event, Distributed}

\item \textbf{Inspect the first goal.} Read the event description for Ekblad's goal. Rask is in a split stance.
\vccstructure{Video, Single-game, Clip, Localized}

\item \textbf{Inspect the second goal.} Read the event description for Vatrano's goal. Rask is in a split stance.
\vccstructure{Video, Single-game, Clip, Localized}

\item \textbf{Inspect the third goal.} Read the event description for Hoffman's goal. Rask is in a split stance.
\vccstructure{Video, Single-game, Clip, Localized}

\item \textbf{Inspect the tying goal.} Read the event description for Yandle's goal. Rask is in a split stance.
\vccstructure{Video, Single-game, Clip, Localized}

\item \textbf{Identify the common position.} Compare the four findings. A split stance is common to all four goals.
\vccstructure{Video, Single-game, Period, Distributed}

\end{enumerate}
\textbf{Composition.} Analysis 1 defines the comeback, and analysis 2 identifies its four goals. Analyses 3--6 inspect those goals independently, and analysis 7 combines their findings to identify the position shared by all four.
\end{vcccompactexample}
\clearpage
\begin{table*}[!t]
\centering
\caption{\textbf{Additional VCI questions.} The questions span the three sports, with evidence ranging from a single game to the full corpus. Several depend on visual attributes recorded in the event descriptions, such as the shooting hand, defensive pressure, body part, and shot type.}
\label{tab:supp_more_examples}
\begingroup\small\setlength{\tabcolsep}{5pt}\renewcommand{\arraystretch}{1.25}
\begin{tabular}{@{}l >{\raggedright\arraybackslash}p{0.62\textwidth} >{\raggedright\arraybackslash}p{0.24\textwidth}@{}}
\toprule
Sport & Question & Answer \\
\midrule\addlinespace[4pt]
Basketball & In Alex Caruso's return against Cleveland on March 12, 2022, what fraction of his steals led directly to a Bulls basket that he scored or assisted? & 2 of 4 (50\%) \\ \addlinespace[8pt]
 & During the Knicks' closing 13--1 run against the Lakers on March 17, 2019, what did all four of LeBron James's field-goal attempts have in common in shooting hand and defensive pressure? & Right-handed and contested \\ \addlinespace[8pt]
 & Khris Middleton's two highest-scoring games of 2019--20 came against the same opponent. How many three-pointers did he make in those two games combined? & 9 \\ \addlinespace[8pt]
 & From 2018--19 through 2021--22, which court area shows the largest drop in field-goal percentage on contested attempts relative to uncontested ones? & Low post \\ \addlinespace[8pt]
 & After beating Sacramento with a left-handed layup in the final seconds, JJ Redick said he practices off-hand layups before shootarounds. That season, how did his restricted-area shooting with his left hand compare with his right? & Left: 8 of 13 (62\%); right: 27 of 58 (47\%) \\
\midrule\addlinespace[4pt]
Soccer & Brighton beat Bournemouth 1--0 in February 2023 on Kaoru Mitoma's late header. Who was playing left-back for Brighton when Mitoma scored? & Pascal Gro\ss{} \\ \addlinespace[8pt]
 & Darwin N\'u\~nez hit the woodwork four times in Liverpool's January 2024 win over Chelsea. Which body parts did he use on those four attempts? & Right foot three times, head once \\ \addlinespace[8pt]
 & In the available 2023--24 Premier League footage, how did Chris Wood finish the five goals assisted by Anthony Elanga? & Four left-footed finishes and one header \\ \addlinespace[8pt]
 & In the available Premier League footage, how did the rate of dissent cards per match change from 2022--23 to 2023--24 and to 2024--25 through March 16, 2025? & 0.18 $\rightarrow$ 0.45 $\rightarrow$ 0.13 \\ \addlinespace[8pt]
 & Premier League match reports from 2021--22 to 2023--24 often say that a result put a manager under pressure, or added to or eased that pressure. What share of the managers described this way left their clubs before the end of the same season? & About 70\% (16 of 23) \\
\midrule\addlinespace[4pt]
Hockey & In Boston's January 13, 2022 win over Philadelphia, in what order did David Pastrnak's goals and penalties occur? & Goal, goal, interference, roughing, goal \\ \addlinespace[8pt]
 & Timo Meier scored twice on plays where MacKenzie Weegar was at fault, against Florida in February 2020 and against Calgary in December 2022. What shot did Meier use on each goal? & Backhand, then slapshot \\ \addlinespace[8pt]
 & In November 2022, Marc-Andr\'e Fleury set an NHL record with a regular-season shutout against his 28th different opponent. Which team became the 29th? & Columbus Blue Jackets \\ \addlinespace[8pt]
 & From 2019--20 through 2022--23, which goalie recorded a shutout in a game in which he also assisted on a regulation goal shown in the footage? & Mackenzie Blackwood \\ \addlinespace[8pt]
 & A goal in the final minute of a period is often called a momentum swing. In the available footage from 2019--20 through 2023--24, how often did a team that scored in the final minute of the first or second period also score the next goal, compared with other first- and second-period goals, excluding empty-net goals? & Less often: 46\% (223 of 484) versus 49\% (4{,}034 of 8{,}182) \\
\bottomrule
\end{tabular}\endgroup
\end{table*}
\clearpage
\twocolumn

\FloatBarrier
\section{VCI Benchmark Validation}
\label{sec:supp_benchmark_validation}

\subsection{Validation Overview}
\label{sec:supp_validation_overview}

The construction procedure in Supp. Sec.~\ref{sec:supp_benchmark_construction} produces 5{,}419 candidate questions across the three sports. Because the questions and answers are generated automatically, each candidate passes through four validation stages before selection.
Each stage targets a different way a question can fail. Question-only testing removes questions that can be answered without the corpus. Evidence-provided answer validation checks that the answer can be derived independently from the corpus. Code-based analysis verification checks that every recorded analysis supports its result and that no other answer fits the question. Review and final curation check that the question is clear and contributes to a diverse benchmark.
The second and third stages are complementary. An independently recovered answer tests whether the question and evidence suffice without revealing the intended solution, whereas checking the graph tests whether that recorded solution is supported at every step rather than only at the final answer.
Supp. Secs.~\ref{sec:supp_question_only_testing}--\ref{sec:supp_review_curation} describe the four stages, which correspond to the validation panel of Figure~\ref{fig:supp_benchmark_pipeline}.
Table~\ref{tab:supp_validation_counts} gives the number of questions remaining after each stage for each sport.

\begin{table}[t]
\centering
\caption{\textbf{Questions remaining after each validation stage.} The columns follow question-only testing (Q-only, Supp. Sec.~\ref{sec:supp_question_only_testing}), evidence-provided answer validation (Answer, Supp. Sec.~\ref{sec:supp_evidence_provided_validation}), code-based analysis verification (Graph, Supp. Sec.~\ref{sec:supp_code_verification}), and final curation, which selects 700 questions per sport (Supp. Sec.~\ref{sec:supp_review_curation}).}
\label{tab:supp_validation_counts}
\begingroup\footnotesize\setlength{\tabcolsep}{4pt}\renewcommand{\arraystretch}{1.1}
\begin{tabular}{@{}lrrrrr@{}}
\toprule
Sport & Candidates & Q-only & Answer & Graph & Final \\
\midrule
Basketball & 1{,}778 & 1{,}087 & 1{,}057 & 959 & 700 \\
Soccer & 1{,}750 & 1{,}037 & 1{,}007 & 996 & 700 \\
Hockey & 1{,}891 & 1{,}385 & 1{,}302 & 1{,}121 & 700 \\
\midrule
Total & 5{,}419 & 3{,}509 & 3{,}366 & 3{,}076 & 2{,}100 \\
\bottomrule
\end{tabular}\endgroup
\end{table}

\subsection{Question-Only Testing}
\label{sec:supp_question_only_testing}

A question that a model can answer from prior knowledge does not test corpus analysis. Question-only testing therefore checks whether a question can be answered without consulting the corpus.
Models receive only the question, without the reference answer, analysis graph, supporting evidence, or access to the corpus or external tools. Figure~\ref{prompt:supp_question_only_system} shows the testing prompt.
Every question is answered by each of Qwen3.5-122B-A10B~\cite{qwen35}, Gemma-4-31B~\cite{gemma4}, Claude Opus 5.5~\cite{claudeopus55}, and GPT-5.6~\cite{gpt56}.
The four models come from different families, two open-weight and two proprietary, and include Claude Opus 5.5, which generates the questions, so that a question answerable from the prior knowledge of any of them, including the generating model, is flagged.

Qwen3.5-122B-A10B and GPT-5.6 each grade every response against the reference answer for semantic equivalence.
A matching response must recover all facts requested by the question. Matching only the direction of a quantitative change is insufficient.
If either grader finds a matching answer from any model, the question is marked for review. Reviewers (Supp. Sec.~\ref{sec:supp_review_curation}) drop it when they confirm that it is answerable without corpus evidence.
This stage retains 3{,}509 of 5{,}419 questions and removes 1{,}910 (35.2\%).

\begin{figure}[!tp]
\input{supp/boxes/prompt_blind_testing}
\end{figure}

\subsection{Evidence-Provided Answer Validation}
\label{sec:supp_evidence_provided_validation}

This stage checks whether an independent agent can derive the reference answer from the corpus.
Claude Opus 5.5 and Codex with GPT-5.6 each answer every question independently. Using agents from two providers keeps the check from depending on the strengths or blind spots of a single model.
Each agent receives the question, supporting evidence pointers, and access to the corpus and its schema, but not the reference answer or analysis graph.
The pointers are the supporting-evidence references recorded in the analysis graph, given without the analyses or results attached to them, and identify records where the investigation can begin. The agent can also search other records, compare evidence, and perform computations as needed, so the pointers reduce the work of locating relevant records without supplying the intended answer or prescribing the sequence of analyses.
Figure~\ref{prompt:supp_answer_validation} shows the agent prompt.

Claude Opus 5.5 and GPT-5.6 each grade both derived answers against the reference answer for semantic equivalence.
Agreement requires a complete answer, including the entities, values, and qualifications requested by the question.
If either agent's answer disagrees with the reference under either grader, or either agent marks its answer uncertain, the question is marked for review. Reviewers drop it when they confirm a genuine problem with the question or its reference answer. When the review finds the reference answer correct and the disagreement caused by an agent's error, the question is kept.
This stage retains 3{,}366 of 3{,}509 questions and removes 143 (4.1\%).

\makeatletter
\@namedef{vcc@caption@prompt:supp_answer_validation}{\textbf{Evidence-provided answer validation prompt.} Two independent agents each investigate the corpus from supplied evidence pointers, without seeing the reference answer or analysis graph.}
\makeatother
\begin{vccpromptbox}{Evidence-provided answer validation}{prompt:supp_answer_validation}
\vccpromptheading{Task}
Answer a batch of \texttt{\{SPORT\}} research questions using only the provided corpus. Each question comes with evidence pointers. Treat them as starting points rather than complete evidence, and investigate further through search, comparison, aggregation, or cross-checking whenever this could resolve the question. Handle each question as an independent research task.

\vccpromptheading{Inputs}
\begin{itemize}
  \item Questions with item IDs and evidence pointers: \texttt{\{INPUT\}}
  \item Corpus with its schema: \texttt{\{CORPUS\}}
\end{itemize}

\vccpromptheading{Output}
For each item, return its ID, answer, confidence, a brief explanation of how the answer was determined, and any issue that materially affected the investigation.

Mark confidence as \texttt{CONFIDENT} when the corpus supports the answer reliably, and as \texttt{UNCERTAIN} only if no single answer can be determined after investigating the relevant evidence. Keep the answer concise, but include every detail needed to fully answer the question.
\end{vccpromptbox}

\subsection{Code-Based Analysis Verification}
\label{sec:supp_code_verification}

Agreement on the final answer does not show that each intermediate analysis is correct or that no other answer is possible.
Because each answer results from a chain of dependent analyses, an error at any step, or a second candidate that meets the same conditions, can change it.
This stage therefore verifies every analysis in the question's analysis graph, from the first to the last, and serves as the main safeguard for the uniqueness of the final answer under the recorded analyses. Ambiguity in the question's wording can surface as a disagreement in Supp. Sec.~\ref{sec:supp_evidence_provided_validation} and is judged in the review in Supp. Sec.~\ref{sec:supp_review_curation}.
Claude Opus 5.5 and Codex with GPT-5.6 each verify every graph independently, in dependency order. Each agent receives the question, reference answer, graph with its evidence pointers, and access to the corpus.
For filtering, counting, aggregation, ranking, sequence reconstruction, or linking events, the agent writes and executes its own Python code to derive the result from the corpus.
Figure~\ref{prompt:supp_analysis_verification} shows the verification prompt.

For each analysis, the agent checks whether the evidence supports the stored result and whether the stated operation determines a unique result.
For selections such as a maximum or minimum, it examines the full set of qualifying candidates and checks for ties under any specified tie rule, rather than only recomputing the value for the proposed answer.
A question passes directly when both agents verify every analysis and find that the final result is uniquely determined and agrees with the reference answer.
If either agent reports an unsupported result, an unresolved tie, missing or conflicting evidence, or a result that cannot be settled reliably, the question is marked for review. Reviewers drop it when they confirm the reported problem.
This stage retains 3{,}076 of 3{,}366 questions and removes 290 (8.6\%).

\makeatletter
\@namedef{vcc@caption@prompt:supp_analysis_verification}{\textbf{Code-based analysis verification prompt.} Two independent agents each check every analysis result and its dependencies against corpus evidence, writing and running their own code wherever a result must be recomputed.}
\makeatother
\begin{vccpromptbox}{Code-based analysis verification}{prompt:supp_analysis_verification}
\vccpromptheading{Task}
Verify a batch of stored \texttt{\{SPORT\}} questions using only the provided corpus. Each item gives a question, its answer, and the analysis graph that produced the answer. The graph consists of nodes, each stating an operation and its result, connected by the inputs each node uses. For every node, check whether its stored result is supported by the corpus and by the verified outputs of its input nodes, and whether its operation determines that one result. Handle each item as an independent task.

\vccpromptheading{Inputs}
\begin{itemize}
  \item Questions with their answers, analysis graphs, and evidence pointers: \texttt{\{INPUT\}}
  \item Corpus with its schema: \texttt{\{CORPUS\}}
\end{itemize}
Evidence pointers are starting points, not necessarily the complete evidence a node needs.

\vccpromptheading{Verification}
\begin{enumerate}
  \item Verify the nodes in dependency order, using the verified outputs of each node's input nodes as its inputs.
  \item Check each node under its stated operation and evidence scope, without looking for alternative interpretations of the operation or question.
  \item Check a result directly against the corpus evidence and verified inputs where possible. When an operation must be rebuilt, write and run a Python program that computes the result. Derive every result rather than copying values from the stored result.
  \item Check whether every claim in the stored result is supported and whether the operation determines one result. Where uniqueness is in question, output the full candidate table, ranking, or qualifying set, and apply any stated tie rule.
  \item Flag missing evidence, material conflicts, or judgments that cannot be settled reliably. A failed analysis cannot serve as a verified input.
  \item For the final analysis, also check whether the verified result matches the reference answer. Exact wording need not match.
\end{enumerate}

\vccpromptheading{Output}
For each node, record the verification method, the inputs and evidence used, the derived result, whether the stored result is supported and unique, and any unresolved issue. For the graph, report the final verified result and whether it matches the reference answer.
\end{vccpromptbox}

\subsection{Review and Final Curation}
\label{sec:supp_review_curation}

The automated stages check answerability and correctness, but not whether a question is clear or whether the benchmark as a whole is diverse.
Final selection therefore combines stratified sampling with human review.
For each sport, we sample questions from the validated pool by stratified sampling over evidence structure, analysis type, and composition (Supp. Sec.~\ref{sec:supp_taxonomy}), which preserves coverage across all three.

The sampled questions are reviewed by two of the authors, who have research experience in video understanding and video deep research.
Each reviewer independently examines every sampled question together with its answer, analysis graph, and the findings from the preceding stages.
Reviewers revise questions whose wording can be clarified. A question is removed when any reviewer finds a problem that revising its wording cannot fix, such as inconsistency with its answer or supporting analyses, or semantic redundancy with another sampled question.
This selection uses no results from the agents evaluated in the paper.
Sampling continues within the same strata until 700 questions per sport pass this review, which selects 2{,}100 of the 3{,}076 validated questions.
Training, validation, and seen-corpus test splits are then sampled at random within the same strata.

\clearpage
\twocolumn
\makeatletter
\renewcommand\paragraph{\@startsection{paragraph}{4}{\z@}{1.6ex \@plus.3ex \@minus.2ex}{-1em}{\normalfont\normalsize\bfseries}}
\makeatother
\section{Implementation and Experimental Details}
\label{sec:supp_implementation}
\suppressfloats[t]

\subsection{Models and Execution Settings}
\label{sec:supp_models_execution}

\paragraph{Models.}
The primary shell and retrieval agents use Qwen3.6-35B-A3B~\cite{qwen36}.
Additional shell-agent evaluations use Qwen3.8-27B~\cite{qwen38} and GPT-5.6 sol~\cite{gpt56}, referred to as GPT-5.6 below.
The coding agent uses Claude Opus 5.5~\cite{claudeopus55} to propose changes.
Experimental answers are graded by a separate Qwen3.6-35B-A3B judge with its own grading prompt (Supp. Sec.~\ref{sec:supp_answer_grading}).
The retrieval agent uses BGE-M3~\cite{bgem3} for text embeddings and Qwen3-VL-8B-Thinking~\cite{qwen3vl} for its question-answering tools, which read the retrieved descriptions or documents (Supp. Sec.~\ref{sec:supp_agents}).

\paragraph{Decoding settings.}
Unless otherwise stated, agents have a limit of 40 turns per question.
Qwen agents use temperature 0, seed 42, and a maximum of 10,000 output tokens per response, including a thinking budget of 9,000 tokens.
GPT-5.6 uses medium reasoning effort and a maximum of 32,000 output tokens per response.
Claude Opus 5.5 uses high effort during compilation.
The QA tools use Qwen3-VL-8B-Thinking with temperature 0, a context window of 32,768 tokens, and a maximum of 4,096 output tokens per response, including a thinking budget of 3,000 tokens.
The answer judge uses temperature 0, seed 42, and a maximum of 4,096 output tokens.
Figure~\ref{prompt:supp_judge_system} shows the judge prompt.

\begin{figure}[t]
\input{supp/boxes/prompt_video_description}
\end{figure}

\paragraph{Video description model.}
For generated descriptions, we reuse the sports-fine-tuned LLaVA-Video-7B-Qwen2~\cite{llavavideo} checkpoint from SVI-Bench~\cite{svibench}.
It is jointly fine-tuned on 280,000 structured play descriptions and 300,000 fine-grained video question--answer examples.
The description data contain 100,000 basketball, 80,000 soccer, and 100,000 hockey examples, while the QA data contain 100,000 examples per sport.
Fine-tuning updates the vision encoder, multimodal projector, and language model for one epoch with a learning rate of $10^{-5}$.
LLaVA-Video is fine-tuned on a different video split from the one used for the VCI corpus.

During caption generation, we uniformly sample 16 frames per clip and use FP16 inference with greedy decoding and a maximum of 4,096 new tokens.
The model receives the prompt in Figure~\ref{prompt:supp_video_description} through its \texttt{qwen\_1\_5} conversation template.
The \texttt{\{VIDEO\_FRAMES\}} placeholder denotes the 16 sampled frames supplied as the video input.

Both description settings use the same clip metadata, such as the game and the time span of each clip, taken from the ground truth. Only the description text differs between the two settings.
Descriptions are generated before compilation, and the video model remains fixed throughout the VCC experiments.

\paragraph{Token accounting.}
Tokens per question sum the agent model's reported input and output tokens over all turns.
Input tokens include the context supplied again in each request, including earlier tool outputs that remain in the conversation.
This metric measures calls to the analysis agent. Tokens used by the answer judge, video model, coding agent, or separate models inside QA tools are not added to it.
Turns and tokens are averaged over all evaluated questions using the same denominator as accuracy.

\paragraph{Execution environment.}
Open-weight models are served locally through vLLM~\cite{vllm}, while GPT-5.6 and Claude Opus 5.5 are accessed through their respective services.
The main local experiments use nodes with eight NVIDIA A6000 GPUs, 32 CPU cores, and 256\,GB of memory.
The Qwen3.6 agent server uses four-way tensor parallelism and a context window of 262,144 tokens.

\subsection{Shell and Retrieval Agents}
\label{sec:supp_agents}

\paragraph{Agent execution.}
Both agents follow a ReAct~\cite{react} loop. They select an action, receive its result, and use the accumulated evidence to choose the next action or answer the question.
The initial implementations execute one tool call per turn.
Each question starts a new conversation, without retaining observations from earlier questions.
After compilation, only the selected representation, tools, and strategies persist across questions.
The system prompt specifies the research instructions, describes the available corpus, and provides the answer format.
Tool interfaces are supplied separately as function schemas.
Execution ends when an agent returns a final answer or reaches its turn budget.

\paragraph{Shell agent.}
The shell agent accesses the corpus through a read-only shell whose working directory is the corpus root.
It can inspect directories, search file contents, parse records, and combine commands to perform computations.
For example, it can use \texttt{grep} to locate matching records, \texttt{jq} to extract JSON fields, and \texttt{awk}, \texttt{sort}, and \texttt{uniq} to group and count events.
Table~\ref{interface:supp_shell} lists the initial command set.
The initial shell agent can run only these read-only commands and has no general-purpose interpreter such as Python, so it writes its programs as shell pipelines and \texttt{awk} or \texttt{jq} scripts. This keeps its starting capabilities comparable to those of the retrieval agent. Supp. Sec.~\ref{sec:supp_additional_baselines} evaluates the same agent with Python access.
Each shell call has a default timeout of 30 seconds and returns up to 20,000 characters, with a notice when the output is truncated.
Compilation can extend this initial interface with additional operations, as described in Supp. Sec.~\ref{sec:supp_compilation_procedure}.

\paragraph{Retrieval agent.}
The retrieval baseline follows the tool-based approach of prior video agents~\cite{videoagent,deepvideodiscovery} and indexes reports, statistics, and video descriptions in Elasticsearch.
Documents are divided at sentence or section boundaries, with three neighboring sentences retained on either side for context.
Each video clip is indexed through its description.
Search combines BGE-M3 semantic retrieval and lexical retrieval using reciprocal rank fusion~\cite{rrf} with a rank constant of 60.
Table~\ref{interface:supp_retrieval} lists the six retrieval tools, their metadata filters, and the size of result pages.
After searching, the retrieval agent can read the source directly or ask a focused question through a QA tool.
Both video-reading tools operate on the descriptions supplied in each evaluation setting.

\paragraph{Prompts.}
Figures~\ref{prompt:supp_coding_agent} and~\ref{prompt:supp_retrieval_agent} show the shell-agent and retrieval-agent prompts. In both, \texttt{\{CORPUS\_DESCRIPTION\}} shows an example of each file type in the corpus, and for the shell agent it also outlines the directory structure, so that this agent does not spend turns learning the corpus layout. The question is supplied separately.
The \texttt{document\_qa} and \texttt{video\_qa} tools use Figures~\ref{prompt:supp_document_qa} and~\ref{prompt:supp_video_qa}. Each call fills \texttt{\{context\}} with one source and \texttt{\{query\}} with the retrieval agent's question.

\subsection{Hand-Designed Representations}
\label{sec:supp_hand_designed_representations}

\paragraph{Design.}
We design two corpus representations for VCI, inspired by graph-based and hierarchical organization in prior work~\cite{videorag_long,haven}.
The graph provides access through participants and their events, while the hierarchy provides access through progressively narrower time intervals.
Both representations are constructed before evaluation and remain fixed across questions.
Both agents retain access to reports and statistics through the same document search, reading, and QA tools as the retrieval agent (Supp. Sec.~\ref{sec:supp_agents}).

\paragraph{Graph.}
We construct an event--player graph for each game.
Each event node stores its original description and metadata, including the game, date, period, and game clock.
Repeated occurrences of the same event in overlapping video segments are merged using the corpus event identifiers.
An event is connected to its participants with labels derived from the roles explicitly stated in its description.
Examples include shooting, assisting, defending, and rebounding in basketball, and passing, receiving, shooting, and goalkeeping in soccer.
Player identities are resolved against the corpus records, and player nodes are specific to a game.
Consecutive event nodes are also linked in the order recorded by the corpus.
The graph agent can search event descriptions, follow participant links, and inspect preceding or subsequent events.

\paragraph{Hierarchy.}
We organize the corpus into a temporal tree whose lower levels are games, periods, and fixed-length segments.
For basketball, the upper levels group games by season and competition phase, with calendar months for regular-season games and series for postseason games.
For soccer, games are grouped by league, season, and month.
The segments span three minutes in basketball regulation periods, two and a half minutes in basketball overtime, and five minutes in soccer halves.
Soccer segments extend through the latest recorded event in each half to include added time.
Each segment contains the ordered event descriptions assigned to its interval, with repeated event identifiers merged.
The upper nodes store metadata and child pointers, while the segment text preserves the underlying evidence.
The hierarchy agent can descend through the tree or retrieve segments directly using semantic and lexical search with metadata filters.

\paragraph{Agent interfaces.}
For a fair comparison, the tools keep the search, reading, and QA functions of the retrieval agent and operate on clips for flat retrieval, events for the graph, and segments for the hierarchy. Traversal operations expose the structure of each representation, without adding corpus-specific analytical functions.
Event and segment retrieval use BGE-M3 embeddings and lexical retrieval with reciprocal rank fusion, as in Supp. Sec.~\ref{sec:supp_agents}, and the QA tools answer independently for each requested event or segment.
Both baselines use the same agent model, turn budget, and planning and evidence-verification instructions as the retrieval agent.
Tables~\ref{interface:supp_graph} and~\ref{interface:supp_hierarchy} list the graph- and hierarchy-agent tools, and Figure~\ref{prompt:supp_event_qa} shows the QA prompt shared by \texttt{event\_qa} and \texttt{segment\_qa}.

\paragraph{Shared graph- and hierarchy-agent prompt.}
Both agents use the shared instructions in Figure~\ref{prompt:supp_graph_agent}, with \texttt{\{VIDEO\_UNIT\_ID\}} set to \texttt{event\_id} for the graph and \texttt{segment\_id} for the hierarchy.
As for the retrieval agent, the corpus-description placeholder shows an example of each file type, and it also describes the representation, the sport, and the corpus scope.

\subsection{Compilation Procedure}
\label{sec:supp_compilation_procedure}

\paragraph{Initialization and evaluation.}
VCC starts from the raw corpus and the initial shell agent in Supp. Sec.~\ref{sec:supp_agents}, with its model and turn budget fixed.
Each version is evaluated on the same 300 training questions, and we record accuracy, mean turns, mean tokens, answers, and execution traces. The raw-corpus version appears as iteration 0 in the compilation histories (Supp. Sec.~\ref{sec:supp_compilation_histories}).

\paragraph{Version retention.}
Retention follows the rule in Section~\ref{sec:vcc}. A version that is more accurate but costlier can therefore remain alongside a cheaper one, and versions tied on all three metrics do not dominate one another.
A subsequent proposal can start from any retained version, not necessarily the latest. The \textbf{From} columns in Supp. Sec.~\ref{sec:supp_compilation_histories} trace these choices.

\paragraph{Proposing changes.}
VCC maintains files containing earlier implementations, evaluation results, and execution traces~\cite{metaharness}.
The coding agent receives the training questions, feedback from previous evaluations, and the implementation interfaces for the corpus representation and for the analysis agent.
The feedback identifies the retained versions, their metrics, and the changes already attempted, and per-question results include the analysis agent's answer, the expected answer, the grading outcome, and the execution trace.
The coding agent chooses a retained version as its starting point and writes a change to its representation, tools, or strategies.
Each proposal tests one coherent idea about improving the investigation. The idea may require coordinated changes, such as a new representation together with the tool needed to use it, but unrelated changes go into separate proposals.
This keeps each evaluation attributable to a single idea, and independent ideas are combined only in a later proposal whose starting version already contains one of them.
Each proposal also records the chosen version, the change, its expected effect, and whether the corpus artifacts must be rebuilt.
Derived corpus information must be obtained from the corpus during building or answering, rather than copied into the implementation as constants or stored question--answer mappings.
Figure~\ref{prompt:supp_proposer} shows the coding agent's prompt.

\paragraph{Coding agent environment.}
The coding agent runs as a headless Claude Code session with Claude Opus 5.5. It works in a workspace directory that holds the files described above, with tools for reading, searching, editing, and running shell commands, and it may delegate subtasks to subagents.
User-level settings, plugins, and external tool servers are disabled, and the session's memory is cleared after each iteration, so the workspace files are its only record of earlier iterations.
Each proposal session has a wall-clock limit of 40 minutes and no limit on the number of turns.

\paragraph{Building a version.}
Changes to corpus artifacts trigger a new build from the source corpus.
A build reads the source records, derives the representation, and writes the resulting artifacts. Depending on the representation, it may also compute embeddings and construct indices. The artifacts may be ordinary files, a database, or a search index.
The initial raw-corpus version uses the source directory directly and requires no substantive preprocessing.
Changes confined to query-time tools or instructions reuse the chosen version's existing corpus artifacts.
Each new version starts from its chosen predecessor's implementation and strategies.
Strategies may be added, revised, or removed. The strategy catalog and activation interface make reusable procedures available to the analysis agent.
Every version is timed by stage, from proposal generation to evaluation, so that compilation cost can be compared across versions (Supp. Sec.~\ref{sec:supp_compilation_cost}).

\paragraph{Providing learned tools and strategies at query time.}
The selected version supplies the analysis agent's corpus description and tool interfaces before it answers a question.
A learned tool is registered alongside the existing tools, so its name, purpose, and argument schema are available to the model. For example, the selected basketball version adds a read-only SQL tool while retaining terminal access.
Strategies use a separate catalog appended to the analysis agent's system instructions. Each entry gives a procedure's name and description, rather than its full body.
The analysis agent calls \texttt{activate\_skill(name)} when a description matches the investigation it needs to perform. Activation inserts the full procedure into its instructions for the remainder of that question and consumes a turn. Activation is optional and can occur after the investigation has begun.
Supp. Sec.~\ref{sec:supp_selected_corpus} shows the selected basketball version's schema, SQL interface, strategy catalog, and one strategy body.

\paragraph{Execution checks and repair.}
Before full evaluation, we check that the proposed implementation can be imported, exposes the required interfaces, and can use its declared corpus artifacts.
If rebuilding is required, the build must complete and its outputs must pass verification.
We then run a single trial question end to end to check that the analysis agent and tools execute together.
This check tests execution rather than answer accuracy.
A failed check returns its error to the coding agent, which repairs the same candidate.
A repair keeps the proposed change and its logic, and fixes only the cause of the failure, such as a minor bug or a violation of the interfaces and inheritance rules required by the build. It does not replace the proposal with a new one.
The procedure allows up to five attempts per iteration, including the initial proposal. A candidate that still fails is recorded as a failed revision and rejected without a full training evaluation. Its iteration is not repeated, and the time spent on it is included in the compilation cost.
An executable candidate proceeds to the training evaluation, whose metrics determine retention.

\paragraph{Final selection.}
Validation questions are not used during compilation, because evaluating versions on them, even with the results hidden from the coding agent, would let them influence later proposals through which versions are retained.
Only after the last iteration are the retained versions evaluated on the 100 validation questions. The most accurate version is selected, with ties broken by lower query cost, and fixed for testing.
Supp. Sec.~\ref{sec:supp_compilation_histories} reports the individual changes and their measured effects.

\subsection{Adaptation and Transfer Settings}
\label{sec:supp_adaptation_transfer}

A compiled corpus can be transferred to a corpus, sport, or analysis agent unavailable at compile time.
Transfer to a new corpus or sport has a separate adaptation stage, in which Claude Opus 5.5 adjusts the implementation to the target corpus without target questions or accuracy feedback.
The adapted system is then built, checked for execution, and fixed before evaluation.
Transfer across agents needs no adaptation, because the target agent uses the compiled corpus as it is.
The following paragraphs describe the adaptation, the transfer settings, and the changes made in each setting.

\paragraph{Adaptation to a new corpus.}
We construct artifacts from the target corpus using the organization, tools, and strategies learned on the source corpus.
Adaptation accommodates the target data while preserving the source system's core architecture and processing workflow.
Adaptation may require new corpus artifacts but does not repeat the question-driven optimization used during compilation.

\paragraph{Permitted adjustments.}
We use Claude Opus 5.5 to inspect the selected source implementation, its development history, the initial version on the target corpus and its implementation interfaces, and the target corpus through read-only access.
The model can adjust data readers, parsing rules, schemas, build logic, tool interfaces, prompts, and research procedures as needed to accommodate the target format and sport-specific semantics.
The source system's way of preparing, organizing, and accessing evidence is retained.
The model records the changes and any source capabilities that could not be carried over. Figures~\ref{prompt:supp_adaptation_corpus} and~\ref{prompt:supp_adaptation_sport} show the adaptation prompts for a new corpus of the same sport and for a different sport.

\paragraph{Transfer settings.}
In the growing-corpus setting, the source and target belong to the same sport.
The basketball system is compiled on the 2018--19 through 2021--22 corpus, and the expanded target corpus includes 2022--23.
The soccer system is compiled on 2021--22 through 2023--24, and the expanded target includes 2024--25.
The hockey system is compiled on 2019--20, 2021--22, and 2022--23, and the expanded target includes 2023--24.
In the unseen-sport setting, we transfer the basketball system to soccer and the soccer system to basketball.
Both settings use the same 100 target-sport questions requiring evidence from the additional season, as defined in Supp. Sec.~\ref{sec:supp_corpora_splits}.

\paragraph{Execution checks.}
The adapted implementation is built when new artifacts are required and passes the import, interface, artifact, and runtime checks described in Supp. Sec.~\ref{sec:supp_compilation_procedure}.
On failure, the model receives only the error that prevented execution, never question-answering scores.
Once these checks pass, the adapted system is fixed before evaluation on the target benchmark questions.

\paragraph{Changes in each setting.}
Table~\ref{tab:supp_transfer_adjustments} distinguishes the changes made in each setting. Transfer within a sport rebuilds artifacts over the expanded records and leaves the strategies unchanged. Transfer across sports also changes how events and game state are interpreted and adapts the strategies to the target sport's events and rules.
Divided by the iteration that introduced them, the compiled parts are reused, adapted, or dropped in 10, 20, and 4 of 34 cases from basketball to soccer, and in 9, 21, and 7 of 37 cases from soccer to basketball. The dropped parts include possession rules that need soccer's dense passing records.

\paragraph{Transfer across agents.}
For cross-agent transfer, we keep the corpus compiled for Qwen3.6, including its representation, tools, and strategies, and use Qwen3.8-27B or GPT-5.6 to answer the same 200 basketball test questions.
Only the agent model and its model-specific execution settings change (Supp. Sec.~\ref{sec:supp_models_execution}), and no further compilation or selection uses the target agent's performance.
Supp. Sec.~\ref{sec:supp_compilation_histories} contrasts this corpus with the one compiled for GPT-5.6. The Qwen3.6 corpus adds strategies such as answer review, which GPT-5.6 follows on the transferred corpus, so its tokens per question stay high.

\subsection{Answer Grading}
\label{sec:supp_answer_grading}

\paragraph{Judge inputs, criterion, and scoring.}
Checking whether a predicted answer matches the reference needs a model, because a prediction can state the correct answer in other words, units, or numerical forms, such as a decimal instead of a fraction.
We use the open-weight Qwen3.6-35B-A3B as the judge so that every answer of every run can be graded at low cost and the grading can be reproduced, and Supp. Sec.~\ref{sec:supp_judge_analysis} shows that the conclusions hold under judges from other model families and under human judges.
The judge runs as a separate call with its own grading prompt (Figure~\ref{prompt:supp_judge_system}), the same for every run, and does not share the analysis agent's conversation. It receives the sport, question, reference answer, and predicted answer, without the analysis agent's identity or execution trace.
The judge accepts the same substantive answer in paraphrased or shortened wording whose meaning is clear from the question, and in equivalent units or numerical forms up to ordinary rounding. It requires the details that distinguish the correct answer, including relevant qualifiers and supporting facts, and marks contradictory or materially incomplete answers as incorrect.
The judge returns a binary verdict, \texttt{Right} or \texttt{Wrong}, with a short reason. We report the fraction of evaluated questions marked \texttt{Right}, without partial credit, and count unreadable verdicts as incorrect.

\vccwidepages
\noindent\begin{minipage}{\linewidth}
\centering
\captionof{table}{\textbf{Changes made during adaptation.} Every setting builds artifacts from the target records without using target questions, reference answers, or accuracy feedback.}
\label{tab:supp_transfer_adjustments}
\begingroup\small\setlength{\tabcolsep}{5pt}\renewcommand{\arraystretch}{1.05}
\begin{tabular}{>{\raggedright\arraybackslash}p{0.15\textwidth}>{\raggedright\arraybackslash}p{0.40\textwidth}>{\raggedright\arraybackslash}p{0.39\textwidth}}
\toprule
Transfer & Carried over & Adjusted for the target corpus \\
\midrule
Added season, each sport & The selected version. & Update the season range in the corpus instructions and rebuild the artifacts with the additional season's records. \\
\addlinespace[3pt]
Basketball to soccer & Database tables with a SQL tool that lists column values, possessions, score-margin and lead columns, answer review, several tool calls per turn, and four analysis procedures for counting, investigating game intervals, locating events, and comparing rates. & Parse halves and added time, own goals, and soccer event attributes and statistics. Rebuild the tables and revise the instructions and all four procedures for soccer. \\
\addlinespace[3pt]
Soccer to basketball & SQL tool, a display of the remaining turns, continued investigation after an answer that gives up, and representations of scoring sequences and possessions. & Parse quarters, overtime, and the remaining-time clock. Adapt soccer's goal-sequence table to basketball scoring plays and rebuild possessions using basketball rules. Join basketball events and statistics, rebuild the database, and rewrite the table descriptions in the instructions. \\
\bottomrule
\end{tabular}\endgroup
\end{minipage}
\vspace{0.8em}

\begin{vccinterfaceflow}[Before compilation, the shell agent has one tool, \texttt{shell(command)}, which runs a read-only command in the corpus directory and returns its output. Pipes and command chaining are supported. Restricting it to these commands keeps its starting capabilities comparable to those of the retrieval agent (Table~\ref{interface:supp_retrieval}). Compilation can add further tools.]{Initial shell-agent command interface}{interface:supp_shell}
\renewcommand{\arraystretch}{1.15}%
\begin{tabular}{@{}p{0.29\linewidth}p{0.65\linewidth}@{}}
        \toprule
        Function & Commands \\
        \midrule
        Locate and read files &
        \texttt{ls}, \texttt{find}, \texttt{cat}, \texttt{head},
        \texttt{tail}, \texttt{wc} \\
        Search and parse &
        \texttt{grep}, \texttt{sed}, \texttt{awk}, \texttt{jq} \\
        Transform and combine &
        \texttt{cut}, \texttt{sort}, \texttt{uniq}, \texttt{tr},
        \texttt{nl}, \texttt{rev}, \texttt{tac}, \texttt{column},
        \texttt{comm}, \texttt{join}, \texttt{paste}, \texttt{diff} \\
        Compose commands &
        \texttt{xargs}, \texttt{echo}, \texttt{printf},
        \texttt{basename}, \texttt{dirname} \\
        \bottomrule
    \end{tabular}
\end{vccinterfaceflow}

% \begin{vccinterfaceflow}[Before compilation, the agent has one tool, \texttt{shell(command)}, which runs a read-only command in the corpus directory and returns its output. Pipes and command chaining are supported. Restricting the agent to these commands keeps its starting capabilities comparable to those of the retrieval agent (Table~\ref{interface:supp_retrieval}). Compilation can add further tools.]{Initial coding-agent command interface}{interface:supp_shell}
% \renewcommand{\arraystretch}{1.15}%
% \begin{tabular}{@{}p{0.29\linewidth}p{0.65\linewidth}@{}}
%         \toprule
%         Function & Commands \\
%         \midrule
%         Locate and read files &
%         \texttt{ls}, \texttt{find}, \texttt{cat}, \texttt{head},
%         \texttt{tail}, \texttt{wc} \\
%         Search and parse &
%         \texttt{grep}, \texttt{sed}, \texttt{awk}, \texttt{jq} \\
%         Transform and combine &
%         \texttt{cut}, \texttt{sort}, \texttt{uniq}, \texttt{tr},
%         \texttt{nl}, \texttt{rev}, \texttt{tac}, \texttt{column},
%         \texttt{comm}, \texttt{join}, \texttt{paste}, \texttt{diff} \\
%         Compose commands &
%         \texttt{xargs}, \texttt{echo}, \texttt{printf},
%         \texttt{basename}, \texttt{dirname} \\
%         \bottomrule
%     \end{tabular}
% \end{vccinterfaceflow}
\vspace{0.8em}

\begin{vccinterfaceflow}[The retrieval agent searches clips and documents, then reads the retrieved evidence or asks a focused question through a QA tool. Search combines semantic and lexical retrieval, and metadata filters restrict results by game, team, season, and date, and for clips also by period and game clock. Filters can be used without a text query. Results come in pages of 20 documents or 100 clips, and \texttt{page} requests a later page. Arguments in brackets are optional.]{Retrieval-agent tool interface}{interface:supp_retrieval}
\renewcommand{\arraystretch}{1.15}%
\begin{tabular}{@{}p{0.19\linewidth}p{0.42\linewidth}p{0.33\linewidth}@{}}
        \toprule
        Tool & Arguments & Returns \\
        \midrule
        \texttt{search\_documents} &
        [\texttt{query}, \texttt{doc\_type}, \texttt{game\_ids}, \texttt{teams}, \texttt{season}, \texttt{date}, \texttt{page}] &
        Ranked documents with IDs, metadata, and matched passages. \\
        \texttt{search\_videos} &
        [\texttt{query}, \texttt{game\_ids}, \texttt{teams}, \texttt{period}, \texttt{season}, \texttt{date}, \texttt{game\_clock}, \texttt{page}] &
        Ranked clips with IDs and metadata. \\
        \texttt{read\_document} &
        \texttt{ids}; [\texttt{start}, \texttt{count}] &
        The text of each document. \\
        \texttt{read\_video} &
        \texttt{ids} &
        The descriptions of each clip. \\
        \texttt{document\_qa} &
        \texttt{doc\_ids}, \texttt{query} &
        An answer and evidence from each document. \\
        \texttt{video\_qa} &
        \texttt{clip\_ids}, \texttt{query} &
        An answer and evidence from each clip. \\
        \bottomrule
    \end{tabular}
\end{vccinterfaceflow}
\clearpage

\makeatletter
\@namedef{vcc@caption@prompt:supp_coding_agent}{\textbf{Initial shell-agent prompt.} The instructions specify planning, shell use, evidence inspection, and the final answer format. \texttt{\{CORPUS\_DESCRIPTION\}} outlines the directory structure and shows an example of each file type, so that the shell agent does not spend turns learning the corpus layout.}
\@namedef{vcc@aliases@prompt:supp_coding_agent}{\label{prompt:supp_coding_agent_continued}}
\makeatother
\begin{vccpromptflow}{Initial shell agent}{prompt:supp_coding_agent}
\vccpromptheading{Role}
You are a precise research assistant answering questions about a corpus of sports games. The corpus consists of ordinary files in ordinary directories, which you reach with a read-only shell.

\vccpromptheading{Rules}
\begin{enumerate}
\item Answer only from observations. Do not use prior knowledge about sports, teams, or events.
\item Read at least one file before answering. A filename that looks right or a directory that exists says nothing about what is written inside.
\item Use paths exactly as \texttt{ls}, \texttt{find}, or \texttt{grep} printed them. Never guess a path or complete one from memory.
\item Make each command consistent with the plan you stated.
\item If exhaustive search finds nothing, state that the answer cannot be found in the provided documents or videos.
\end{enumerate}

\vccpromptheading{Execution protocol}
Each turn consists of reasoning followed by one action.
\begin{enumerate}
\item \textbf{Reasoning.} On the first turn, form a global plan by decomposing the question into sub-steps, each with a command. On later turns, compare the latest observation with the plan and decide whether to continue or change course. Once the evidence suffices, gather the observations from earlier turns and reason toward the answer. Throughout, state what you know and what you still need to find.
\item \textbf{Action.} Make exactly one tool call, or on the final turn give the answer inside \texttt{<answer>} tags. Write nothing after the tool call or the answer.
\end{enumerate}

\vccfigurealias{prompt:supp_coding_agent_continued}

\vccpromptheading{Reading effectively}
\begin{itemize}
\item When unsure how much a command will print, check the size first by counting matching files or lines. Output beyond the tool's limit is cut off, and the visible part does not reveal what was lost.
\item A line found by search arrives without its surrounding lines. When its meaning depends on context, such as whose action it was, when it happened, or which team was involved, read the surrounding lines before concluding.
\item Reports, box scores, season statistics, and video clips may cover different details of the same game. Information missing from one source may appear in another. Resolve direct conflicts only when they matter to the answer.
\end{itemize}

\vccpromptheading{The corpus}
\texttt{\{CORPUS\_DESCRIPTION\}}

\vccpromptheading{Final answer}
Inside \texttt{<answer>} tags, give a concise, direct answer that includes the concrete numbers or facts supporting it.
\end{vccpromptflow}

\clearpage

\makeatletter
\@namedef{vcc@caption@prompt:supp_document_qa}{\textbf{Document QA prompt.} The \texttt{document\_qa} tool answers a focused question from one retrieved document and returns supporting evidence.}
\makeatother
\begin{vccpromptflow}{Document QA tool}{prompt:supp_document_qa}
You are a helpful assistant. Read the provided document content and answer the user's question with high accuracy. If you cannot find the information needed to answer, return ``there is no evidence'' as the answer.

Document content: \texttt{\{context\}}\\
Question: \texttt{\{query\}}

Provide your answer in the following JSON format, enclosed in answer tags.
\begin{Verbatim}[breaklines=true,breaksymbolleft={},breakindent=2.5em,fontsize=\footnotesize]
<answer>
{
  "answer": "Your answer here.",
  "evidence": "A short paragraph giving the text that supports your answer and your reasoning."
}
</answer>
\end{Verbatim}
\end{vccpromptflow}

\makeatletter
\@namedef{vcc@caption@prompt:supp_video_qa}{\textbf{Video QA prompt.} The \texttt{video\_qa} tool answers a focused question from the description of one clip and returns supporting evidence.}
\makeatother
\begin{vccpromptflow}{Video QA tool}{prompt:supp_video_qa}
You are a helpful assistant. Analyze the provided textual description of a video clip and answer the user's question. If you cannot find the information needed to answer, return ``there is no evidence'' as the answer.

Clip description: \texttt{\{context\}}\\
Question: \texttt{\{query\}}

Provide your answer in the following JSON format, enclosed in answer tags.
\begin{Verbatim}[breaklines=true,breaksymbolleft={},breakindent=2.5em,fontsize=\footnotesize]
<answer>
{
  "answer": "Your answer here.",
  "evidence": "A short paragraph giving the events that support your answer and your reasoning."
}
</answer>
\end{Verbatim}
\end{vccpromptflow}
\clearpage

\makeatletter
\@namedef{vcc@caption@prompt:supp_retrieval_agent}{\textbf{Retrieval-agent prompt.} The instructions specify planning, corpus search, evidence verification, and the final answer format. \texttt{\{CORPUS\_DESCRIPTION\}} shows an example of each file type in the corpus, so that the retrieval agent does not spend turns learning the file formats.}
\@namedef{vcc@aliases@prompt:supp_retrieval_agent}{\label{prompt:supp_retrieval_agent_continued}}
\makeatother
\begin{vccpromptflow}{Retrieval agent}{prompt:supp_retrieval_agent}
\vccpromptheading{Role}
You are a precise research assistant specializing in multimodal information retrieval from the provided video and document corpus.

\vccpromptheading{Rules}
\begin{enumerate}
\item Answer only from observations. Do not use prior knowledge about sports, teams, or events.
\item Use at least one corpus tool before answering.
\item Use document and clip IDs exactly as the tools return them. Never guess or modify an ID.
\item Make each tool call consistent with the plan you stated.
\item If exhaustive search finds nothing, state that the answer cannot be found in the provided documents or videos.
\end{enumerate}

\vccpromptheading{Execution protocol}
Each turn consists of reasoning followed by one action.
\begin{enumerate}
\item \textbf{Reasoning.} On the first turn, form a global plan by decomposing the question into sub-steps, each assigned to a tool. On later turns, compare the latest observation with the plan and decide whether to continue or change course. Once the evidence suffices, gather the observations from earlier turns and reason toward the answer. Throughout, state what you know and what you still need to find.
\item \textbf{Action.} Make exactly one tool call, or on the final turn give the answer inside \texttt{<answer>} tags. Write nothing after the tool call or the answer.
\end{enumerate}

\vccfigurealias{prompt:supp_retrieval_agent_continued}

\vccpromptheading{Searching effectively}
\begin{itemize}
\item Break a complex question into specific, targeted questions rather than sending it whole to a QA tool.
\item If a search returns nothing, adjust the keywords or time range in the next turn's plan.
\item A search result may show only part of the context. When the answer depends on details not visible in the result, inspect the source with a read or QA tool before concluding.
\item Reports, box scores, season statistics, and video clips may cover different details of the same game. Information missing from one source may appear in another. Resolve direct conflicts only when they matter to the answer.
\end{itemize}

\vccpromptheading{The corpus}
\texttt{\{CORPUS\_DESCRIPTION\}}

\vccpromptheading{Final answer}
Inside \texttt{<answer>} tags, give a concise, direct answer that includes the concrete numbers or facts supporting it.
\end{vccpromptflow}
\clearpage

\begin{vccinterfaceflow}[Each game is an event--player graph, in which each event links to the players named in its description and to the neighboring events. Video evidence is accessed at the event level, and the document tools are the same as for the retrieval agent (Table~\ref{interface:supp_retrieval}). Arguments in brackets are optional.]{Graph-agent tool interface}{interface:supp_graph}
\begin{tabular}{@{}p{0.19\linewidth}p{0.42\linewidth}p{0.33\linewidth}@{}}
        \toprule
        Tool & Arguments & Returns \\
        \midrule
        \texttt{search\_events} &
        [\texttt{query}, \texttt{game\_ids}, \texttt{teams}, \texttt{period}, \texttt{season}, \texttt{date}, \texttt{game\_clock}, \texttt{page}] &
        Ranked events with IDs and metadata. \\
        \texttt{read\_event} &
        \texttt{event\_ids} &
        The description and metadata of each event. \\
        \texttt{event\_qa} &
        \texttt{event\_ids}, \texttt{query} &
        An answer and evidence from each event. \\
        \texttt{browse\_graph} &
        \texttt{node\_id}; [\texttt{relations}, \texttt{page}] &
        The node's metadata and its connected players or neighboring events. \\
        \bottomrule
    \end{tabular}
\end{vccinterfaceflow}

\begin{vccinterfaceflow}[The corpus is a temporal tree that groups games by season and by month or playoff series, and divides each game into periods and fixed-length segments of event descriptions. Video evidence is accessed at the segment level, and the document tools are the same as for the retrieval agent (Table~\ref{interface:supp_retrieval}). Arguments in brackets are optional.]{Hierarchy-agent tool interface}{interface:supp_hierarchy}
\begin{tabular}{@{}p{0.19\linewidth}p{0.42\linewidth}p{0.33\linewidth}@{}}
        \toprule
        Tool & Arguments & Returns \\
        \midrule
        \texttt{search\_segments} &
        [\texttt{query}, \texttt{game\_ids}, \texttt{teams}, \texttt{period}, \texttt{season}, \texttt{date}, \texttt{game\_clock}, \texttt{page}] &
        Ranked segments with IDs and metadata. \\
        \texttt{read\_segment} &
        \texttt{segment\_ids} &
        The descriptions and metadata of each segment. \\
        \texttt{segment\_qa} &
        \texttt{segment\_ids}, \texttt{query} &
        An answer and evidence from each segment. \\
        \texttt{browse\_hierarchy} &
        [\texttt{node\_id}] (the root if omitted) &
        The node's metadata, its parent, and its immediate children. \\
        \bottomrule
    \end{tabular}
\end{vccinterfaceflow}

\makeatletter
\@namedef{vcc@caption@prompt:supp_event_qa}{\textbf{Event and segment QA prompt.} The graph agent's \texttt{event\_qa} and the hierarchy agent's \texttt{segment\_qa} use the same prompt and answer a focused question from the supplied event or segment descriptions.}
\@namedef{vcc@aliases@prompt:supp_event_qa}{\label{prompt:supp_segment_qa}}
\makeatother
\begin{vccpromptflow}{Event and segment QA tools}{prompt:supp_event_qa}
You are a helpful assistant. Analyze the provided video event captions and answer the user's question. If you cannot find the information needed to answer, return ``there is no evidence'' as the answer.

Video event captions: \texttt{\{context\}}\\
Question: \texttt{\{query\}}

Provide your answer in the following JSON format, enclosed in answer tags.
\begin{Verbatim}[breaklines=true,breaksymbolleft={},breakindent=2.5em,fontsize=\footnotesize]
<answer>
{
  "answer": "Your answer here.",
  "evidence": "A short paragraph giving the events that support your answer and your reasoning."
}
</answer>
\end{Verbatim}
\end{vccpromptflow}
\clearpage

\makeatletter
\@namedef{vcc@caption@prompt:supp_graph_agent}{\textbf{Graph- and hierarchy-agent prompt.} Both agents share these instructions, which follow the retrieval-agent prompt (Figure~\ref{prompt:supp_retrieval_agent}) and name the identifiers of their own tools. \texttt{\{VIDEO\_UNIT\_ID\}} is an event identifier for the graph agent and a segment identifier for the hierarchy agent. As in Figure~\ref{prompt:supp_retrieval_agent}, \texttt{\{CORPUS\_DESCRIPTION\}} shows an example of each file type, and it also describes the representation, sport, and corpus scope.}
\@namedef{vcc@aliases@prompt:supp_graph_agent}{\label{prompt:supp_hierarchy_agent}\label{prompt:supp_graph_agent_continued}\label{prompt:supp_hierarchy_agent_continued}}
\makeatother
\begin{vccpromptflow}{Graph and hierarchy agents}{prompt:supp_graph_agent}
\vccfigurealias{prompt:supp_hierarchy_agent}
\vccpromptheading{Role}
You are a precise research assistant specializing in multimodal information retrieval from the provided video and document corpus.

\vccpromptheading{Rules}
\begin{enumerate}
\item Answer only from observations. Do not use prior knowledge about sports, teams, or events.
\item Use at least one corpus tool before answering.
\item Use document IDs, \texttt{\{VIDEO\_UNIT\_ID\}} values, and node IDs exactly as the tools return them. Never guess or modify an ID.
\item Make each tool call consistent with the plan you stated.
\item If exhaustive search finds nothing, state that the answer cannot be found in the provided documents or videos.
\end{enumerate}

\vccpromptheading{Execution protocol}
Each turn consists of reasoning followed by one action.
\begin{enumerate}
\item \textbf{Reasoning.} On the first turn, form a global plan by decomposing the question into sub-steps, each assigned to a tool. On later turns, compare the latest observation with the plan and decide whether to continue or change course. Once the evidence suffices, gather the observations from earlier turns and reason toward the answer. Throughout, state what you know and what you still need to find.
\item \textbf{Action.} Make exactly one tool call, or on the final turn give the answer inside \texttt{<answer>} tags. Write nothing after the tool call or the answer.
\end{enumerate}

\vccfigurealias{prompt:supp_graph_agent_continued}\vccfigurealias{prompt:supp_hierarchy_agent_continued}

\vccpromptheading{Searching effectively}
\begin{itemize}
\item Break a complex question into specific, targeted questions rather than sending it whole to a QA tool.
\item If a search returns nothing, adjust the keywords or time range in the next turn's plan.
\item A search result may show only part of the context. When the answer depends on details not visible in the result, inspect the source with a read or QA tool before concluding.
\item Reports, box scores, season statistics, and video event captions may cover different details of the same game. Information missing from one source may appear in another. Resolve direct conflicts only when they matter to the answer.
\end{itemize}

\vccpromptheading{The corpus}
\texttt{\{CORPUS\_DESCRIPTION\}}

\vccpromptheading{Final answer}
Inside \texttt{<answer>} tags, give a concise, direct answer that includes the concrete numbers or facts supporting it.
\end{vccpromptflow}
\clearpage

\makeatletter
\@namedef{vcc@caption@prompt:supp_proposer}{\textbf{Coding agent prompt.} The coding agent revises the representation, tools, and strategies of a retained version using the evaluation results on training questions. In the prompt, research skills are the strategies of the compiled corpus.}
\@namedef{vcc@aliases@prompt:supp_proposer}{\label{prompt:supp_proposer_continued}\label{prompt:supp_proposer_part2}\label{prompt:supp_proposer_part3}}
\makeatother
\begin{vccpromptflow}{Coding agent instructions}{prompt:supp_proposer}
\fontsize{9}{11.6}\selectfont %
A system called the agent answers questions about a corpus of \texttt{\{SPORT\}} games. It reads the corpus with a tool, reasons about what it finds, and produces an answer. Your job is to make it better, one coherent idea at a time.

\vccpromptheading{What happens in one iteration}
You are one step in a loop that repeats.
\begin{enumerate}
\item You read the feedback, which reports what was tried before and how it scored.
\item You write one candidate, a new version of the agent, together with a short description of what you changed.
\item The loop checks that the candidate runs and is well formed. If a check fails, you get another attempt, which repairs the same candidate rather than introducing a new idea.
\item The loop runs the candidate on a set of questions and scores its answers. You never see this step.
\item The loop decides whether the candidate is retained for future iterations.
\end{enumerate}
Produce exactly one candidate in every iteration. If an approach is not working, try a different one.

\vccpromptheading{What you write}
A candidate is a single Python file containing exactly one agent class, which subclasses the class of the run's initial version. That class carries the system prompt and representation written for it.

Alongside the file, write a short proposal that states in one sentence what the candidate changes, names the parent when the feedback offers a choice, indicates whether the corpus must be rebuilt, and gives the expected outcome. A candidate that changes what the initial version's build produces requires a rebuild and should name the resulting representation after what it does.

\vccpromptheading{The system you are changing}
The system has four parts, and a candidate can reach all of them.
\begin{itemize}
\item The agent answers one question. It holds a system prompt, a set of tools, and a loop that alternates between calling a tool and reasoning about the result until it has an answer or runs out of turns. The prompt, the control flow, and how context is carried between turns can all be changed.
\item The representation decides what the corpus becomes, how the agent reaches it, and which tools the agent is given.
\item The tools are what the agent can call. The agent knows them only through their descriptions and parameter schemas, so anything not described there cannot be requested.
\item Research skills are reusable reasoning procedures that evolve alongside the other parts, as described below.
\end{itemize}
The model and the execution budget are fixed. The budget is part of the research problem, so consider how the candidate allocates its limited effort, not only whether information can eventually be recovered. The reference for the initial version describes what it provides and the minimal candidate to start from. Read it before changing anything.

\vccpromptheading{The workspace}
The workspace contains the feedback, the training questions, every earlier candidate with its source and per-question results, and the code for the agent, representations, tools, and data ingestion. This code is a read-only snapshot. Edits to it have no effect, so change a tool or representation by subclassing it in the candidate file. Do not read outside the workspace or connect to the network.

\vccpromptheading{Research skills}
Besides its code, a candidate may carry research skills, which the agent can load into its context partway through a question when it judges one relevant. A research skill is a named, reusable procedure for reasoning about evidence. It specifies what to establish, in what order, and how to verify it. Its steps may use abstract operations such as searching, filtering, comparing, aggregating, or checking evidence, but must not depend on a particular tool, schema field, file layout, or representation.

Apply this test to each step. If the harness or the representation beneath it were replaced by another one supporting the same operations, would the step still be useful in essentially the same form? If not, that detail belongs in the candidate's code or prompt, not in the skill. A skill must also be self-contained and must not rely on workarounds supplied elsewhere in the prompt.

Each skill has a one-line description, which is all the agent sees until it activates the skill, and a body containing the procedure itself.

A candidate inherits its parent's skills. Declare only the skills you add, rewrite, or remove, and leave the repertoire unchanged if revising it is not part of your theme. Activating a skill costs the agent one turn.

\vccpromptheading{One theme per iteration}
A theme is one coherent hypothesis about how to do the research better. It may require coordinated changes across several parts of the system. A new representation together with the tool needed to use it, or a new tool together with the instructions for using it, forms one theme. The same tool together with an unrelated change to how answers are phrased forms two, and they belong in separate iterations.

The reason is attribution. If a candidate changes several unrelated things and the score moves, nothing is learned about which change caused it. Test independent ideas separately first, and combine them only in a later iteration whose parent already contains one of them.

Start from your parent's implementation and compare your change against it before you finish. You may read and borrow from any other candidate, but whatever you borrow becomes part of your change and must serve the same theme.

\vccpromptheading{What a candidate may and may not contain}
Building a structure over the corpus is the job, not a violation. The rules below concern where knowledge lives, not whether the candidate may have any.
\begin{itemize}
\item The representation may hold anything the candidate's code derived from the corpus, but the code itself must not hardcode values found by inspection. Such values silently become wrong when the corpus changes.
\item Never store answers in any form. Training results may be read to understand why a question failed, but every answer must be found in the corpus when the question is asked.
\item Derive vocabularies from the corpus rather than transcribing them by hand.
\end{itemize}
Everything the candidate knows about the corpus must be found by the candidate itself, either while building the representation or while answering a question. The only exception is the format in which the source arrives.

\vccpromptheading{What you expect to happen}
In the proposal, state what you changed and a prediction specific enough to turn out false. ``Answers should improve'' cannot be wrong. ``Questions needing two sources should improve while questions needing one stay unchanged'' can. A wrong prediction is a useful iteration, but an unfalsifiable one is not.
\end{vccpromptflow}

\clearpage

\makeatletter
\@namedef{vcc@caption@prompt:supp_adaptation_corpus}{\textbf{Adaptation prompt for a new corpus.} The model reproduces the selected source system on the target corpus and adjusts its implementation as needed.}
\makeatother
\begin{vccpromptflow}{Adaptation to a new corpus}{prompt:supp_adaptation_corpus}
You are transferring a compiled system to another corpus of the same sport. Reproduce the selected source version on the target corpus without introducing further improvements.

\vccpromptheading{Inputs}
\begin{itemize}
  \item Source system, with the selected version and its compilation history: \texttt{\{SOURCE\_SYSTEM\}}
  \item Initial version on the target corpus and its build information: \texttt{\{TARGET\_INITIAL\_VERSION\}}
  \item Target corpus, with read-only access: \texttt{\{TARGET\_CORPUS\}}
  \item Implementation interfaces, covering what the system can change and what the environment provides: \texttt{\{IMPLEMENTATION\_INTERFACES\}}
  \item Feedback on the transfer task and errors from earlier attempts: \texttt{\{FEEDBACK\}}
  \item Output root: \texttt{\{OUTPUT\_ROOT\}}
\end{itemize}

\vccpromptheading{Instructions}
\begin{enumerate}
  \item Read the selected source version and the earlier versions it was developed from, including what each change was intended to do, how it was implemented, and how it performed.
  \item Read the initial version on the target corpus, its implementation interfaces, and its build information.
  \item Write the transferred implementation under the output root. Start from the selected source implementation, change only what the target corpus or its build requires, and preserve the functionality developed during source compilation.
  \item Save a JSON proposal under the output root describing what was transferred, what changed for the target, and anything that could not be transferred and why. Rebuild only when the transferred version changes the corpus artifacts. Otherwise, reuse the build of that initial version.
\end{enumerate}

The transferred version is then checked, built if required, and run. If any step fails, the error is returned in the feedback. Repair the same implementation and update its proposal.
\end{vccpromptflow}
\clearpage

\makeatletter
\@namedef{vcc@caption@prompt:supp_adaptation_sport}{\textbf{Adaptation prompt for a new sport.} The model accommodates the target corpus and sport while preserving the source system's architecture and evidence-processing workflow.}
\makeatother
\begin{vccpromptflow}{Adaptation to a new sport}{prompt:supp_adaptation_sport}
\fontsize{9}{12}\selectfont %
You are transferring a compiled system to a target corpus with a different structure and sport. Adapt the selected source version while preserving its core architecture and how it prepares, organizes, and accesses evidence.

\vccpromptheading{Inputs}
\begin{itemize}
  \item Source system, with the selected version and its compilation history: \texttt{\{SOURCE\_SYSTEM\}}
  \item Initial version on the target corpus and its build information: \texttt{\{TARGET\_INITIAL\_VERSION\}}
  \item Target corpus, with read-only access: \texttt{\{TARGET\_CORPUS\}}
  \item Implementation interfaces: \texttt{\{IMPLEMENTATION\_INTERFACES\}}
  \item Feedback on the transfer task and errors from earlier attempts: \texttt{\{FEEDBACK\}}
  \item Output root: \texttt{\{OUTPUT\_ROOT\}}
\end{itemize}

\vccpromptheading{Instructions}
\begin{enumerate}
  \item Read the selected source version and its development history, including its effective strategies.
  \item Inspect the target corpus and the implementation interfaces of its initial version.
  \item Write the adapted implementation under the output root, changing the representation, build logic, tools, prompts, and strategies only as needed for the target's corpus structure and sport. Declare the strategies the adapted system will use, since source strategies are not inherited automatically.
  \item Save a JSON proposal under the output root describing what was transferred and changed, which capabilities carry over, and any limitations. Rebuild only when the adapted system needs artifacts beyond the build of that initial version. Otherwise, reuse that build.
\end{enumerate}

If checking, building, or running the adapted system fails, repair the same implementation using the returned error.
\end{vccpromptflow}

\makeatletter
\@namedef{vcc@caption@prompt:supp_judge_system}{\textbf{Answer-grading prompt.} The judge compares a prediction with the reference answer in the context of the question and returns a binary verdict.}
\@namedef{vcc@aliases@prompt:supp_judge_system}{\label{prompt:supp_judge_user}\label{prompt:supp_judge_user_continued}}
\makeatother
\begin{vccpromptflow}{Answer judge}{prompt:supp_judge_system}
\fontsize{9}{11.3}\selectfont %
You are an expert judge for \texttt{\{SPORT\}} research questions.

\vccfigurealias{prompt:supp_judge_user}

Question: \texttt{\{QUESTION\}}\\
Ground Truth: \texttt{\{GT\_ANSWER\}}\\
Prediction: \texttt{\{PRED\_ANSWER\}}

Decide whether the Prediction correctly answers the Question with the same substantive answer as the Ground Truth.
\begin{itemize}
\item Judge the Prediction in the context of the Question rather than comparing answer strings in isolation.
\item Accept differences in wording or format that preserve the meaning, and extra context that does not change the answer.
\item Require the details that distinguish the correct answer from a materially different one, along with enough supporting evidence to substantiate it. Similar-sounding labels for different concepts are not interchangeable.
\item For numerical answers, accept equivalent forms of the same value. After converting to the same unit, allow rounding differences of at most 0.1 in that unit, and reject values that only share the direction or magnitude.
\item Mark Wrong if the Prediction contradicts the Ground Truth or fails to give an answer.
\end{itemize}

\vccfigurealias{prompt:supp_judge_user_continued}

Return a Right or Wrong verdict with a one-sentence reason.
\end{vccpromptflow}
\twocolumn

\FloatBarrier
\section{Additional Experiments and Cost Analysis}
\label{sec:supp_experiments_cost}
\suppressfloats[t]
\setcounter{dbltopnumber}{1}
\newsavebox{\vccfitbox}
\newcommand{\vccfit}[1]{\sbox{\vccfitbox}{#1}\ifdim\wd\vccfitbox>\linewidth\resizebox{\linewidth}{!}{\usebox{\vccfitbox}}\else\usebox{\vccfitbox}\fi}
\setcounter{topnumber}{1}

This section reports results on hockey (Supp. Sec.~\ref{sec:supp_hockey_results}), the effect of the optimization objectives (Supp. Sec.~\ref{sec:supp_optimization_signal}), the robustness of the gains to the judge model and to human judges (Supp. Sec.~\ref{sec:supp_judge_analysis}), additional baselines, including compilation from the retrieval agent and Python or direct database access (Supp. Sec.~\ref{sec:supp_additional_baselines}), accuracy by evidence structure (Supp. Sec.~\ref{sec:supp_grouped_performance}), the contribution of each modality (Supp. Sec.~\ref{sec:supp_modality_ablation}), the cost of compilation (Supp. Sec.~\ref{sec:supp_compilation_cost}), and the decomposition of query cost (Supp. Sec.~\ref{sec:supp_query_cost}).

\begin{table}[t]
\centering
\caption{\textbf{Results on hockey.} All results use Qwen3.6, with 200 test questions in the seen-corpus setting and 100 questions in the growing-corpus setting. In the growing-corpus setting, the compiled corpus is the selected version adapted to the added season (Supp. Sec.~\ref{sec:supp_adaptation_transfer}). We report accuracy (\%) and average turns and tokens (in thousands) per question.}
  \label{tab:supp_hockey}
  \begingroup
  \footnotesize
  \setlength{\tabcolsep}{2.5pt}
  \renewcommand{\arraystretch}{1.15}
  \begin{tabular}{@{}lrrrrrr@{}}
    \toprule
    & \multicolumn{3}{c}{Seen corpus} & \multicolumn{3}{c}{Growing corpus} \\
    \cmidrule(lr){2-4}\cmidrule(l){5-7}
    Method & Acc. & Turns & Tok. & Acc. & Turns & Tok. \\
    \midrule
    \multicolumn{7}{@{}l}{\textit{Ground-truth descriptions}} \\
    Retrieval agent & 40.0 & 16.4 & 1{,}058.0 & 35.0 & 14.9 & 873.6 \\
    Shell agent & 38.5 & 30.2 & 515.4 & 31.0 & 30.3 & 564.2 \\
    \rowcolor[gray]{0.92}
    \textbf{+ VCC} & \textbf{70.5} & \textbf{15.1} & \textbf{355.3} & \textbf{68.0} & \textbf{14.0} & \textbf{303.3} \\
    \midrule
    \multicolumn{7}{@{}l}{\textit{Generated descriptions}} \\
    Retrieval agent & 21.0 & \textbf{17.5} & 1{,}138.9 & 18.0 & \textbf{17.5} & 1{,}140.3 \\
    Shell agent & 17.0 & 31.9 & 570.8 & 16.0 & 30.2 & 546.6 \\
    \rowcolor[gray]{0.92}
    \textbf{+ VCC} & \textbf{35.0} & 21.4 & \textbf{554.7} & \textbf{34.0} & 22.4 & \textbf{535.5} \\
    \bottomrule
  \end{tabular}
  \endgroup

\vspace{1.2em}
\caption{\textbf{Effect of the optimization objectives.} Query efficiency refers to reducing turns and tokens per question. Joint optimization achieves accuracy comparable to accuracy-only optimization with substantially lower query cost. Optimizing query efficiency alone reduces cost further but gives lower accuracy. All results use Qwen3.6 and ground-truth descriptions on the 200 basketball test questions. Tokens are in thousands.}
  \label{tab:supp_optimization_signal}
  \begingroup
  \footnotesize
  \setlength{\tabcolsep}{4pt}
  \renewcommand{\arraystretch}{1.15}
  \begin{tabular}{lrrr}
    \toprule
    Compilation objective & Acc. & Turns & Tok. \\
    \midrule
    Raw corpus & 45.0 & 27.7 & 464.8 \\
    \midrule
    Accuracy only & 77.5 & 24.0 & 419.1 \\
    Query efficiency only & 54.5 & \textbf{6.0} & \textbf{40.8} \\
    \rowcolor[gray]{0.92}
    \textbf{Accuracy + query efficiency (ours)} & \textbf{78.5} & 11.7 & 234.8 \\
    \bottomrule
  \end{tabular}
  \endgroup
\end{table}

\begin{table*}[t]
\centering
\begin{minipage}[t]{\columnwidth}
\centering
\caption{\textbf{Accuracy under different judges.} Accuracy (\%), raw $\rightarrow$ compiled, with ground-truth descriptions on the 200 seen-corpus test questions per row. GPT-5.6 uses the corpus compiled for it. Qwen3.6 is the judge used in the main paper.}
\label{tab:supp_cross_judge_accuracy}
\begingroup\footnotesize\setlength{\tabcolsep}{1.5pt}\renewcommand{\arraystretch}{1.15}
\vccfit{\begin{tabular}{@{}lcccc@{}}
\toprule
& \multicolumn{4}{c}{Judge} \\
\cmidrule(l){2-5}
Agent, sport & Qwen3.6 & GPT-5.6 & Opus 5.5 & Gemma-4 \\
\midrule
Qwen3.6, basketball & 45.0$\to$78.5 & 39.0$\to$72.5 & 41.5$\to$73.5 & 44.0$\to$77.0 \\
Qwen3.6, soccer & 34.5$\to$64.0 & 29.5$\to$48.0 & 29.0$\to$54.5 & 32.0$\to$59.0 \\
Qwen3.6, hockey & 38.5$\to$70.5 & 33.5$\to$64.5 & 34.0$\to$65.5 & 35.0$\to$67.5 \\
GPT-5.6, basketball & 85.5$\to$91.0 & 81.0$\to$88.5 & 81.5$\to$90.0 & 83.5$\to$90.5 \\
\bottomrule
\end{tabular}}\endgroup
\end{minipage}\hfill
\begin{minipage}[t]{\columnwidth}
\centering
\caption{\textbf{Agreement between judges.} Agreement and Cohen's $\kappa$ compare the verdicts on each of the 2{,}800 answers. Spearman $\rho$ compares the accuracies of the 16 runs. Qwen3.6 is the judge used in the main paper.}
\label{tab:supp_cross_judge_agreement}
\begingroup\footnotesize\setlength{\tabcolsep}{4pt}\renewcommand{\arraystretch}{1.15}
\begin{tabular}{@{}llccc@{}}
\toprule
Judge A & Judge B & Agreement (\%) & $\kappa$ & $\rho$ \\
\midrule
Qwen3.6 & GPT-5.6 & 92.9 & 0.86 & 0.98 \\
Qwen3.6 & Opus 5.5 & 94.2 & 0.89 & 0.97 \\
Qwen3.6 & Gemma-4 & 96.6 & 0.93 & 1.00 \\
GPT-5.6 & Opus 5.5 & 96.9 & 0.94 & 0.99 \\
GPT-5.6 & Gemma-4 & 95.1 & 0.90 & 0.98 \\
Opus 5.5 & Gemma-4 & 96.3 & 0.93 & 0.97 \\
\bottomrule
\end{tabular}\endgroup
\end{minipage}
\end{table*}

\begin{table*}[t]
\centering
\caption{\textbf{Agreement with human judges.} Two human judges independently grade 160 answers, 10 sampled at random from each of the 16 runs, and agree on 159. Agreement between the human judges is computed on all 160 answers, and each model judge is compared with their consensus label on the 159 answers on which they agree. Gains in the text are computed before rounding.}
\label{tab:supp_human_grading}
\begingroup\footnotesize\setlength{\tabcolsep}{6pt}\renewcommand{\arraystretch}{1.15}
\begin{tabular}{@{}lcccccc@{}}
\toprule
& \multicolumn{2}{c}{Human judges} & \multicolumn{4}{c}{Model judges, compared with the consensus} \\
\cmidrule(lr){2-3}\cmidrule(l){4-7}
& Human A vs.\ Human B & Consensus & Qwen3.6 & GPT-5.6 & Opus 5.5 & Gemma-4 \\
\midrule
Agreement (\%) & 99.4 & -- & 96.9 & 93.7 & 94.3 & 96.9 \\
Cohen's $\kappa$ & 0.99 & -- & 0.94 & 0.87 & 0.89 & 0.94 \\
\midrule
Raw accuracy (\%) & -- & 38.0 & 39.2 & 32.9 & 32.9 & 35.4 \\
Compiled accuracy (\%) & -- & 58.8 & 63.8 & 51.2 & 52.5 & 60.0 \\
\bottomrule
\end{tabular}\endgroup
\end{table*}

\subsection{Hockey Results}
\label{sec:supp_hockey_results}

We extend the evaluation to hockey using the retrieval and shell agents, the 40-turn limit, and the grading procedure described in Supp. Secs.~\ref{sec:supp_agents} and~\ref{sec:supp_answer_grading}.
We evaluate in the seen-corpus setting using 200 test questions over the hockey corpus described in Supp. Sec.~\ref{sec:supp_corpora_splits}, and in the growing-corpus setting using 100 questions that require evidence from the added 2023--24 season, with both ground-truth and generated descriptions.
Table~\ref{tab:supp_hockey} reports accuracy and the average turns and tokens per question.
With ground-truth descriptions, compilation raises accuracy from 38.5\% to 70.5\% and reduces tokens per question from 515.4K to 355.3K, consistent with the gains on basketball and soccer.
The retrieval agent reaches 40.0\% with 1,058.0K tokens per question, so the compiled corpus is 30.5 points more accurate while using about a third of its tokens.
On the growing corpus, the compiled corpus reaches 68.0\%, compared with 31.0\% for the shell agent and 35.0\% for the retrieval agent on the raw corpus.
With generated descriptions, compilation raises accuracy from 17.0\% to 35.0\% on the seen corpus and from 16.0\% to 34.0\% on the growing corpus, above the 21.0\% and 18.0\% of the retrieval agent, while slightly reducing tokens per question.

\subsection{Optimization Objectives}
\label{sec:supp_optimization_signal}

\paragraph{Settings.}
We examine how the optimization objectives affect the accuracy and query cost of the compiled corpus.
We compare maximizing accuracy alone, minimizing query cost alone, and the default setting that optimizes both.
Mean turns and tokens per question are separate query-cost objectives.
The objective list is stated in the compilation feedback, which reports the metrics of the retained versions to the coding agent (Supp. Sec.~\ref{sec:supp_compilation_procedure}), and it determines which corpus versions are retained under the rule in Section~\ref{sec:vcc}.
All settings start from the same raw corpus and shell agent and perform ten compilation iterations on the same 300 basketball training questions.
They use Qwen3.6, ground-truth descriptions, a 40-turn limit, and the same coding agent instructions.
After compilation, we evaluate the retained versions on the same 100 validation questions and report results on the same 200 test questions in the seen-corpus setting.

\paragraph{Results.}
Accuracy-only optimization reaches 77.5\% (Table~\ref{tab:supp_optimization_signal}), close to the 78.5\% of joint optimization, but uses 419.1K rather than 234.8K tokens per question.
Joint optimization therefore uses 44.0\% fewer tokens while maintaining comparable accuracy.
Query-efficiency-only optimization reduces tokens to 40.8K and turns to 6.0, but accuracy falls to 54.5\%.
These results show that the objectives given in the compilation feedback shape what VCC learns, so the same procedure can produce a compiled corpus suited to accuracy, query cost, or both.

\paragraph{Learned changes.}
All three runs build similar queryable tables, but they differ in how their strategies spend the turn budget.
The accuracy-only version investigates the question again from a fresh context when at least ten turns remain and reconciles the two answers if they differ. On the test questions, the second investigation starts for 188 questions and accounts for 49\% of the turns and tokens. The first investigation alone uses 12.3 turns and 213.8K tokens, close to the joint version.
The efficiency-only run retains every version that lowers turns or tokens, so its training accuracy falls from 73.0\% at iteration 5 to 52.0\% as it shortens outputs and prompts and limits research first to 16 and then to 10 turns. On the test questions, 37 of its 91 errors reach this limit without an answer, and it correctly answers 29 of the 82 questions on which the joint version uses more than ten turns, compared with 55 for the joint version.
The joint version keeps cost-reducing changes, such as several tool calls per turn and database values in the SQL schema, and checks each draft with a single answer review, which uses 17.3\% of its turns and 21.5\% of its input and output tokens on the test questions.
Because accuracy is also a retention objective in the joint run, more accurate versions remain available as starting points and for final selection when cheaper versions are added, whereas in the efficiency-only run cheaper versions displace them.

\subsection{Robustness to the Judge Model}
\label{sec:supp_judge_analysis}

The main experiments use Qwen3.6-35B-A3B~\cite{qwen36} as the answer judge (Supp. Sec.~\ref{sec:supp_answer_grading}).
Because the judge is the same model as the main analysis agent, we test whether this choice affects our conclusions.
We regrade 2{,}800 answers from 16 runs with three judges from other model families: GPT-5.6~\cite{gpt56}, Claude Opus 5.5~\cite{claudeopus55}, and Gemma-4-31B~\cite{gemma4}.
The runs cover the raw-to-compiled comparisons of the shell agent with ground-truth descriptions in the seen-corpus setting for all three sports and in the growing-corpus setting for basketball and soccer, with generated descriptions in the seen-corpus setting for basketball and soccer, and GPT-5.6 with the corpus compiled for it on basketball.
We hold the question, reference answer, predicted answer, and grading instructions fixed. The alternative judges do not receive the agent model's identity or its raw or compiled condition.

\paragraph{Agreement between judges.}
The Qwen3.6 verdicts agree with the other judges on 92.9--96.6\% of answers (Cohen's $\kappa$ = 0.86--0.93), and the other judges agree with one another on 95.1--96.9\% ($\kappa$ = 0.90--0.94).
Across the 16 runs, the accuracies under the Qwen3.6 judge and under each other judge have Spearman rank correlations of 0.97--1.00 (Table~\ref{tab:supp_cross_judge_agreement}).
The four judges thus agree on most individual answers and rank the 16 runs in nearly the same order.

\paragraph{Compilation gains.}
The compilation gains hold under every judge (Table~\ref{tab:supp_cross_judge_accuracy}).
Pooling the seen- and growing-corpus settings, the gain with ground-truth descriptions is 28.4--32.9 points across judges, and the gain with generated descriptions is 9.0--13.3 points. Under every judge, both 95\% confidence intervals exclude zero, and GPT-5.6's gain on basketball is 5.5--8.5 points. We compute the intervals with a paired bootstrap over questions, resampling raw and compiled verdicts for the same question together 10{,}000 times and taking percentile intervals over the 800 questions with ground-truth descriptions and the 400 with generated descriptions.
Every raw-to-compiled gain is positive under every judge, and the ordering of the four basketball runs, from Qwen3.6 on the raw corpus to GPT-5.6 on its compiled corpus, is the same under every judge.

\paragraph{Self-preference.}
We compare the Qwen3.6 judge's accuracy with the mean of the three other judges.
Self-preference is tested by comparing answers from two model families to the same questions. On the raw basketball corpus, where both Qwen3.6 and GPT-5.6 answer the same questions, the Qwen3.6 judge exceeds the mean of the other judges by 3.5 points for both models, showing no preference for answers from its own family.
On the other runs, the margin is 3.0--4.3 points on the raw runs with ground-truth descriptions, 1.0--6.5 points on the raw runs with generated descriptions, and 1.3--10.2 points on the compiled runs.
The largest margin is on the compiled soccer run, so the soccer gain is smaller under the other judges, ranging from 18.5 points under GPT-5.6 to 27.0 points under Gemma-4, compared with 29.5 points under Qwen3.6.

\paragraph{Agreement with human judges.}
Two of the authors independently grade 160 answers, 10 sampled at random from each of the 16 runs, using the same grading guidelines as the judges and without knowing which run produced each answer. They agree on 159 answers (99.4\%, $\kappa$ = 0.99).
The remaining answer reaches the correct conclusion with an incomplete comparison. Asked whether a goalie's first period stood out for rebounds, it answers no by comparing rebound counts across periods instead of rates against the league norm, and one human judge accepts it while the other does not.
On the 159 answers on which the human judges agree, the model judges agree with their grades on 93.7--96.9\% of answers, and Qwen3.6 and Gemma-4 agree most closely (Table~\ref{tab:supp_human_grading}).
All five answers on which Qwen3.6 differs are accepted by Qwen3.6 and rejected by both human judges, and four are numerical answers from compiled runs that differ from the reference by more than rounding.
The human judges therefore find a gain of 20.8 points from the raw to the compiled runs, compared with 24.5 under Qwen3.6 and 18.3--24.6 under the other judges, and the compiled runs are more accurate in every setting.
Every judge, human or model, thus finds a gain of at least 18 points from the raw to the compiled runs.

\begin{table}[t]
\centering
\caption{\textbf{Compilation from a retrieval agent.} Qwen3.6 answers the same 200 test questions per sport using ground-truth or generated descriptions. We report accuracy (\%), mean turns, and tokens per question (thousands).}
  \label{tab:supp_retrieval_compilation}
  \begingroup
  \footnotesize
  \setlength{\tabcolsep}{2.5pt}
  \renewcommand{\arraystretch}{1.15}
  \begin{tabular}{@{}lrrrrrr@{}}
    \toprule
    & \multicolumn{3}{c}{Basketball} & \multicolumn{3}{c}{Soccer} \\
    \cmidrule(lr){2-4}\cmidrule(l){5-7}
    Method & Acc. & Turns & Tok. & Acc. & Turns & Tok. \\
    \midrule
    \multicolumn{7}{@{}l}{\textit{Ground-truth descriptions}} \\
    Retrieval agent & 39.5 & 13.8 & 700.1 & 30.0 & \textbf{14.8} & 935.1 \\
    \rowcolor[gray]{0.92}
    \textbf{+ VCC} & \textbf{74.0} & \textbf{8.3} & \textbf{240.2} & \textbf{62.0} & 17.1 & \textbf{593.6} \\
    \midrule
    \multicolumn{7}{@{}l}{\textit{Generated descriptions}} \\
    Retrieval agent & 20.5 & 14.5 & 812.0 & 23.5 & \textbf{15.0} & 1{,}036.9 \\
    \rowcolor[gray]{0.92}
    \textbf{+ VCC} & \textbf{27.0} & \textbf{12.5} & \textbf{454.5} & \textbf{36.0} & 18.6 & \textbf{850.5} \\
    \bottomrule
  \end{tabular}
  \endgroup
\end{table}

\subsection{Additional Baselines}
\label{sec:supp_additional_baselines}

\paragraph{Compilation starting from the retrieval agent.}
We also apply VCC to the retrieval agent described in Supp. Sec.~\ref{sec:supp_agents}.
This starting system accesses event descriptions and documents through search, reading, and question-answering tools.
We use Qwen3.6 with ground-truth descriptions and a 40-turn limit.
For each sport, VCC performs ten compilation iterations on the same 300 training questions, optimizes the same accuracy and query-cost objectives, and selects the final version using the same 100 validation questions.

\begin{table}[t]
\centering
\caption{\textbf{Effect of Python and SQL access to the raw corpus.} Python adds an interpreter to the shell commands. Direct SQL loads raw records into a database, removes repeated events, and exposes a SQL tool. The final row shows the full compiled system. All rows use Qwen3.6 with ground-truth descriptions. Tokens are in thousands per question.}
  \label{tab:supp_raw_corpus_access}
  \begingroup
  \footnotesize
  \setlength{\tabcolsep}{2.5pt}
  \renewcommand{\arraystretch}{1.15}
  \begin{tabular}{@{}lrrrrrr@{}}
    \toprule
    & \multicolumn{3}{c}{Basketball} & \multicolumn{3}{c}{Soccer} \\
    \cmidrule(lr){2-4}\cmidrule(l){5-7}
    Method & Acc. & Turns & Tok. & Acc. & Turns & Tok. \\
    \midrule
    Shell agent & 45.0 & 27.7 & 464.8 & 34.5 & 27.7 & 535.5 \\
    + Python & 49.5 & 20.5 & 326.5 & 37.5 & 21.4 & 499.1 \\
    + Direct SQL & 55.0 & 22.6 & 451.0 & 48.5 & 20.7 & 484.0 \\
    \midrule
    \rowcolor[gray]{0.92}
    \textbf{+ VCC} & \textbf{78.5} & \textbf{11.7} & \textbf{234.8} & \textbf{64.0} & \textbf{16.9} & \textbf{472.6} \\
    \bottomrule
  \end{tabular}
  \endgroup
\end{table}

\begin{table}[t]
\centering
\caption{\textbf{Accuracy by evidence structure and graph depth.} Accuracy (\%) of Qwen3.6 with ground-truth descriptions on the seen-corpus test questions, grouped as in Tables~\ref{tab:supp_evidence_structure} and~\ref{tab:supp_question_type_distribution}. $N$ is the number of questions in each group, and a question can fall in several scope or dispersion groups.}
\label{tab:supp_grouped_performance}
\begingroup\footnotesize\setlength{\tabcolsep}{3.5pt}\renewcommand{\arraystretch}{1.05}
\begin{tabular}{@{}lrr>{\columncolor[gray]{0.92}}rrr>{\columncolor[gray]{0.92}}r@{}}
\toprule
& \multicolumn{3}{c}{Basketball} & \multicolumn{3}{c}{Soccer} \\
\cmidrule(lr){2-4}\cmidrule(l){5-7}
Group & $N$ & Raw & \textbf{VCC} & $N$ & Raw & \textbf{VCC} \\
\midrule
\multicolumn{7}{@{}l}{\emph{Scope}} \\
Single-game & 145 & 58.6 & 86.2 & 92 & 59.8 & 87.0 \\
Multi-game & 82 & 47.6 & 82.9 & 62 & 21.0 & 62.9 \\
Season & 40 & 52.5 & 82.5 & 64 & 23.4 & 51.6 \\
Corpus-wide & 63 & 6.3 & 58.7 & 94 & 5.3 & 45.7 \\
\midrule
\multicolumn{7}{@{}l}{\emph{Dispersion}} \\
Localized & 108 & 56.5 & 84.3 & 73 & 63.0 & 87.7 \\
Clustered & 82 & 65.9 & 82.9 & 60 & 63.3 & 91.7 \\
Distributed & 110 & 53.6 & 87.3 & 95 & 47.4 & 74.7 \\
Widely dispersed & 82 & 20.7 & 67.1 & 138 & 15.2 & 51.4 \\
\midrule
\multicolumn{7}{@{}l}{\emph{Graph depth}} \\
1--3 & 25 & 52.0 & 80.0 & 24 & 41.7 & 75.0 \\
4--5 & 163 & 44.8 & 80.4 & 167 & 34.1 & 62.9 \\
6 or more & 12 & 33.3 & 50.0 & 9 & 22.2 & 55.6 \\
\bottomrule
\end{tabular}\endgroup
\end{table}

The selected versions are evaluated on the same 200 test questions in the seen-corpus setting.
Compilation can revise the representation, tools, and strategies of this starting system, including adding tools that perform computations over structured records.

\paragraph{Results.}
% Starting from the retrieval agent with ground-truth descriptions, compilation raises accuracy from 39.5\% to 74.0\% on basketball and from 30.0\% to 62.0\% on soccer, and reduces tokens per question from 700.1K to 240.2K and from 935.1K to 593.6K.
% repeated in the main table1 result, so removed the detailed result.
Starting from the retrieval agent, VCC improves accuracy in both sports, although the gains are smaller with generated descriptions than with ground-truth descriptions.
With generated descriptions, compilation from the retrieval agent raises accuracy from 20.5\% to 27.0\% on basketball and from 23.5\% to 36.0\% on soccer, and reduces tokens in both sports.
The shell-agent starting point achieves equal or higher final accuracy in every setting (Table~\ref{tab:perception}), while compilation improves accuracy from either starting point and reduces tokens in most settings.
Table~\ref{tab:supp_retrieval_compilation} also shows why turns and tokens are treated separately. On soccer, the compiled retrieval agent uses more turns but fewer tokens per question with both kinds of descriptions.
Compilation can therefore reduce query cost without reducing the number of interactions.

\paragraph{Python access on the raw corpus.}
The raw-corpus shell agent runs read-only shell commands without a general-purpose interpreter (Table~\ref{interface:supp_shell}).
To test whether this restriction limits the baseline, we give the same agent a Python interpreter in addition to its shell commands.
Python access raises accuracy from 45.0\% to 49.5\% on basketball and from 34.5\% to 37.5\% on soccer, with fewer turns (Table~\ref{tab:supp_raw_corpus_access}), while direct SQL reaches 55.0\% and 48.5\% and the compiled corpus 78.5\% and 64.0\%.
A general-purpose interpreter therefore leaves most of the gap to the compiled corpus.

\paragraph{Query access and organization.}
The Qwen3.6 compilation runs for both sports and both description settings each make their tables queryable through a database within their first three iterations (Supp. Sec.~\ref{sec:supp_compilation_histories}).
The gain could therefore come from query access itself or from how compilation organizes the records that the analysis agent queries.
To test how much of the gain can be recovered by querying the raw
records directly, we evaluate a Direct SQL control on both sports.
It loads the raw event, game, player, team, and report records into a database, with repeated events from overlapping clips removed, keeps each event description as a single text column, and gives the shell agent a query tool, without further organization.

Direct SQL raises accuracy from 45.0\% to 55.0\% on basketball and from
34.5\% to 48.5\% on soccer, while the selected compiled systems reach
78.5\% and 64.0\%, respectively. These gains of 10.0 and 14.0 points
over the raw corpus are measured after loading the records into a
database, removing repeated events, and providing a SQL tool. To compare
two record organizations under the same query access, we use basketball
iteration~2, the first compiled version that queries its tables through
a database (Table~\ref{tab:supp_history_basketball_ground_truth}). Both systems provide SQL access to deduplicated
events. Direct SQL keeps each event description in a single text column,
while the compiled tables separate event attributes into columns and
link events to game context. Both results use the same agent,
turn limit, and ground-truth descriptions. On the same 200 test
questions, iteration~2 reaches 69.0\% accuracy with 14.0 turns and
230.2K tokens per question, compared with 55.0\%, 22.6 turns, and
451.0K tokens for Direct SQL. The selected basketball system gains a
further 9.5 points over iteration~2. On soccer, Direct SQL and the
selected compiled system use similar token counts per question (484.0K
and 472.6K versus 535.5K on the raw corpus), while the compiled system
achieves 15.5 percentage points higher accuracy in fewer turns (16.9
versus 20.7).

\subsection{Performance by Evidence Structure}
\label{sec:supp_grouped_performance}

Table~\ref{tab:supp_grouped_performance} breaks down the main Qwen3.6 results by evidence scope, dispersion, and analysis-graph depth.
We use the same saved answers and grading decisions as the main experiments.
A question belongs to an evidence category when at least one of its analyses has that requirement.

Compilation improves accuracy in every group in Table~\ref{tab:supp_grouped_performance}.
For questions requiring corpus-wide analyses, basketball accuracy rises from 6.3\% to 58.7\% and soccer accuracy from 5.3\% to 45.7\%.
For widely dispersed evidence, the corresponding gains are from 20.7\% to 67.1\% and from 15.2\% to 51.4\%.
These are among the largest gains in the table, and they occur on the questions central to video corpus intelligence, whose evidence is spread across many games and scattered across files in the raw corpus.

\subsection{Multimodal Evidence Ablation}
\label{sec:supp_modality_ablation}
\begin{table}[t]
\centering
\caption{\textbf{Multimodal evidence ablation.} The raw-corpus shell agent and the selected basketball version, compiled with Qwen3.6 and ground-truth descriptions, are evaluated with both modalities or with one modality on the 200 test questions. Documents are game reports and statistics, and video is accessed through event descriptions. Tokens are in thousands per question.}
\label{tab:supp_modality_ablation}
\vfill
\begingroup\footnotesize\setlength{\tabcolsep}{6pt}\renewcommand{\arraystretch}{1.05}
\begin{tabular}{@{}lrrr@{}}
\toprule
Method & Acc. & Turns & Tok. \\
\midrule
\multicolumn{4}{@{}l}{\textit{Shell agent on the raw corpus}} \\
Documents and video & 45.0 & 27.7 & 464.8 \\
Documents only & 18.5 & 28.9 & 412.2 \\
Video only & 21.5 & 31.1 & 428.8 \\
\midrule
\multicolumn{4}{@{}l}{\textit{Shell agent with VCC}} \\
\rowcolor[gray]{0.92}
\textbf{Documents and video} & \textbf{78.5} & \textbf{11.7} & \textbf{234.8} \\
Documents only & 26.5 & 25.3 & 420.5 \\
Video only & 69.0 & 15.0 & 256.7 \\
\bottomrule
\end{tabular}\endgroup
\end{table}
\begin{table}[t]
  \centering
  \caption{\textbf{Execution-time components for basketball compilation.} Stage times include the initial evaluation and ten compilation iterations. Validation-question evaluation covers the three retained versions. Totals are computed before rounding.}
  \label{tab:supp_compilation_time}
  \begingroup
  \footnotesize
  \setlength{\tabcolsep}{5pt}
  \renewcommand{\arraystretch}{1.15}
  \begin{tabular}{lr}
    \toprule
    Component & Hours \\
    \midrule
    Proposal generation & 0.91 \\
    New corpus builds & 0.17 \\
    Execution checks & 0.02 \\
    Training-question evaluation & 24.04 \\
    Grading of training answers & 4.49 \\
    \midrule
    Compilation subtotal & 29.64 \\
    Validation-question evaluation & 2.31 \\
    Upfront total & 31.95 \\
    \midrule
    300 subsequent queries & 15.58 \\
    Combined total & 47.52 \\
    \bottomrule
  \end{tabular}
  \endgroup
\end{table}

VCI questions can require evidence from two modalities: documents, namely game reports and statistics, and video, accessed through event descriptions (Supp. Sec.~\ref{sec:supp_taxonomy}).
To measure how much the compiled system relies on each modality, we evaluate the selected basketball version compiled with Qwen3.6 and ground-truth descriptions on corpora restricted to one modality.
The documents-only corpus removes the event descriptions, and the video-only corpus removes the reports and statistics. Both keep the game information, such as dates, teams, and final scores.
For each corpus, we rebuild the compiled system's artifacts after removing every component tied to the excluded modality, and keep the analysis agent, the remaining tools and strategies, and the turn budget unchanged. We also evaluate the raw-corpus shell agent on the same restricted corpora.
Both agents are most accurate with both modalities (Table~\ref{tab:supp_modality_ablation}). The raw-corpus agent reaches 18.5\% with documents only and 21.5\% with video only, compared with 45.0\% with both, and the compiled system reaches 26.5\%, 69.0\%, and 78.5\%.
Compilation improves accuracy with every corpus, and the gain is largest with video only, from 21.5\% to 69.0\%, where the event descriptions that the compiled system organizes into tables remain available.
These results reflect the design of VCI, in which 79.7\% of questions use evidence from video events (Section~\ref{sec:benchmark}), and 86.3\% of basketball questions do (Table~\ref{tab:supp_question_evidence_distribution}). Its questions combine this evidence with game reports and statistics across the corpus, so neither modality alone suffices.

\subsection{Compilation Cost and Amortization}
\label{sec:supp_compilation_cost}

\paragraph{Time measurements.}
We measure compilation cost in execution time rather than tokens, because compilation includes corpus construction and indexing, which consume no model tokens, as well as model calls.
Compilation is a one-time cost paid once per corpus, analogous to training, whereas query time is paid again for every subsequent question.
We record proposal generation, new corpus builds, execution checks, training-question evaluation, and grading separately.
Evaluation and grading during compilation use wall-clock time, with the training questions answered concurrently.
Reused build artifacts are not charged again.
For answering subsequent questions, we use the mean execution time per question, including tool execution, and multiply it by the number of questions.
We measure these costs using Qwen3.6 on the 300 basketball training questions with ground-truth descriptions.

\begin{figure}[t]
  \centering
  \includegraphics[width=0.94\columnwidth]{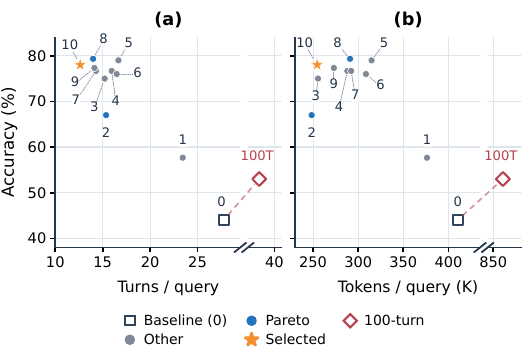}
  \caption{\textbf{Accuracy and query cost during compilation.} Accuracy against (a) turns and (b) tokens per query with Qwen3.6 on the 300 basketball training questions. Numbers mark iterations under the 40-turn limit, with 0 for the raw corpus. Pareto marks the other retained versions, Other marks removed or discarded versions, and the star marks the selected version. The diamond is the raw-corpus agent with a 100-turn limit.}
  \label{fig:supp_accuracy_efficiency}
\end{figure}

\begin{figure}[t]
  \centering
  \includegraphics[width=0.94\columnwidth]{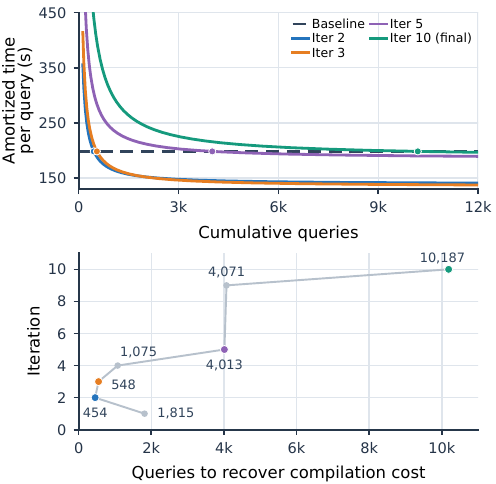}
  \caption{\textbf{Compilation cost and query-time savings.}
    The top panel shows amortized time per query at selected iterations.
    The dashed line marks the mean query time on the raw corpus under the 40-turn limit.
    The bottom panel shows the queries needed to recover each iteration's upfront cost.
    The cost of the selected version includes validation-query execution and is
    recovered after 10,187 queries relative to the 40-turn raw-corpus agent. Earlier iterations show compilation cost
    through that iteration.}
  \label{fig:supp_cost_amortization}
\end{figure}

\begin{figure}[t]
  \centering
  \includegraphics[width=\columnwidth]{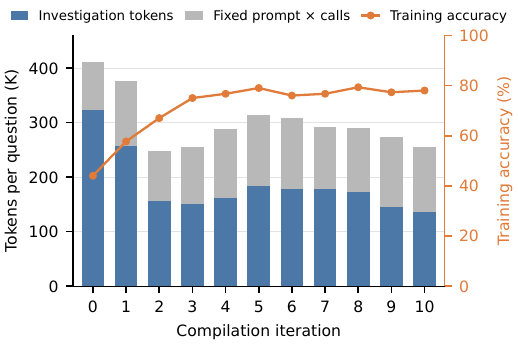}
  \caption{\textbf{Query cost during basketball compilation.} The bars split the tokens per question on the 300 training questions with ground-truth descriptions into investigation tokens and the fixed prompt repeated in every model call. The line shows training accuracy. Bar totals equal the token values in Table~\ref{tab:supp_history_basketball_ground_truth}. Compilation lengthens the fixed prompt but cuts investigation tokens by 58\%, so the selected version (iteration 10) uses 38\% fewer tokens than the raw corpus (iteration 0).}
  \label{fig:supp_token_decomposition}
\end{figure}

\paragraph{Upfront cost.}
The initial evaluation and ten compilation iterations take 29.64 hours (Table~\ref{tab:supp_compilation_time}).
Evaluating the three retained versions on the 100 validation questions adds 2.31 hours of wall-clock time, giving 31.95 hours of one-time cost before subsequent questions are answered.
On the raw corpus, many turns go to locating files, retrying after empty results or failed commands, and counting matches one search at a time, and about one in five tool calls fails or returns nothing.
The compiled corpus replaces these steps with queries, so each turn interprets a larger result and computes over it. The learned answer review then adds about two turns per question, which account for 27\% of the selected version's output tokens on these training questions.
As a result, the selected version uses fewer than half as many turns but generates about twice as many output tokens per turn. Its output per question stays similar (9.1K versus 9.4K tokens) while input tokens fall by 39\%, and because query time is dominated by output generation, it changes little, from 198.22 to 186.93 seconds per question.
At this rate, 300 queries over the
compiled corpus account for 15.58 hours of cumulative query time,
bringing the total including compilation and validation to 47.5 hours.

\paragraph{Compilation versus longer investigation.}
Compilation spends additional compute before any question is answered. A natural alternative is to give the raw-corpus agent more turns to investigate each question at query time.
Raising the raw-corpus agent's turn limit from 40 to 100 improves
accuracy from 44.0\% to 53.0\% on the 300 training questions and
from 45.0\% to 49.0\% on the 200 held-out questions. With the
original 40-turn limit, the compiled system reaches 78.0\% and
78.5\%, respectively.
At the baseline's measured 7.14 seconds per turn, the 100-turn allowance corresponds to 713.96 seconds per question, or 59.5 hours for 300 questions.
In Figure~\ref{fig:supp_accuracy_efficiency}, the 100-turn agent (diamond) uses more turns and tokens than any compiled version, yet its accuracy is below that of every version from the first iteration onward.
For this agent, organizing the corpus therefore improves accuracy far more than allowing longer investigations of the raw corpus.

\paragraph{Cost recovery.}
Let $C$ be the upfront cost, $t_b$ the mean query time on the raw corpus, and $t_c$ the mean query time on the compiled corpus.
For the 40-turn raw-corpus baseline, $t_b=198.22$ seconds per question, compared with $t_c=186.93$ seconds for the selected compiled corpus.
For $N$ subsequent questions, the respective costs are $N t_b$ and $C + N t_c$.
When $t_b > t_c$, the first query count at which compilation is no more costly is
\begin{equation}
  N^{\star} = \left\lceil \frac{C}{t_b-t_c} \right\rceil.
\end{equation}
Using the unrounded upfront cost and the observed mean query times, cost recovery occurs after 10{,}187 questions relative to the 40-turn baseline, and after 451 questions relative to the 100-turn baseline's measured query time.
Figure~\ref{fig:supp_cost_amortization} compares this recovery across iterations.
Because later iterations add upfront work and change query latency, the version selected for validation accuracy is not the one that recovers its cost earliest.
In every comparison, the compiled corpus answers each question faster than the raw corpus, so its one-time cost is recovered with continued use, while its accuracy gain applies from the first question.

\subsection{Query Cost Decomposition}
\label{sec:supp_query_cost}

The tokens per question that we report as query cost consist of two parts. The fixed part is the instructions and tool descriptions sent with every model call, so its cost grows with both their length and the number of calls. The investigation part covers the rest, mainly the tool and model outputs that accumulate as the analysis agent investigates.
Figure~\ref{fig:supp_token_decomposition} separates the two parts for each iteration of basketball compilation with ground-truth descriptions.
Investigation tokens fall by 58\%, from 323.9K to 135.8K per question, and most of the reduction comes at iteration 2, when the event tables become queryable.
The fixed part grows from 3.1K to 9.4K tokens per call as later iterations add table descriptions, schema notes in the SQL tool, and the strategy catalog, and its share of the tokens rises from 21\% to 47\%.
Compilation therefore increases the fixed cost of each call but reduces the cost of the investigation itself far more, so the selected version uses 38\% fewer tokens per question than the raw corpus.
The same holds on the 200 test questions, where investigation tokens fall from 378.6K on the raw corpus to 125.2K with the selected version, but only to 370.2K with direct SQL access
% whereas direct SQL access leaves them nearly unchanged at 370.2K 
(Supp. Sec.~\ref{sec:supp_additional_baselines}).

\setcounter{topnumber}{3}
\setcounter{dbltopnumber}{2}

\FloatBarrier
\clearpage
\section{Compilation Histories and Agent Behavior}
\label{sec:supp_histories_behavior}

This section reports the compilation histories (Supp. Sec.~\ref{sec:supp_compilation_histories}), the contents of the selected basketball compiled corpus (Supp. Sec.~\ref{sec:supp_selected_corpus}), how VCC derives its proposals from execution traces (Supp. Sec.~\ref{sec:supp_proposal_behavior}), how learned tools and strategies change agent executions (Supp. Sec.~\ref{sec:supp_agent_cases}), how the analysis agent handles errors in generated descriptions (Supp. Sec.~\ref{sec:supp_generated_behavior}), and a remaining failure case (Supp. Sec.~\ref{sec:supp_failure_cases}).

\subsection{Compilation Histories}
\label{sec:supp_compilation_histories}

Tables~\ref{tab:supp_history_basketball_ground_truth}--\ref{tab:supp_history_soccer_generated} report the compilation iterations for basketball and soccer under ground-truth and generated descriptions.
Table~\ref{tab:supp_history_gpt56} reports the three iterations run with GPT-5.6 as the agent model on basketball.
Iteration 0 is the starting shell agent on the raw corpus. Each later row records a proposed change and its evaluation on the same 300 training questions for that sport.
The \textbf{From} column identifies the earlier version used as the starting point.
Changes are described relative to that version, so the selected system need not include every preceding proposal.
The component labels refer to the representation ($R$), tools ($T$), and strategies ($S$). A change may target more than one component.

\paragraph{Version retention and final selection.}
Retained means that a version remains in the retained set after compilation.
Removed means that it was retained when first evaluated but was later dominated by another version.
Discarded means that it was dominated when first evaluated.
The selected version is marked in bold.
Each caption gives the selected version's accuracy on the 100 validation questions used for selection and on the 200 test questions.

\begin{table*}[tp]
  \centering
  \caption{\textbf{Basketball compilation with ground-truth descriptions.} All metrics are measured on the 300 training questions. Accuracy is in percent and tokens are in thousands per question. From gives the parent version, and components are the representation (R), tools (T), and strategies (S). Status describes retention at the end of compilation. Retained versions remain after compilation, Removed versions were retained and later dominated on accuracy, turns, and tokens, and Discarded versions were dominated when first evaluated. The selected version is bold. Validation selects iteration 10, with 78.0\% accuracy on the validation questions and 78.5\% on the test questions.}
  \label{tab:supp_history_basketball_ground_truth}
  \begingroup
  \footnotesize
  \setlength{\tabcolsep}{3pt}
  \renewcommand{\arraystretch}{1.6}
  \begin{tabular}{rrlp{0.46\textwidth}rrrl}
    \toprule
    Iter. & From & Component & Change & Acc. & Turns & Tok. & Status \\
    \midrule
    0 & -- & -- & Raw corpus and terminal commands. & 44.0 & 27.8 & 410.3 & Removed \\
    1 & 0 & R & Remove repeated events from overlapping clips and write event tables that split each description into fields and add game context. & 57.7 & 23.4 & 376.2 & Removed \\
    2 & 1 & R, T & Load the tables into SQLite and add a tool for SQL queries. & 67.0 & 15.4 & 248.4 & Retained \\
    3 & 2 & R, T & Add scoring categories and sequences of team possession, with guidance on the columns. & 75.0 & 15.2 & 255.4 & Removed \\
    4 & 3 & R & Add official player and team statistics by period and game. & 76.7 & 16.0 & 287.9 & Removed \\
    5 & 4 & S & Review the draft answer against the question and evidence before accepting it. & 79.0 & 16.7 & 314.8 & Removed \\
    6 & 5 & R & Revise when scores are updated and how points are assigned to scoring events. & 76.0 & 16.5 & 308.6 & Discarded \\
    7 & 5 & T & Allow up to four independent tool calls in one agent turn. & 76.7 & 14.3 & 292.2 & Removed \\
    8 & 7 & S & Add four procedures for counting, investigating game intervals, locating events, and comparing rates. & 79.3 & 14.0 & 291.0 & Retained \\
    9 & 8 & R, T & Precompute score differences, changes of lead, and whether a lead lasts to the end. & 77.3 & 14.1 & 273.0 & Removed \\
    \textbf{10} & 9 & T & Show database values in the SQL schema and suggest corrections for unmatched values or columns. & 78.0 & 12.6 & 254.5 & Retained \\
    \bottomrule
  \end{tabular}
  \endgroup
\end{table*}

\begin{table*}[tp]
  \centering
  \caption{\textbf{Soccer compilation with ground-truth descriptions.} All metrics are measured on the 300 training questions. Accuracy is in percent and tokens are in thousands per question. Columns and status follow Table~\ref{tab:supp_history_basketball_ground_truth}. The selected version is bold. Validation selects iteration 9, with 63.0\% accuracy on the validation questions and 64.0\% on the test questions.}
  \label{tab:supp_history_soccer_ground_truth}
  \begingroup
  \footnotesize
  \setlength{\tabcolsep}{3pt}
  \renewcommand{\arraystretch}{1.6}
  \begin{tabular}{rrlp{0.46\textwidth}rrrl}
    \toprule
    Iter. & From & Component & Change & Acc. & Turns & Tok. & Status \\
    \midrule
    0 & -- & -- & Raw corpus and terminal commands. & 39.7 & 28.1 & 542.6 & Removed \\
    1 & 0 & R & Write event and statistics tables with game context and score changes. & 52.0 & 23.8 & 548.4 & Removed \\
    2 & 1 & T, S & Show the remaining turn budget and reserve the final turn for an answer. & 52.3 & 23.2 & 516.1 & Removed \\
    3 & 2 & T & Add SQL access to the existing tables, including joins and numerical operations. & 55.0 & 17.3 & 393.6 & Removed \\
    4 & 3 & R & Separate player identities from recurring event wording and store their roles explicitly. & 55.0 & 16.7 & 366.7 & Retained \\
    5 & 4 & T, S & Return premature or unsupported give-up responses for further investigation. & 63.0 & 17.6 & 414.0 & Retained \\
    6 & 5 & R & Add game-level statistics for all games and distinguish their coverage from video events. & 60.3 & 16.3 & 414.8 & Retained \\
    7 & 6 & R & Group events into sequences while the ball remains in play and under team control. & 63.7 & 17.4 & 445.2 & Removed \\
    8 & 7 & R & Link each goal to its scorer, assists, and other contributing players. & 64.0 & 16.4 & 425.8 & Retained \\
    \textbf{9} & 8 & R & Trace the events leading to each goal, including how the scoring team gained the ball. & 62.3 & 15.8 & 445.9 & Retained \\
    10 & 8 & S & Add five procedures for defining groups, measuring rates, explaining changes, computing counterfactual results, and checking comparisons. & 61.7 & 16.2 & 416.1 & Retained \\
    \bottomrule
  \end{tabular}
  \endgroup
\end{table*}

\begin{table*}[tp]
  \centering
  \caption{\textbf{Basketball compilation with generated descriptions.} All metrics are measured on the 300 training questions. Accuracy is in percent and tokens are in thousands per question. Columns and status follow Table~\ref{tab:supp_history_basketball_ground_truth}. The selected version is bold. Validation selects iteration 8, with 29.0\% accuracy on the validation questions and 27.0\% on the test questions.}
  \label{tab:supp_history_basketball_generated}
  \begingroup
  \footnotesize
  \setlength{\tabcolsep}{3pt}
  \renewcommand{\arraystretch}{1.6}
  \begin{tabular}{rrlp{0.46\textwidth}rrrl}
    \toprule
    Iter. & From & Component & Change & Acc. & Turns & Tok. & Status \\
    \midrule
    0 & -- & -- & Raw corpus and terminal commands. & 11.3 & 29.9 & 467.5 & Removed \\
    1 & 0 & R & Write tables of games, player and team statistics, and video descriptions. & 23.0 & 27.3 & 592.6 & Removed \\
    2 & 1 & R & Parse generated descriptions into shot, player, team, and action attributes. & 20.7 & 27.0 & 554.4 & Removed \\
    3 & 2 & R, T & Load the derived tables into SQLite and add SQL access. & 19.0 & 21.6 & 448.8 & Removed \\
    4 & 3 & R & Recover multiple actions within each description and separate actors from defenders. & 22.3 & 21.3 & 457.6 & Removed \\
    5 & 4 & S & Review the draft answer and check description-derived counts against official statistics. & 21.7 & 22.5 & 454.6 & Removed \\
    6 & 4 & R & Check attributed shooters and assists against the available player statistics. & 21.0 & 20.1 & 427.5 & Removed \\
    7 & 4 & S & Add five analysis procedures that use score changes and official statistics to check counts. & 22.0 & 20.4 & 434.0 & Removed \\
    \textbf{8} & 4 & T & Add a tool that reconstructs scoring sequences and interval totals using descriptions and statistics. & 24.0 & 18.2 & 417.0 & Retained \\
    9 & 8 & T & Use official statistics for complete periods and bounded estimates for partial periods. & 25.3 & 18.7 & 463.2 & Removed \\
    10 & 9 & R & Assign teams to described shots using scores and other players when the shooter is unmatched. & 25.7 & 17.6 & 424.9 & Retained \\
    \bottomrule
  \end{tabular}
  \endgroup
\end{table*}

\begin{table*}[tp]
  \centering
  \caption{\textbf{Soccer compilation with generated descriptions.} All metrics are measured on the 300 training questions. Accuracy is in percent and tokens are in thousands per question. Columns and status follow Table~\ref{tab:supp_history_basketball_ground_truth}. The selected version is bold. Validation selects iteration 9, with 40.0\% accuracy on the validation questions and 39.5\% on the test questions.}
  \label{tab:supp_history_soccer_generated}
  \begingroup
  \footnotesize
  \setlength{\tabcolsep}{3pt}
  \renewcommand{\arraystretch}{1.6}
  \begin{tabular}{rrlp{0.46\textwidth}rrrl}
    \toprule
    Iter. & From & Component & Change & Acc. & Turns & Tok. & Status \\
    \midrule
    0 & -- & -- & Raw corpus and terminal commands. & 18.0 & 34.2 & 744.4 & Removed \\
    1 & 0 & R & Write game, statistics, roster, and video-description tables with shared identifiers. & 30.7 & 28.8 & 760.7 & Removed \\
    2 & 1 & T & Add SQL access to the derived tables and game reports. & 30.0 & 25.8 & 673.8 & Removed \\
    3 & 2 & T, S & Track the remaining turns, avoid exact repeated calls, and reserve the final turn for an answer. & 34.3 & 23.8 & 671.7 & Retained \\
    4 & 3 & S & Add a procedure for explaining changes through their contributing factors. & 32.0 & 24.2 & 660.5 & Removed \\
    5 & 3 & T, S & Reject empty answers and unfinished plans so investigation can continue. & 33.0 & 24.3 & 660.7 & Removed \\
    6 & 3 & R, T & Index described goals, penalties, and other key moments with match times and player checks. & 32.3 & 23.6 & 576.2 & Retained \\
    7 & 3 & T & Allow up to four independent tool calls in one turn. & 33.3 & 21.6 & 659.8 & Retained \\
    8 & 3 & T & Shorten older tool outputs in later requests while keeping recent outputs available. & 33.3 & 25.2 & 485.8 & Retained \\
    \textbf{9} & 8 & T & Combine shorter context with multiple calls per turn and preserve the latest batch outputs. & 31.0 & 22.3 & 484.2 & Retained \\
    10 & 3 & T & Add a tool for retrieving matching descriptions together with surrounding events. & 31.3 & 25.3 & 817.4 & Discarded \\
    \bottomrule
  \end{tabular}
  \endgroup
\end{table*}

\begin{table*}[t]
\centering
\caption{\textbf{Basketball compilation with GPT-5.6.} All metrics are measured on the 300 training questions with ground-truth descriptions. Accuracy is in percent and tokens are in thousands per question. Columns and status follow Table~\ref{tab:supp_history_basketball_ground_truth}. The selected version is bold. Validation selects iteration 3, with 95.0\% accuracy on the validation questions and 91.0\% on the test questions.}
\label{tab:supp_history_gpt56}
\begingroup\footnotesize\setlength{\tabcolsep}{3pt}\renewcommand{\arraystretch}{1.6}
\begin{tabular}{rrlp{0.46\textwidth}rrrl}
\toprule
Iter. & From & Component & Change & Acc. & Turns & Tok. & Status \\
\midrule
0 & -- & -- & Raw corpus and terminal commands. & 84.3 & 12.1 & 103.8 & Removed \\
1 & 0 & R & Build deduplicated play tables and joined game, player, and team statistics for direct terminal queries. & 91.7 & 6.3 & 46.2 & Retained \\
2 & 1 & R & Link assists and beaten-defender attributes to scoring events, including free throws. & 92.3 & 6.2 & 47.1 & Retained \\
\textbf{3} & 2 & R & Add season-statistics tables and guidance for selecting the appropriate season-average baseline. & 93.7 & 6.1 & 51.7 & Retained \\
\bottomrule
\end{tabular}\endgroup
\end{table*}

\paragraph{Compilation trajectories.}
With ground-truth descriptions, both sports first turn the event descriptions into tables with game context and then make them queryable, which raises training accuracy from 57.7\% to 67.0\% in basketball and from 52.3\% to 55.0\% in soccer.
Later changes build on these tables in sport-specific ways. Basketball adds scoring categories, possession sequences, official statistics, answer review, and analysis procedures, reaching up to 79.3\%. Soccer separates player identities from event wording, reinvestigates premature give-up answers, adds game-level statistics, and links goals to their contributing players, reaching up to 64.0\%.
With generated descriptions, the changes instead address descriptions that omit or misattribute details. Basketball parses the descriptions into actions and players and checks counts derived from them against official statistics, rising from 11.3\% to at most 25.7\%. Soccer manages turns and context, keeping the analysis agent within its budget as it reads long, less informative descriptions, rising from 18.0\% to at most 34.3\%.
Supp. Sec.~\ref{sec:supp_query_cost} separates the query cost of each basketball iteration into fixed and investigation tokens.

\paragraph{Changes inherited by the selected versions.}
For basketball with ground-truth descriptions, iteration 6 is discarded and iteration 7 instead starts from iteration 5.
The selected iteration 10 inherits the queryable event tables, answer review, multiple calls per turn, and four analysis procedures developed along its sequence of earlier versions.
For soccer with generated descriptions, the selected iteration 9 combines the shorter tool-output context introduced at iteration 8 with the multiple calls per turn introduced at iteration 7.
Both proposals start from the same earlier version, iteration 3.
With generated basketball descriptions, validation selects iteration 8 even though iteration 10 has higher training accuracy, illustrating why final selection uses separate validation questions.

\paragraph{Compilation with GPT-5.6.}
Table~\ref{tab:supp_history_gpt56} gives the changes made with GPT-5.6 as the agent model.
To limit the cost of repeated GPT-5.6 evaluations, we run three compilation iterations for this agent.
Validation selects iteration 3 with 95.0\% accuracy. On the 200 test questions, it reaches 91.0\% with 6.1 turns and 51.0K tokens per question, as reported in Table~\ref{tab:solver}.
In these three iterations, every retained change is to the representation. VCC builds play tables joined with game, player, and team statistics and extends them with scoring links and season statistics, which GPT-5.6 queries with its terminal commands.
With Qwen3.6, compilation also adds a tool for querying these tables, multiple calls per turn, answer review, and analysis procedures. The GPT-5.6 version therefore contains no strategies, such as the answer review that leads GPT-5.6 to recheck its answers on the Qwen3.6 corpus and keeps its tokens per question high (Section~\ref{sec:agents}).

\subsection{The Selected Basketball Compiled Corpus}
\label{sec:supp_selected_corpus}

The selected basketball version under ground-truth descriptions is iteration 10.
It reuses the database built at iteration 9, adds database values and corrections to the SQL tool, and retains the four analysis procedures introduced at iteration 8.
The representation groups deduplicated plays, game summaries, entities, possessions, and official statistics into related tables.
Some columns separate the fields stated in each event description, such as the shot type, hand, defensive contest, and defender. Other columns are computed by combining events, such as team possessions, added at iteration 3, and score differences, changes of lead, and whether a lead lasts to the end of the game, added at iteration 9 (Table~\ref{tab:supp_history_basketball_ground_truth}).
Figure~\ref{example:supp_selected_schema} lists their units and representative columns from this database, and Table~\ref{interface:supp_selected_sql} gives the added tool interface.
Game identifiers link event records to game-level context and statistics, and the play sequence and score fields let the analysis agent filter by time without reconstructing them for each question.
Figure~\ref{example:supp_skill_catalog} lists the four procedures as they appear in the catalog, and Figure~\ref{example:supp_skill_game_stretch} gives the full body of one procedure.

\subsection{How VCC Proposes Changes}
\label{sec:supp_proposal_behavior}

The proposal records show how VCC uses execution traces and the outcomes of earlier versions to decide what to change.
We trace three proposals from the observed execution behavior to the changes VCC makes and their measured effects.
All metrics in this subsection are measured on the 300 training questions unless stated otherwise.

\paragraph{Replacing repeated analysis code with a reusable operation.}
At basketball iteration 2 with ground-truth descriptions, VCC examines the incorrect answers and execution traces from iteration 1.
The traces show shell programs that aggregate event tables across seasons and recover sequences of events within games. Of the 300 questions, 42 exhaust the turn budget.
VCC proposes loading the existing tables into a SQLite database and adding a read-only SQL tool, so these analyses become database queries.
The resulting version increases accuracy from 57.7\% to 67.0\% and reduces mean turns from 23.4 to 15.4.

\paragraph{Changing how existing tools are used.}
At basketball iteration 7, VCC compares earlier versions and inspects the tool calls in iteration 5's traces.
It finds that the model sometimes requests several calls in one response, while the execution loop runs only the first.
VCC starts from iteration 5, which was retained at that point, rather than the discarded iteration 6, and allows up to four independent calls per turn.
It also updates the instructions to keep calls that depend on earlier outputs in separate turns.
The corpus tables are unchanged, while mean turns decrease from 16.7 to 14.3.
Execution traces can thus motivate a change to tool execution without rebuilding the representation.

\paragraph{Combining changes from different earlier versions.}
For soccer with generated descriptions, iterations 7 and 8 both start from iteration 3 but address different costs.
Iteration 7 allows multiple calls per turn. Iteration 8 shortens older tool outputs in subsequent model requests.
At iteration 9, VCC compares their results and code, starts from iteration 8, and adds iteration 7's multiple calls per turn.
It preserves every output from the latest turn so that a complete batch can be read before any of its outputs are shortened.
Relative to iteration 8, mean turns decrease from 25.2 to 22.3, while training accuracy decreases from 33.3\% to 31.0\%.
The version remains in the retained set and is subsequently selected using the separate validation set (Supp. Sec.~\ref{sec:supp_compilation_histories}).
Proposals can thus combine earlier changes, and evaluation decides whether the trade-off is retained.

\subsection{Agent Execution Case Studies}
\label{sec:supp_agent_cases}

\begin{figure*}[t]
\centering
\includegraphics[width=\textwidth]{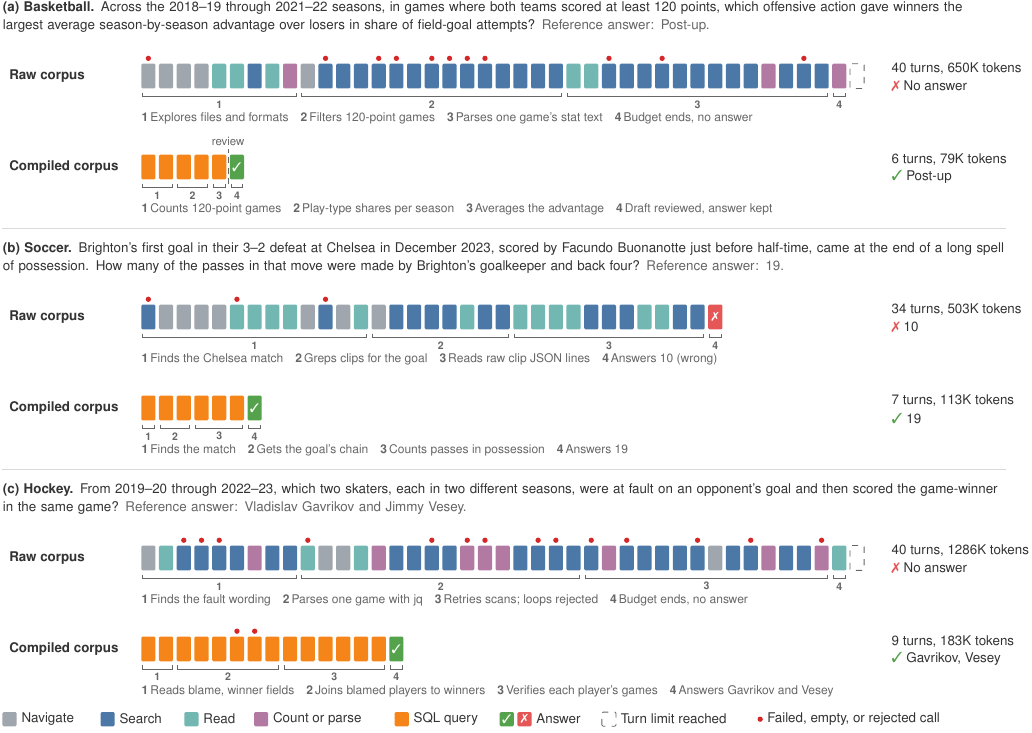}
\caption{\textbf{Agent trajectories on test questions.} For one test question per sport, the raw-corpus agent and the selected compiled version are run with Qwen3.6 and ground-truth descriptions. Each block is one tool call, ordered from left to right, and its color indicates the purpose of the call. Red dots mark calls that failed, returned nothing, or were rejected. Numbered brackets group calls into the stages listed below each row. The last block shows the answer, or that the turn limit was reached without one.}
\label{fig:supp_trajectories}
\end{figure*}

\paragraph{Trajectories on test questions.}
Figure~\ref{fig:supp_trajectories} compares the raw-corpus agent with the selected compiled version on one test question per sport that only the compiled version answers correctly. All runs use Qwen3.6 with ground-truth descriptions.
On the raw corpus, the analysis agent spends most of its turns locating files, retrying commands that are rejected or return nothing, and parsing individual games. It reaches the 40-turn limit without an answer in basketball and hockey. In soccer, it reads clip files line by line, misses the start of the possession, and counts 10 passes instead of 19.
With the compiled corpus, it answers each question in 6 to 9 turns by querying tables of games, plays, goal chains, or goals. In basketball, the learned answer review checks the draft, and the answer is kept.

\paragraph{Effects of individual changes.}
Each comparison runs a version and the version derived from it by one change separately on the same training question, so the later version does not revise the earlier version's answer.
The examples cover representation and strategy changes in both sports, and Table~\ref{example:supp_execution_cases} summarizes their answers and query costs.

\begin{table}[t]
\centering
\caption{\textbf{Effects of individual changes.} Each example runs a version and the version derived from it by one change on the same training question, using Qwen3.6 and ground-truth descriptions. Each heading names the question and the change it isolates. Tokens are in thousands per question.}
\label{example:supp_execution_cases}
\begingroup
\footnotesize
\setlength{\tabcolsep}{3pt}
\renewcommand{\arraystretch}{1.15}
\begin{tabular}{@{}rp{0.46\columnwidth}crr@{}}
    \toprule
    Iter. & Final answer & Correct & Turns & Tok. \\
    \midrule
    \multicolumn{5}{@{}l}{\textit{Basketball, quarters won: official statistics}} \\
    3 & 85.2\% (1{,}311 of 1{,}538) & No & 9 & 105.1 \\
    4 & 37.9\% (195 of 514) & Yes & 3 & 27.4 \\
    \midrule
    \multicolumn{5}{@{}l}{\textit{Soccer, goal-kick moves: possession sequences}} \\
    6 & No answer within the turn limit & No & 40 & 2{,}419.5 \\
    7 & Caicedo and Gallagher & Yes & 12 & 178.0 \\
    \midrule
    \multicolumn{5}{@{}l}{\textit{Soccer, points from set pieces: analysis procedures}} \\
    8 & All 7 of 7 points & No & 8 & 139.0 \\
    10 & 5 of 7 points & Yes & 7 & 116.5 \\
    \midrule
    \multicolumn{5}{@{}l}{\textit{Basketball, shots during a comeback: answer review}} \\
    4 & Orlando 9/9; Brooklyn 4/13 & No & 7 & 138.1 \\
    5 & Orlando 11/11; Brooklyn 4/13 & Yes & 16 & 409.3 \\
    \bottomrule
  \end{tabular}
\endgroup
\end{table}

\paragraph{Representing the quantity a question asks about.}
The first basketball question asks, over the 2018--19 through 2021--22 seasons, what percentage of teams that won each of the first three quarters outright also won the fourth quarter outright.
Iteration 3 has no scores by quarter, so the analysis agent compares the cumulative score at the end of each quarter. It therefore counts teams that lead after each quarter rather than teams that win each quarter, and answers 85.2\%.
Iteration 4 adds official team statistics by period. The analysis agent compares each team's points with its opponent's in every quarter in a single query and answers 37.9\% in 3 turns.

\paragraph{Replacing a long reconstruction with one query.}
The first soccer question asks which players took part in every goal that a club scored in the 2023--24 Premier League footage from a move starting with its own goal kick, without the opponents winning the ball.
Iteration 6 tries to rebuild these moves from 1{,}192 goal-kick events. Two of its queries exceed the time limit, and it then inspects matches one at a time until it reaches the 40-turn limit without an answer.
Iteration 7 groups events into sequences in which the ball remains in play under one team's control. The analysis agent selects the sequences that start with a goal kick, end in a goal, and contain no opponent possession, which identifies Chelsea's four goals, and reads their players to answer Moisés Caicedo and Conor Gallagher in 12 turns.

\paragraph{Following a learned analysis procedure.}
The second soccer question asks what share of the points Everton took in the 2023--24 Premier League footage depended on goals from set pieces, excluding penalties.
Both versions find the same matches and the same set-piece goals.
Iteration 8 counts every point from a match with a set-piece goal as dependent on it and answers 7 of 7 points.
Iteration 10 activates a learned procedure for counterfactual results, removes the set-piece goals, and recomputes each result, so only 5 of the 7 points depend on those goals.

\paragraph{Further investigation after reviewing a draft answer.}
The second basketball question asks how Orlando and Brooklyn performed on two-point shots between Brooklyn's largest lead and Orlando's subsequent first lead in their February 24, 2020 game.
At iteration 4, the analysis agent counts only events labeled as ordinary two-point makes or misses and reports Orlando making 9 of 9 attempts, omitting two successful shots followed by a foul.
At iteration 5, the learned review asks the analysis agent to check its draft against the question's premises, conditions, and evidence. It finds that its draft uses the wrong interval, corrects it to run from Brooklyn's 19-point lead to Orlando's first lead, and recomputes the counts with the event attributes that include shots followed by a foul.
Its final answer, Orlando 11 of 11 and Brooklyn 4 of 13, matches the reference answer, at a cost of 16 turns and 409.3K tokens compared with 7 turns and 138.1K tokens at iteration 4.

\subsection{Agent Behavior with Generated Descriptions}
\label{sec:supp_generated_behavior}

Generated descriptions preserve the game context more reliably than the identities of players.
Across all clips, the score stated in a generated basketball description matches the ground truth in 90.5\% of clips, but only 17.1\% of the player names in the ground-truth descriptions appear in the generated text exactly as written. In soccer, 21.5\% of the names appear, and 68.8\% of the ground-truth goal clips are also described as goals.
Table~\ref{tab:supp_generated_examples} shows descriptions that are nearly correct, partly wrong, badly wrong, or missing details.

\paragraph{Checking descriptions against official records.}
The basketball question asks which Indiana player both committed multiple turnovers and made Indiana's only field goal during Philadelphia's 31--6 closing run on January 31, 2021. The answer is Jeremy Lamb.
The generated descriptions attribute that basket to Doug McDermott and Lamb's two turnovers to Myles Turner, and Lamb's name does not appear in this game's generated descriptions.
The compiled version for generated descriptions includes a tool that assigns a basket to the described shooter only when that player's official box score for the quarter still has room for it. The tool lists this basket as made by one of three Indiana players.
The analysis agent then finds in the box score that Turner has no turnovers and that Lamb's two turnovers and one field goal fall in the fourth quarter, and it answers Jeremy Lamb in 25 turns.
The raw-corpus agent notices this conflict only at turn 38 and, at the turn limit, answers Myles Turner from the descriptions.

\paragraph{Visual details without another record.}
The soccer question asks which combination of foot and goalmouth location all four goals scored from shots shared in Burnley's 4--1 loss to Chelsea in October 2023. In the ground-truth descriptions, all four are left-footed finishes into the bottom right corner.
The generated descriptions describe three of these shots as right-footed toward the bottom left, one of them as off target, omit the foot and placement of the penalty, and attribute two of the goals to other players.
The compiled version for generated descriptions compares the goal descriptions with the player statistics and the match report and corrects the scorers. Neither source records the foot or the goalmouth location, so the analysis agent takes both from the descriptions and answers right foot and bottom left corner.
With ground-truth descriptions, the corresponding compiled version answers correctly in 5 turns.
Together, the two cases show that compilation helps correct description errors when another record contains the same fact, whereas errors in details that only the video records remain, which lowers accuracy with generated descriptions (Table~\ref{tab:perception}).

\subsection{A Remaining Failure Case}
\label{sec:supp_failure_cases}

Even with directly queryable records, the analysis agent can incorrectly translate a question's temporal scope into the events it aggregates.
We examine a training question answered by the selected basketball version, iteration 10, with ground-truth descriptions.

\paragraph{Including an event from the preceding interval.}
The question asks what share of Charlotte's points Kemba Walker scores after his personal scoring run puts the team eight points ahead, through the end of a game that goes to double overtime.
Answering requires linking the run described in the game report to its endpoint in the event records, then counting the subsequent points for Walker and his team.
The analysis agent identifies the endpoint as Walker's three-pointer with 3:20 remaining in the fourth quarter, which makes the score 104--96.
The aggregation also counts that basket, which completes the preceding run rather than following it.
It therefore counts seven points for Walker out of 31 for Charlotte, rather than four out of 28, and answers 22.6\% instead of about 14\%.
The review repeats the calculation with the same boundary and leaves the answer unchanged.
This failure occurs when converting a narrative time reference into the precise evidence interval needed for aggregation.

\vccwidepages
\noindent\begin{minipage}{\linewidth}
\centering

\captionof{table}{\textbf{Ground-truth and generated descriptions of the same clips.} The generated descriptions come from the video model in Supp. Sec.~\ref{sec:supp_models_execution}. Each description is summarized by its fields, and fields that differ are shown in bold.}
\label{tab:supp_generated_examples}
\begingroup
\footnotesize
\setlength{\tabcolsep}{4pt}
\renewcommand{\arraystretch}{1.2}
\begin{tabular}{@{}>{\raggedright\arraybackslash}p{0.07\textwidth}>{\raggedright\arraybackslash}p{0.34\textwidth}>{\raggedright\arraybackslash}p{0.34\textwidth}>{\raggedright\arraybackslash}p{0.19\textwidth}@{}}
\toprule
Sport & Ground-truth description & Generated description & Difference \\
\midrule
Basketball & Aldridge $\cdot$ 3PT made, jumper from the point $\cdot$ \textbf{catch and shoot} $\cdot$ right hand, uncontested $\cdot$ defender \textbf{Theis} $\cdot$ assist DeRozan $\cdot$ 43--43 & Aldridge $\cdot$ 3PT made, jumper from the point $\cdot$ \textbf{pick'n'pop} $\cdot$ right hand, uncontested $\cdot$ defender \textbf{Tatum} $\cdot$ assist DeRozan $\cdot$ 43--43 & Nearly correct: play type and defender. \\
\addlinespace
 & \textbf{Lamb} $\cdot$ 2PT made, \textbf{floater with a quick first step} from the \textbf{high post} $\cdot$ catch and drive $\cdot$ right hand, contested $\cdot$ defender \textbf{Thybulle} $\cdot$ assist \textbf{McConnell} $\cdot$ 106--96 & \textbf{McDermott} $\cdot$ 2PT made, \textbf{jumper} from the \textbf{short corner} $\cdot$ catch and drive $\cdot$ right hand, contested $\cdot$ defender \textbf{Simmons} $\cdot$ assist \textbf{Turner} $\cdot$ 106--96 & Partly wrong: shooter, passer, defender, court area, and shot type. \\
\addlinespace
 & \textbf{Howard} $\cdot$ free throw \textbf{made} $\cdot$ \textbf{108--113} & \textbf{Simmons} $\cdot$ free throw \textbf{missed} $\cdot$ \textbf{108--121} & Badly wrong: shooter, result, and score. \\
\midrule
Soccer & Saka dribbles at \textbf{Klich} and keeps the ball $\rightarrow$ Saka scores, left foot, bottom left, past Meslier & Saka duels \textbf{Ayling}, then \textbf{Koch}, and keeps the ball $\rightarrow$ Saka scores, left foot, bottom left, past Meslier & Nearly correct: the opposing players. \\
\addlinespace
 & \textbf{Ouattara} dribbles at van Dijk $\rightarrow$ \textbf{Ouattara} crosses, assist $\rightarrow$ \textbf{Billing} scores, right foot, \textbf{low middle}, past Alisson & \textbf{Kerkez} passes to \textbf{Solanke} $\rightarrow$ \textbf{Solanke} passes, assist $\rightarrow$ \textbf{Christie} scores, right foot, \textbf{bottom left}, past Alisson & Partly wrong: scorer, passers, and placement. \\
\addlinespace
 & Palmer $\cdot$ penalty scored $\cdot$ \textbf{left foot} $\cdot$ \textbf{bottom right} $\cdot$ past Trafford & Palmer $\cdot$ penalty scored $\cdot$ \textbf{foot not stated} $\cdot$ \textbf{placement not stated} & Missing details: foot and placement. \\
\bottomrule
\end{tabular}
\endgroup
\end{minipage}
\vspace{1.6em}

\input{supp/boxes/selected_corpus_schema}
\clearpage

\begin{vccinterfaceflow}[The analysis agent sees this description followed by the database schema, summarized in Figure~\ref{example:supp_selected_schema}, and supplies one query. Queries return tab-separated rows or an error with column and value suggestions.]{SQL tool in the selected basketball version}{interface:supp_selected_sql}
\textbf{Tool.} \texttt{sql}

\textbf{Input.} One required string argument, \texttt{query}.

\textbf{Description.} Run one read-only SQLite query (SELECT or WITH ... SELECT) against the play-by-play database built from this corpus. Use it for anything that counts, sums, ranks, filters across many games, or looks at the play before/after another (window functions such as LAG, LEAD, ROW\_NUMBER, SUM() OVER are supported). Text comparisons with = are case-sensitive; LIKE is not. Results come back tab-separated with a header line; put ORDER BY and LIMIT on queries that may return many rows. Each reply also checks the quoted values your query compares columns with (=, IN, LIKE, != ...) against the values those columns actually hold, and names any that match no row, with the closest values that exist; an unknown column name comes back with the closest column names. In the schema below, a column with few values lists them in \{braces\}.

\textbf{Argument instructions.} One SQL statement, e.g. "SELECT player, SUM(pts) AS p FROM plays WHERE game\_id='\{GAME\_ID\}' GROUP BY player ORDER BY p DESC". No semicolon-separated second statement; nothing can be written.
\end{vccinterfaceflow}
\vspace{0.9em}

\makeatletter
\@namedef{vcc@caption@example:supp_skill_catalog}{\textbf{Learned analysis procedures in the selected basketball version.} The catalog shows each procedure's description. Activating a procedure supplies its full body.}
\makeatother
\begin{vccexampleboxsingle}{Strategy catalog}{example:supp_skill_catalog}
\renewcommand{\arraystretch}{1.25}%
\begin{tabular}{@{}>{\raggedright\arraybackslash}p{0.27\linewidth}>{\raggedright\arraybackslash}p{0.69\linewidth}@{}}
\toprule
Procedure & Description \\
\midrule
Investigating an interval within a game & For questions about a stretch inside one game (a run, a comeback, from a deficit or lead to a later moment, the closing minutes): pin both ends exactly and account for every event between them. \\
\addlinespace[5pt]
Locating events from descriptive clues & For questions that point to a game, play, occasion or group of players by narrative clues (a quote, a milestone, a record, an absence, a trade or signing) rather than by date: find it and verify every clue before analysing it. \\
\addlinespace[5pt]
Counting and ranking a defined population & For questions that count, rank, or take a percentage over many games, players or plays (often across seasons): define the population exactly, check it against the question's own facts, then compute. \\
\addlinespace[5pt]
Comparing distributions and rates & For questions comparing a mix or rate in a subset (one game, wins, overtime, a stretch, a group of games) with a baseline (a season profile, other games, regulation, everywhere else): compute both sides the same way and rank the change. \\
\bottomrule
\end{tabular}
\end{vccexampleboxsingle}
\clearpage

\makeatletter
\@namedef{vcc@caption@example:supp_skill_game_stretch}{\textbf{Learned procedure for investigating an interval within a game.} Its description appears in the catalog in Figure~\ref{example:supp_skill_catalog}, and activating it supplies this body.}
\makeatother
\begin{vccexampleboxsingle}{Investigating an interval within a game}{example:supp_skill_game_stretch}
\textbf{Description.} For questions about a stretch inside one game (a run, a comeback, from a deficit or lead to a later moment, the closing minutes): pin both ends exactly and account for every event between them.

\textbf{Procedure.}
\begin{enumerate}\setlength{\itemsep}{5pt}
\item Identify the game and confirm every premise the question states against it: date, opponent, final score, home or away, overtime, and for a playoff game its number in the series (count the series games before it).
\item Fix the start: the first moment the stated condition holds — the named score, the lead or deficit first reaching its size, the largest deficit. If the condition holds more than once, take the occurrence that fits the other clues (period, time left, what followed). Decide whether the event that created the condition belongs to the stretch; usually the stretch is what happens after it.
\item Fix the end the same way: the named basket, score or buzzer. "The basket that first put them ahead" is the first event after the start at which their score exceeds the opponent's; "the end of regulation" excludes overtime.
\item List every event between the two ends, in recorded order and unfiltered. Several events can share one clock time; keep their order.
\item Classify from that full list what the question asks about: points by team or player, shots made and missed, and how each possession of the team in question ended (a made basket, a miss the other team rebounded, a turnover). A lost ball may be recorded only as the opponent's steal or as an error that led to a basket: count each lost ball once, from whichever record exists. Note offensive rebounds that kept a possession alive.
\item Reconcile: each team's points in the stretch must equal its score change between the two ends; the two teams' possession counts should differ by at most one; any size the question gives (a 17-0 run, a 14-point deficit) must match. If anything fails, a boundary or a classification is wrong: fix it.
\item Report the values at both ends and the counts, in the question's unit.
\end{enumerate}
\end{vccexampleboxsingle}
\twocolumn

\end{document}